\pdfoutput=1
\documentclass[11pt]{article}
\usepackage[preprint]{acl}
\usepackage{times,latexsym}
\usepackage{xurl}
\usepackage{placeins}
\usepackage[T1]{fontenc}
\usepackage[utf8]{inputenc}
\usepackage{microtype}
\usepackage{graphicx}
\usepackage{booktabs,multirow,array,tabularx}
\usepackage{adjustbox}
\usepackage{amsmath,amssymb,amsthm,mathtools}
\usepackage{tikz}
\usetikzlibrary{arrows.meta,positioning,calc}
\definecolor{inkblue}{HTML}{175A78}
\definecolor{rust}{HTML}{A7411C}
\definecolor{teal}{HTML}{13695B}
\newtheorem{theorem}{Theorem}

\newcommand{\E}{\mathbb E}
\newcommand{\KL}{\operatorname{KL}}
\newcommand{\diag}{\operatorname{diag}}

\newcommand{\NA}{\textemdash}
\title{Rounding Errors and Bit Allocation in Mamba Language Models}

\author{
\textbf{Md Najmus Swaqeeb}\textsuperscript{*},
\textbf{Ibne Farabi Shihab}\textsuperscript{*},\\
\textbf{Abu Sa-Adat Mohamed Moon-Im Al Ahsan},
\textbf{Sanjeda Akter}\\
Department of Computer Science and Engineering\\
BRAC University, Dhaka, Bangladesh\\
\small{
\textsuperscript{\textbf{*}}Equal Contribution.
\textbf{Correspondence:}
\href{mailto:ibnfarabishihab@gmail.com}{ibnfarabishihab@gmail.com}
}
}
\hypersetup{pdftitle={Rounding Errors and Bit Allocation in Mamba Language Models}}
\makeatletter
\ifacl@anonymize
  \hypersetup{pdfauthor={}}
\else
  \hypersetup{pdfauthor={Md Najmus Swaqeeb, Ibne Farabi Shihab, Abu Sa-Adat Mohamed Moon-Im Al Ahsan, Sanjeda Akter}}
\fi
\makeatother
\begin{document}
\maketitle

\begin{abstract}
We investigate how to allocate a fixed number of bits to the weights of a language model. Two rounding errors can cancel even when each has a large effect on a prediction. We compare three ways of grouping rounding errors in an empirical Fisher score, holding the candidate weights and file size fixed. At an average of 2.85 code bits per weight in Mamba's sequence mixers, grouping errors by output row improves next-token prediction on both Mamba-1 models relative to scoring weights individually. On Mamba-2 2.7B the order is reversed. On fresh calibration data, restoring precision to gate and value weights recovers 0.285 of the 0.299 nats per token lost on this model. After rotating the weights, grouping by row again improves prediction. The rotated values still benefit from extra precision, but reducing precision elsewhere offsets the gain. On ARC-Easy the two allocations in the original coordinates differ in accuracy by just 0.28 percentage points, yet give different answers on one question in six.
\end{abstract}

\section{Introduction}
\label{sec:intro}

Suppose that a language model has to be stored in slightly less space than would be required to represent every weight by three bits. One solution is to represent some of the weights by two bits. Which weights should we choose? It is tempting to select those that incur the smallest rounding errors. The difficulty is that the effect of rounding one weight depends on how the others are rounded.

Consider two weights contributing to the same output of a linear layer. For a given input, rounding one weight may increase the output by precisely the amount by which rounding the other decreases it. The output is then unchanged, although either in isolation may be costly. If the signs of the two contributions agree, the errors instead reinforce one another.

\begin{figure*}[t]
\centering
\begin{adjustbox}{max width=\textwidth}
\begin{tikzpicture}[x=1pt,y=1pt,font=\small]
\foreach \x/\name/\one/\two/\three in {
0/{All contributions reinforce}/4/8/16,
155/{Cancellation across rows}/4/8/0,
310/{Cancellation within rows}/4/0/0}{
 \begin{scope}[shift={(\x,0)}]
 \node[anchor=west,font=\small\bfseries] at (0,84) {\name};
 \foreach \i/\j in {0/0,0/1,1/0,1/1}{
   \pgfmathtruncatemacro{\neg}{(\x==155 && \j==1) || (\x==310 && \i==1)}
   \ifnum\neg=1
    \fill[rust!13] (3+23*\i,44-22*\j) rectangle ++(21,20);
    \node[rust] at (13.5+23*\i,54-22*\j) {$-a$};
   \else
    \fill[inkblue!12] (3+23*\i,44-22*\j) rectangle ++(21,20);
    \node[inkblue] at (13.5+23*\i,54-22*\j) {$+a$};
   \fi}
 \node[anchor=west] at (55,59) {Diagonal};
 \node[anchor=west] at (55,43) {Row};
 \node[anchor=west] at (55,27) {Block};
 \node[anchor=east] at (136,59) {$\one$};
 \node[anchor=east] at (136,43) {$\two$};
 \node[anchor=east] at (136,27) {$\three$};
 \end{scope}}
\draw[black!24] (146,15)--(146,92);
\draw[black!24] (301,15)--(301,92);
\end{tikzpicture}
\end{adjustbox}
\caption{How the same four error magnitudes lead to different scores. Each cell gives one weight's contribution to a token's log probability, of magnitude $a$. Diagonal squares each cell, Row squares each row sum, and Block squares the sum of all cells. The numbers give the resulting sums of squares in units of $a^2$, before averaging or multiplying by $1/2$.}
\label{fig:method-overview}
\end{figure*}
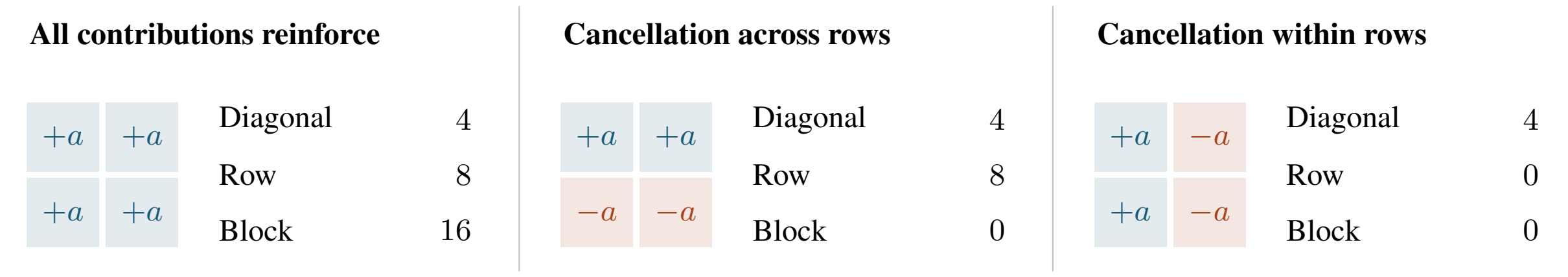

Our aim is to determine which of these interactions matter in mixed-precision quantization, where different groups of weights are stored at different precisions. We study Mamba language models \citep{gu2024mamba,dao2024mamba2}, which summarize the preceding text in a recurrent state of fixed size. In Mamba-2, a single matrix produces both the values processed by the recurrent layer and the gates that modulate its output. Errors within a row affect the same feature, whereas errors across rows may affect quite different parts of the computation.

We estimate the squared change in a token's log probability by combining the effects of rounding at the level of individual weights (\emph{Diagonal}), output rows (\emph{Row}) or groups of rows (\emph{Block}), as illustrated in Figure~\ref{fig:method-overview}. The three estimates retain different entries of the empirical Fisher matrix, which records products of log probability derivatives averaged over tokens. To isolate this choice, we quantize each group once at each precision. All three methods select from the same alternatives under the same byte constraint.

The move from Diagonal to Row improves next-token prediction on both Mamba-1 models, yet can degrade the larger Mamba-2 model. By exchanging parts of the allocations we identify the weights responsible for much of this difference. We then test on fresh calibration data whether giving these weights more bits justifies reducing precision elsewhere.

We also examine what happens to individual predictions. Two allocations can give much the same accuracy either because they agree on the answers or because they answer different questions correctly. On ARC-Easy \citep{clark2018arc}, we find that most changes occur when the two leading answers have similar scores. Separating corrections from new errors shows where the improvement in accuracy arises.

\section{Related work}
\label{sec:related}

Mixed-precision quantization involves two related problems. The first is to approximate the weights at a given precision. Optimal Brain Compression, GPTQ and BRECQ exploit curvature or activations for this purpose \citep{frantar2022obc,frantar2023gptq,li2021brecq}. The second is to select a precision for each group of weights. HAWQ and HAWQ-V2 use curvature summaries to make this choice across layers \citep{dong2019hawq,dong2020hawqv2}. Fixing the reconstructions enables us to study the second problem independently of the first.

GuidedQuant exploits dependencies within an output channel during reconstruction \citep{kim2025guidedquant}. For allocation, FGMP uses Fisher-weighted noise \citep{hooper2025fgmp} and FAMPWQ learns a policy from layer sensitivities \citep{lee2026fampwq}. SHARP-Q adjusts the curvature estimate and compensates for rounding errors \citep{lv2026sharpq}. We derive three rules from the same gradients by varying which products of derivatives we retain.

Work on quantizing state space models has addressed outlying activations, changes of basis and low-precision inference \citep{chiang2025quamba,xu2025mambaquant,tianqi2025qmamba,chiang2025quamba2}. A change of basis preserves the original layer's output while altering its rounding errors. We use this property to examine whether the relative merits of the allocation rules depend on the representation.

\section{Allocating a fixed number of bits}
\label{sec:method}

\subsection{Estimating the effect of rounding}

We divide the weight matrix of a linear layer into groups of consecutive output rows, which we refer to as \emph{tiles}. All weights in a tile are stored at the same precision. For tile $u$, let $\theta_u$ denote the original (dense) weights and $Q_{u,b}(\theta_u)$ their reconstruction at $b$ bits. The vector of rounding errors is then $e_u(b)=Q_{u,b}(\theta_u)-\theta_u$.

Given a prefix and observed next token $t$, let $g_{trc}$ be the derivative of the token's log probability with respect to the weight in row $r$ and column $c$. Its first-order contribution to the change in log probability is $z_{trc}=g_{trc}\,e_{rc}(b)$, with the tile index implicit.

We average the squared changes over $T$ calibration tokens. The rules differ in which contributions they add before squaring.
\begin{align}
 C_{\rm diag}(u,b)&=\frac{1}{2T}\sum_t\sum_{r,c}z_{trc}^2,\label{eq:diagonal-cost}\\
 C_{\rm row}(u,b)&=\frac{1}{2T}\sum_t\sum_r\Big(\sum_c z_{trc}\Big)^2,\label{eq:row-cost}\\
 C_{\rm block}(u,b)&=\frac{1}{2T}\sum_t\Big(\sum_{r,c}z_{trc}\Big)^2.\label{eq:block-cost}
\end{align}
In the middle example in Figure~\ref{fig:method-overview}, both weights in each row change the log probability in the same direction. Row therefore gives twice the Diagonal cost. The rows have opposite effects, so Block gives zero.

To relate these scores to the Fisher matrix, let $g_{tu}$ collect the derivatives for tile $u$. The empirical Fisher matrix for the tile is $F_u=T^{-1}\sum_t g_{tu}g_{tu}^{\top}$. Block evaluates $e_u^\top F_u e_u/2$, Row retains only the entries linking weights in the same row, and Diagonal retains only the diagonal entries. All three rules neglect interactions between tiles.

\paragraph{Information lost in the diagonal approximation.}
The distinction can be made precise in a simple example. Measure the change in prediction by the Kullback--Leibler (KL) divergence from the original output distribution to the quantized one. Suppose that two equal tiles of $d$ weights, with $d$ divisible by eight, can each take any integer width from $m-k$ to $m+k$, where $k\geq1$ and $m-k\geq2$. The two widths may sum to at most $2m$.

In Appendix~\ref{app:theory} we construct two Gaussian models with identical candidate weights, byte costs and population Fisher diagonals. The errors reinforce in the first tile of one model and in the second tile of the other. Any allocation based only on the common information incurs an expected KL divergence of at least $4^k$ times the optimum on one of these models when their Fisher matrices are singular, and of nearly $4^k$ times the optimum when they are positive definite. Uniform precision attains the bound in the singular case. The example establishes what a diagonal can miss. Whether the missing terms can be estimated sufficiently well to improve prediction is the subject of our experiments.

\subsection{Selecting the precisions}

Let $n_u$ denote the number of weights in tile $u$. Its codes occupy $n_u b/8$ bytes at width $b$. As whole tiles must be assigned a precision, some file sizes are unattainable. A dynamic program records the reachable byte totals, using one bit for each total. Let $M^\star$ be the largest such total within budget. For each score $s$ we select a width $b_u$ per tile by solving
\begin{equation}
 \min_{\{b_u\}}\sum_u C_s(u,b_u)
 \quad\text{s.t.}\quad
 \sum_u n_u b_u/8=M^\star .
 \label{eq:bytes}
\end{equation}
The mixed-integer linear solver uses a relative tolerance of $10^{-4}$ on the objective. The byte constraint holds exactly.

Adding a constant to all the costs for one tile leaves the solution unchanged. A tile with a large two-bit error may still be a poor candidate for an upgrade. What matters is how much the third bit reduces the score, $C_s(u,2)-C_s(u,3)$, compared with the reduction attainable elsewhere for the same bytes.

\section{Experimental setup}
\label{sec:experiments}

We use two Mamba-1 models (1.4 and 2.8 billion parameters) and two Mamba-2 models (1.3 and 2.7 billion). We quantize the linear projections in the \emph{mixers}, the modules that combine the input projections, recurrent update and output projection. Each tile contains up to 1,024 rows. Where a single matrix produces several types of feature, we start a new tile at each boundary.

\paragraph{Generating the alternatives.}
We use GPTQ \citep{frantar2023gptq} to reconstruct each tile at 2, 3, 4, 5, 6 and 8 bits. GPTQ rounds successive columns and compensates for each rounding error in the remaining columns using the second moments of the layer inputs. We estimate these moments from 8,192 inputs per projection drawn from 64 English documents in the C4 training set \citep{raffel2020t5}. A disjoint set of 512 documents supplies one observed next-token gradient per document. We call the resulting reconstructions and gradients a \emph{calibration bank}. The main comparison uses eight banks per model.

\paragraph{Matching storage.}
We refer to the average number of code bits per quantized mixer weight as \emph{mixer bits}. We compare budgets of 2.85, 3.00 and 3.25 mixer bits. Initially we use the original coordinates of the weights (the \emph{native basis}). Up to 128 consecutive weights in a row share a 32-bit floating-point (FP32) scale which converts their integer codes to weights. The \emph{whole-file} rate also counts the scales, headers, precision tags and fixed tensors, and divides by the number of unique model parameters. We reload every file and check that the three methods use the same number of bytes within each bank, format and budget.

\begin{table*}[t]
\centering\small\setlength{\tabcolsep}{4.5pt}
\begin{adjustbox}{max width=\linewidth}
\begin{tabular}{@{}lrrrrll@{}}
\toprule
Checkpoint & Dense & Diagonal & Row & Block & Row $-$ Diagonal & Block $-$ Row \\
\midrule
Mamba-1 1.4B & 2.376 & 3.023 & 2.956 & 2.974 & $-0.067\,[-0.093,-0.050]$ & $+0.018\,[+0.004,+0.037]$\\
Mamba-1 2.8B & 2.247 & 2.835 & 2.761 & 2.778 & $-0.074\,[-0.095,-0.053]$ & $+0.017\,[-0.002,+0.031]$\\
Mamba-2 1.3B & 2.345 & 3.488 & 3.528 & 3.488 & $+0.039\,[-0.072,+0.178]$ & $-0.039\,[-0.210,+0.064]$\\
Mamba-2 2.7B & 2.206 & 3.110 & 3.278 & 3.215 & $+0.168\,[+0.035,+0.301]$ & $-0.063\,[-0.220,+0.087]$\\
\bottomrule
\end{tabular}
\end{adjustbox}
\caption{WikiText-2 NLL in nats per token at 2.85 mixer bits in the native basis. Dense is the unquantized reference. Each difference uses unrounded estimates paired across eight banks and 62 articles. The 95\% intervals adjust across the 36 comparisons covering all three budgets. Lower loss is better.}
\label{tab:main-native}
\end{table*}

\paragraph{Baselines.}
At three mixer bits we can simply use the three-bit GPTQ reconstruction throughout. Two further controls use only local information. Activation-weighted reconstruction error (AWRE) measures the mean squared change in a projection's outputs. Normalized local GPTQ divides the reconstruction cost accumulated during column rounding by the output energy of the tile.

\paragraph{Evaluation.}
We measure mean negative log likelihood (NLL) in nats per token on 288,729 targets in 62 WikiText-2 test articles \citep{merity2017wikitext} and 1,048,576 targets in 2,252 C4 validation documents. We reset the recurrent state every 2,048 predictions. For multiple choice we rank candidate continuations by their log likelihood per character on 10,042 HellaSwag validation questions \citep{zellers2019hellaswag} and per answer token on 2,376 ARC-Easy test questions.

To compare two allocations we use the same bank and the same test examples for both. We resample banks and evaluation units independently, retaining the pairing across methods. The units are articles, C4 documents, HellaSwag sources or ARC-Easy questions. For WikiText-2 we use 16,000 bootstrap samples and simultaneous 95\% intervals over 36 comparisons. For the other three tasks we use 10,000 samples and adjust across the four models for each task and contrast. The interventions in Section~\ref{sec:geometry} use smaller sets of banks, identified separately below.

\section{The effect of grouping errors}
\label{sec:payload}

Let $L_D$, $L_R$ and $L_B$ be the test losses of the models obtained with Diagonal, Row and Block, respectively. The two successive comparisons give
\begin{equation}
\underbrace{L_B-L_D}_{\text{total}}
=\underbrace{(L_R-L_D)}_{\text{within rows}}
+\underbrace{(L_B-L_R)}_{\text{across rows}},
\label{eq:observed-decomposition}
\end{equation}
where negative differences indicate improvements in the predictions of the complete model.

\begin{figure}[t]
\centering
\begin{adjustbox}{max width=\linewidth}
\begin{tikzpicture}[x=1pt,y=1pt,font=\footnotesize]
\node[anchor=west,font=\small\bfseries] at (0,188) {Row minus Diagonal loss (nats per token)};
\foreach \v in {-0.1,0,0.1,0.2,0.3}{
 \draw[black!14] ({111+343*\v},25) -- ++(0,149);
 \node at ({111+343*\v},16) {$\v$};}
\draw[black!60,line width=.65pt] (111,25)--(111,174);
\foreach \y/\name in {155/{Mamba-1 1.4B},118/{Mamba-1 2.8B},81/{Mamba-2 1.3B},44/{Mamba-2 2.7B}}{
 \node[anchor=west] at (0,\y) {\name};}
\foreach \y in {136.5,99.5,62.5}{\draw[black!14] (2,\y)--(221,\y);}
\foreach \y/\pt/\lo/\hi in {165/-.067/-.093/-.050,128/-.074/-.095/-.053,91/.039/-.072/.178,54/.168/.035/.301}{
 \draw[rust,line width=1.1pt] ({111+343*\lo},\y)--({111+343*\hi},\y);
 \fill[rust] ({111+343*\pt},\y) circle (2.4);}
\foreach \y/\pt/\lo/\hi in {155/-.030/-.044/-.016,118/-.015/-.028/-.005,81/-.035/-.045/-.025,44/-.011/-.021/.001}{
 \draw[inkblue,line width=1.1pt] ({111+343*\lo},\y)--({111+343*\hi},\y);
 \fill[inkblue] ({111+343*\pt},\y) ++(-2.1,-2.1) rectangle ++(4.2,4.2);}
\foreach \y/\pt/\lo/\hi in {145/-.004/-.009/.002,108/-.008/-.011/-.005,71/-.001/-.007/.003,34/-.003/-.006/-.0005}{
 \draw[teal,line width=1.1pt] ({111+343*\lo},\y)--({111+343*\hi},\y);
 \draw[teal,fill=white,line width=.85pt] ({111+343*\pt},\y) ++(0,2.5)--++(2.5,-2.5)--++(-2.5,-2.5)--++(-2.5,2.5)--cycle;}
\fill[rust] (20,0) circle (2.4);
\node[anchor=west] at (24,0) {2.85 bits};
\fill[inkblue] (85,-2.1) rectangle ++(4.2,4.2);
\node[anchor=west] at (91,0) {3.00 bits};
\draw[teal,fill=white,line width=.85pt] (154,2.5)--(156.5,0)--(154,-2.5)--(151.5,0)--cycle;
\node[anchor=west] at (158,0) {3.25 bits};
\end{tikzpicture}
\end{adjustbox}
\caption{The Mamba-2 2.7B penalty disappears as the mixer budget increases. Points left of zero favor Row. Lines give simultaneous 95\% intervals for the native WikiText-2 sweep, with numerical results in Appendix~\ref{app:contrasts}, Table~\ref{tab:full-native-wiki}.}
\label{fig:matched-payloads}
\end{figure}
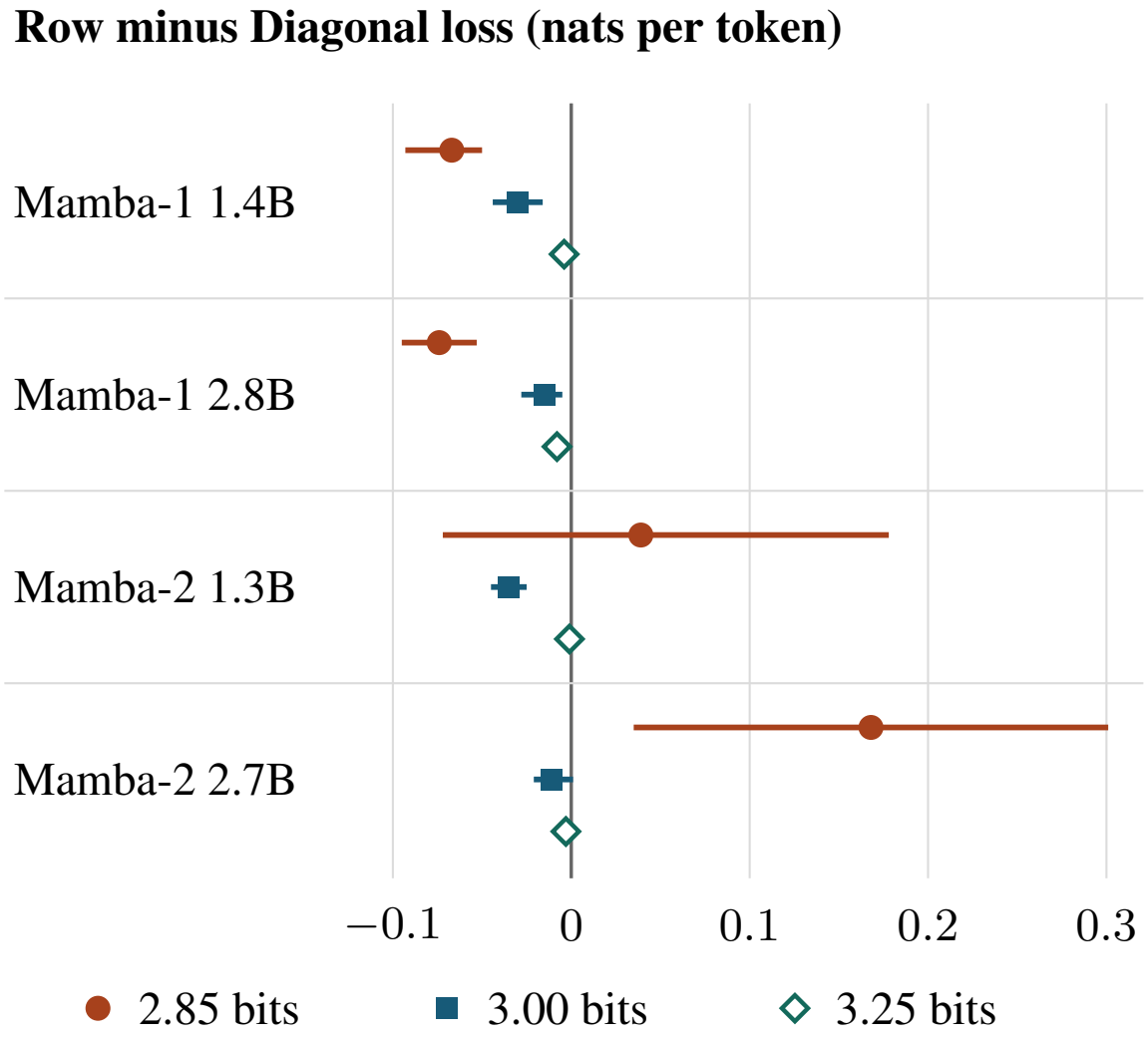

\paragraph{Within a row.}
We start at 2.85 mixer bits, where all three methods must assign two bits to some tiles. On both Mamba-1 models, Row improves on Diagonal in all eight banks, reducing WikiText-2 loss by 0.067 and 0.074 nats per token on average (Table~\ref{tab:main-native}). On Mamba-2 2.7B the order is reversed in seven of the eight banks, with a mean increase of 0.168 nats. On Mamba-2 1.3B the interval includes both gains and losses.

The difference between the two families is much less apparent once three bits are available for every weight (Figure~\ref{fig:matched-payloads}). On Mamba-2 2.7B the difference falls to $-0.011$ nats, a paired change of $-0.179\,[-0.287,-0.068]$. At this budget Row improves on uniform three-bit GPTQ by 0.009--0.030 nats, with adjusted intervals excluding zero for three of the four models. At 3.25 bits Row and Diagonal differ by at most 0.008 nats.

In a separate comparison, Diagonal outperforms normalized local GPTQ on all four models at all three budgets (Appendix~\ref{app:controls}).

\paragraph{Across rows.}
On Mamba-2 2.7B at 2.85 bits, Block recovers 0.063 nats of the loss incurred by Row, though the interval includes zero. At three bits Block gives a higher mean loss than Row on all four models.

One might expect the additional products of derivatives in Block to be harder to estimate. We therefore keep the reconstructions fixed and repeat the scoring with eight sets of 512 targets per model. After normalizing both costs by a common factor for each tile and width, the ratio of mean Block variance to mean Row variance is 1.80--2.16 on three models. On Mamba-2 2.7B it is $0.24\,[0.21,1.48]$. Sampling variability alone cannot explain why Block gives no consistent improvement.

\begin{table*}[tbp]\centering\small\setlength{\tabcolsep}{3pt}
\begin{adjustbox}{max width=\textwidth}
\begin{tabular}{@{}lllll@{}}\toprule
Checkpoint & Counts & Ranking & Joint & Interaction\\\midrule
Mamba-1 1.4B & $-0.058\,[-0.086,-0.031]$ & $+0.013\,[-0.001,+0.025]$ & $-0.067\,[-0.093,-0.050]$ & $-0.022\,[-0.033,-0.011]$\\
Mamba-1 2.8B & $-0.079\,[-0.102,-0.052]$ & $+0.023\,[+0.010,+0.033]$ & $-0.074\,[-0.095,-0.053]$ & $-0.017\,[-0.031,-0.002]$\\
Mamba-2 1.3B & $+0.018\,[-0.093,+0.180]$ & $-0.025\,[-0.072,+0.016]$ & $+0.039\,[-0.073,+0.179]$ & $+0.046\,[-0.033,+0.109]$\\
Mamba-2 2.7B & $+0.003\,[-0.051,+0.050]$ & $+0.065\,[+0.029,+0.114]$ & $+0.162\,[+0.028,+0.293]$ & $+0.093\,[+0.012,+0.204]$\\
\bottomrule\end{tabular}\end{adjustbox}
\caption{Exchanging counts and rankings at 2.85 mixer bits. Each entry is a change in WikiText-2 loss relative to Diagonal counts assigned by the Diagonal ranking. Joint uses both Row components. Interaction is Joint minus the two individual effects. The paired 95\% intervals adjust for 48 contrasts across the full exchange experiment. All effects use unrounded means.}
\label{tab:full-exchange-row}
\end{table*}

\begin{table*}[t]
\centering\small\setlength{\tabcolsep}{4pt}
\begin{adjustbox}{max width=\textwidth}
\begin{tabular}{@{}rlllll@{}}
\toprule
Bits & Reference & WikiText-2 NLL & C4 NLL & HellaSwag accuracy & ARC-Easy accuracy \\
\midrule
2.85 & Row & $-0.285\,[-0.439,-0.171]$ & $-0.073\,[-0.088,-0.054]$ & $+0.58\,[+0.15,+1.01]$ & $+0.90\,[-0.25,+2.07]$\\
 & Diagonal & $+0.014\,[-0.026,+0.055]$ & $-0.011\,[-0.023,+0.001]$ & $+0.55\,[+0.22,+0.88]$ & $+1.36\,[+0.35,+2.35]$\\
 & Random & $-0.261\,[-0.461,-0.105]$ & $-0.066\,[-0.083,-0.050]$ & $+0.64\,[+0.30,+0.99]$ & $+1.28\,[+0.13,+2.55]$\\
\midrule
3.00 & Row & $0.000\,[-0.001,+0.002]$ & $0.000\,[0.000,0.000]$ & $-0.03\,[-0.21,+0.15]$ & $-0.22\,[-0.69,+0.17]$\\
 & Diagonal & $-0.016\,[-0.021,-0.011]$ & $-0.008\,[-0.011,-0.005]$ & $+0.20\,[-0.07,+0.49]$ & $-0.07\,[-0.94,+0.73]$\\
 & Random & $+0.001\,[0.000,+0.002]$ & $0.000\,[-0.001,0.000]$ & $+0.07\,[-0.07,+0.23]$ & $+0.05\,[-0.42,+0.54]$\\
\bottomrule
\end{tabular}
\end{adjustbox}
\caption{Protected allocation minus each reference on four fresh Mamba-2 2.7B banks. Lower NLL (nats per token) and higher accuracy (percentage points) favor protection. The two WikiText-2 comparisons against Row use Bonferroni-adjusted 95\% intervals. Other paired intervals are pointwise. Random restores the same number of bytes.}
\label{tab:prospective-gate-protection}
\end{table*}

\section{Where the bits are spent}
\label{sec:geometry}

The largest difference in Table~\ref{tab:main-native} arises in passing from Diagonal to Row. We first identify the changes in precision that account for this difference and then test the effect of reversing them on held-out text.

\subsection{Exchanging parts of an allocation}
\label{sec:exchange}

Two allocations can use each precision equally often and still differ in \emph{which} tiles receive it. We therefore take the counts at each precision from one rule and use the other rule's costs to assign the available precisions to individual tiles. We call this second choice the \emph{ranking}. Matching separately within each projection family, tile shape and scale grouping preserves the file size.

Table~\ref{tab:full-exchange-row} gives the results at 2.85 mixer bits. On Mamba-1 2.8B, substituting the Row counts alone reduces loss by 0.079 nats, compared with 0.074 when we change both counts and ranking. Substituting the ranking alone actually increases loss. The same pattern holds on Mamba-1 1.4B.

On Mamba-2 2.7B the counts alone make little difference ($+0.003$ nats). Changing the ranking costs 0.065 nats with the Diagonal counts. With the Row counts, this cost increases by a further 0.093 nats. The joint change of 0.162 differs slightly from the 0.168 in Table~\ref{tab:main-native} because rematching improves four of 96 assignments within the solver tolerance.

\subsection{Restoring precision to gates and values}
\label{sec:protection}

Since the ranking matters most on Mamba-2 2.7B, we examine the tiles to which Row assigns two bits and Diagonal assigns at least three. We call such a change a \emph{demotion}. In the first quarter of the layers, the fraction of gate and value weights demoted in a bank is correlated with the increase in WikiText-2 loss (Spearman $\rho=0.73$ over eight banks).

Do these tiles fall in rank relative to others of the same type? Compared with retained tiles matched by bank, projection, shape and depth, the difference in rank change is only 0.05 percentile points $[-4.05,+4.65]$. The more informative comparison is with the best alternative use of a byte anywhere in the model. We estimate its value, the \emph{shadow price}, by relaxing the integer constraint. For all 133 early gate and value demotions, the estimated benefit per byte of the third bit divided by this price exceeds one under Diagonal and falls below one under Row. The medians are 1.151 and 0.870.

This explains the choice made by the two objectives. To test that choice on held-out text we restore the demoted gate and value tiles at any depth to their Diagonal precisions. We recover the required bytes by reducing precision elsewhere at minimum cost according to Row. On four development banks this reduces WikiText-2 loss by 0.238 nats.

We fix the rule and repeat the experiment on four fresh banks, using disjoint calibration documents and a new C4 evaluation sample. The WikiText-2 articles and multiple-choice questions remain the same. As a control we restore the same number of bytes to randomly selected tiles.

On these banks, Diagonal and Row give losses of 3.120 and 3.419 nats, respectively. Restoring precision to gates and values brings the loss down to 3.134, recovering 0.285 of the 0.299 nats lost. Random restoration gives 3.395. The advantage over random restoration is 0.261 nats $[0.105,0.461]$. The improvement also carries over to C4 and HellaSwag, but disappears on WikiText-2 at three bits (Table~\ref{tab:prospective-gate-protection}).

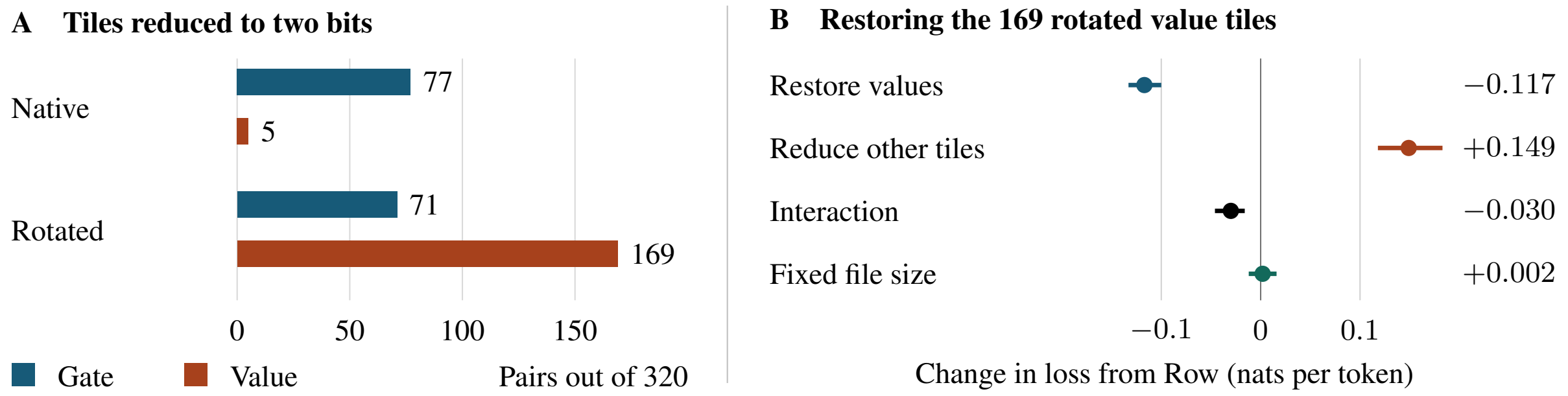
\begin{figure*}[!t]
\centering
\begin{adjustbox}{max width=\textwidth}
\begin{tikzpicture}[x=1pt,y=1pt,font=\small]
\node[anchor=west,font=\small\bfseries] at (0,111) {A\quad Tiles reduced to two bits};
\node[anchor=west,font=\small\bfseries] at (229,111) {B\quad Restoring the 169 rotated value tiles};
\draw[black!25] (220,2)--(220,116);
\foreach \x in {0,50,100,150}{
 \draw[black!15] ({72+.68*\x},27)--++(0,73);
 \node[font=\footnotesize] at ({72+.68*\x},18) {\x};}
\foreach \y/\fmt/\gat/\val in {89/Native/77/5,52/Rotated/71/169}{
 \node[anchor=west] at (0,\y-4) {\fmt};
 \fill[inkblue] (72,\y) rectangle ++({.68*\gat},8);
 \fill[rust] (72,\y-15) rectangle ++({.68*\val},8);
 \node[anchor=west,font=\footnotesize] at ({72+.68*\gat},\y+4) {\gat};
 \node[anchor=west,font=\footnotesize] at ({72+.68*\val},\y-11) {\val};}
\fill[inkblue] (4,1) rectangle ++(7,7);
\node[anchor=west,font=\footnotesize] at (14,4) {Gate};
\fill[rust] (56,1) rectangle ++(7,7);
\node[anchor=west,font=\footnotesize] at (66,4) {Value};
\node[anchor=east,font=\footnotesize] at (212,4) {Pairs out of 320};
\foreach \x in {-0.1,0,0.1}{
 \draw[black!18] ({381+300*\x},27)--++(0,73);
 \node[font=\footnotesize] at ({381+300*\x},18) {$\x$};}
\draw[black!55] (381,27)--(381,100);
\foreach \y/\lbl/\mu/\lo/\hi/\col in {
92/{Restore values}/-0.117/-0.133/-0.100/inkblue,
73/{Reduce other tiles}/+0.149/+0.118/+0.183/rust,
54/{Interaction}/-0.030/-0.046/-0.016/black,
35/{Fixed file size}/+0.002/-0.012/+0.016/teal}{
\node[anchor=west] at (229,\y) {\lbl};
\draw[\col,line width=1.35pt] ({381+300*(\lo)},\y)--({381+300*(\hi)},\y);
\fill[\col] ({381+300*(\mu)},\y) circle(2.45);
\node[anchor=east,font=\footnotesize] at (474,\y) {$\mu$};}
\node[font=\footnotesize] at (352,4) {Change in loss from Row (nats per token)};
\end{tikzpicture}
\end{adjustbox}
\caption{The cost of restoring precision on Mamba-2 2.7B at 2.85 mixer bits with FP32 scales. (A) We count tiles in the first quarter of layers to which Diagonal gives at least three bits and Row gives two. Each tile counts once per bank over four paired banks. (B) The reduction in loss from restoring the rotated values is offset by the increase elsewhere. The first three effects sum to the fourth. Intervals are simultaneous over five comparisons.}
\label{fig:scope-demotion}
\end{figure*}

Could the penalty arise from using observed tokens to estimate the Fisher matrix? Sampling tokens from the model estimates a different second moment \citep{kunstner2019empirical,martens2020fisher,guo2024lqlora}. Sampling one token per prefix on four banks changes the penalty from 0.245 to 0.278 nats, a paired difference of $+0.032\,[-0.096,+0.170]$.

\subsection{Changing the representation}
\label{sec:basis}

\begin{table*}[t]\centering\small
\begin{adjustbox}{max width=\linewidth}\begin{tabular}{@{}lrrrr@{}}\toprule
 & \multicolumn{2}{c}{FP32 scales, 2.85 mixer bits} & \multicolumn{2}{c}{FP16 scales, savings reinvested}\\
\cmidrule(lr){2-3}\cmidrule(l){4-5}
Checkpoint & Native & Hadamard & Native & Hadamard\\\midrule
Mamba-1 1.4B & $-0.062\,[-0.070,-0.054]$ & $-0.087\,[-0.102,-0.070]$ & $-0.040\,[-0.053,-0.026]$ & $-0.066\,[-0.083,-0.048]$\\
Mamba-1 2.8B & $-0.070\,[-0.086,-0.054]$ & $-0.078\,[-0.099,-0.054]$ & $-0.029\,[-0.037,-0.022]$ & $-0.037\,[-0.045,-0.031]$\\
Mamba-2 1.3B & $-0.036\,[-0.074,+0.011]$ & $-0.202\,[-0.251,-0.152]$ & $-0.051\,[-0.065,-0.037]$ & $-0.083\,[-0.097,-0.070]$\\
Mamba-2 2.7B & $+0.233\,[+0.184,+0.286]$ & $-0.054\,[-0.078,-0.033]$ & $-0.019\,[-0.032,-0.009]$ & $-0.064\,[-0.070,-0.058]$\\
\bottomrule\end{tabular}\end{adjustbox}
\caption{Row minus Diagonal WikiText-2 NLL, with pointwise 95\% intervals pairing four banks and 62 articles within each checkpoint. Moving across each pair of columns changes the weight basis. Reinvesting FP16 scale savings raises the code payload to about 2.98 bits at the same file cap. Negative differences favor Row.}\label{tab:format-scope}\end{table*}

We next vary the basis in which the weights are quantized and the precision of their scales. For each model we use four paired banks with the native 2.85- and 3.00-bit file sizes as caps.

\paragraph{Rotation.}
Applying the same orthogonal transformation to an input vector and a weight row preserves their dot product. We use a signed block-Hadamard transform and repeat the reconstruction and allocation in the new coordinates. At the lower cap with FP32 scales, the Row penalty on Mamba-2 2.7B is 0.233 nats on these four banks. After rotation Row has an advantage of 0.054 nats (Table~\ref{tab:format-scope}). The paired change is $-0.287\,[-0.343,-0.236]$.

One might expect fewer gate and value demotions after rotation. In fact the number of early gate demotions falls only from 77 to 71, while the number of early value demotions rises from 5 to 169 (Figure~\ref{fig:scope-demotion}). Two effects are relevant here.

First, rotation can distribute a large coordinate over several smaller ones, changing the cost of rounding a tile. We replace one tile at a time in the original model and measure predictive KL on 32 held-out C4 prefixes. For the 82 cases demoted in the native basis, rotation reduces mean two-bit KL from 0.789 to 0.546 millinats ($10^{-3}$ nats). However, 77 of these cases are gates. For 32 cases demoted only after rotation, the change in the benefit of a third bit is inconclusive at $-0.026\,[-0.123,+0.081]$ millinats.

Second, the same bytes may now be worth more elsewhere. Restoring all 169 early value demotions in the rotated model reduces loss by 0.117 nats if we allow the file to grow. To retain the file size, we select equally sized tiles outside the early gate and value rows with the least costly downgrades under Row. Reducing their precision alone increases loss by 0.149 nats. The interaction between the two changes is $-0.030$ nats, leaving a net change of $+0.002\,[-0.012,+0.016]$.

Thus the rotated values do benefit from a third bit. Almost the same benefit is obtained by leaving the bits where Row assigned them. In the native experiment the gates and values were a better use of those bytes. Since the experiments cover different tiles and banks, the difference between them cannot be attributed to rotation alone.

\begin{table*}[t]
\centering\small\setlength{\tabcolsep}{5pt}
\begin{adjustbox}{max width=\textwidth}
\begin{tabular}{@{}llll@{}}
\toprule
Checkpoint & C4 NLL (nats per token) & HellaSwag accuracy (pp) & ARC-Easy accuracy (pp)\\
\midrule
Mamba-1 1.4B & $-0.059\,[-0.070,-0.045]$ & $+1.03\,[+0.61,+1.44]$ & $+0.63\,[-0.18,+1.48]$\\
Mamba-1 2.8B & $-0.053\,[-0.066,-0.041]$ & $+1.27\,[+0.90,+1.66]$ & $+1.12\,[-0.20,+2.47]$\\
Mamba-2 1.3B & $+0.016\,[-0.019,+0.050]$ & $+0.03\,[-0.55,+0.65]$ & $+0.23\,[-1.10,+1.45]$\\
Mamba-2 2.7B & $+0.048\,[+0.010,+0.081]$ & $+0.16\,[-0.24,+0.54]$ & $+0.28\,[-1.03,+1.53]$\\
\bottomrule
\end{tabular}
\end{adjustbox}
\caption{Row minus Diagonal at 2.85 mixer bits in the eight-bank native sweep. Lower C4 loss and higher accuracy in percentage points (pp) favor Row. The paired 95\% intervals adjust over the four checkpoints for each task.}
\label{tab:main-nlp}
\end{table*}

\paragraph{Scale precision.}
Storing a scale in 16-bit floating point (FP16) saves 16 bits per group of 128 weights. On native Mamba-2 2.7B, casting the scales alone changes the Row versus Diagonal difference by less than $10^{-4}$ nats. Spending the saving on weight codes increases the budget from 2.850 to 2.975 mixer bits and reduces Row loss by 0.710 nats $[0.629,0.795]$. This exceeds every difference between rules in Table~\ref{tab:format-scope}. With both rotation and the extra code bits, Row improves on Diagonal by 0.037--0.083 nats across the four models.

\section{The effect on language prediction}
\label{sec:downstream}

We return to the eight banks at 2.85 mixer bits in the native basis. For both Mamba-1 models, the improvement on WikiText-2 extends to C4 and is accompanied by a gain of over one percentage point on HellaSwag (Table~\ref{tab:main-nlp}). On Mamba-2 2.7B, Row increases loss on both corpora, yet the accuracy of the two allocations is much the same on both multiple-choice tasks. We examine this apparent discrepancy by pairing the predictions, first on individual tokens and then on complete answers.

\subsection{Token probabilities and context}

For each bank we order the tokens by the increase in NLL from Diagonal to Row, keeping the target and its history identical for both models. On Mamba-2 2.7B the tenth of tokens with the largest increases accounts for 130\% of the net loss increase on WikiText-2 and 296\% on C4. The shares exceed 100\% because on the remaining nine tenths Row \emph{reduces} loss, by 0.056 and 0.105 nats per token respectively. The WikiText-2 estimate is less precise, with a paired interval of 96--230\%.

The tokens most affected include common punctuation as well as rare word fragments. Even at similar frequencies in the calibration text, a token is more likely to be in this worst tenth towards the end of a sequence. For types seen fewer than ten times, the proportion rises from 11.1\% in the first third of a WikiText-2 window to 22.4\% in the last third. For types seen at least 100 times it rises from 3.3\% to 8.3\%. The corresponding changes on C4 are from 16.5\% to 21.6\% and from 4.8\% to 6.8\%.

\paragraph{Varying the context.}
As the words themselves vary with position, we next hold the words fixed. We take two passages from each of 32 PG-19 books \citep{rae2020compressive} and vary the length of the prefix supplied before scoring the same 128 tokens on four banks.

On unquantized Mamba-2 2.7B the loss is 2.292 and 2.242 nats at 512 and 2,048 tokens, but rises to 6.336 and 10.030 at 4,096 and 8,192. We therefore interpret only the first two lengths, where the Row penalty increases from 0.543 to 1.645 nats. The reversal at 8,192 coincides with the deterioration of the original model and cannot establish a long-context benefit.

Dense Mamba-1 1.4B stays below 2.7 nats throughout. Its Row advantage grows from 0.073 to 0.732 nats between 512 and 8,192 tokens, although four banks give limited precision for this comparison (two-sided sign-flip test, $p=0.125$).

\subsection{Changes in the preferred answer}

A large change in token probability may preserve the preferred answer, while a small change may reverse a close decision. We therefore examine both the highest-scoring answer and the ordering of all options.

Let $c$ be the fraction of all predictions for which Row corrects an error made by Diagonal, $e$ the fraction for which it introduces an error and $w$ the fraction for which the two methods prefer different incorrect answers. Then
\begin{equation}
\begin{aligned}
 \text{change in accuracy} &= c-e,\\
 \text{share changing answers} &= c+e+w.
\end{aligned}
\label{eq:answers}
\end{equation}
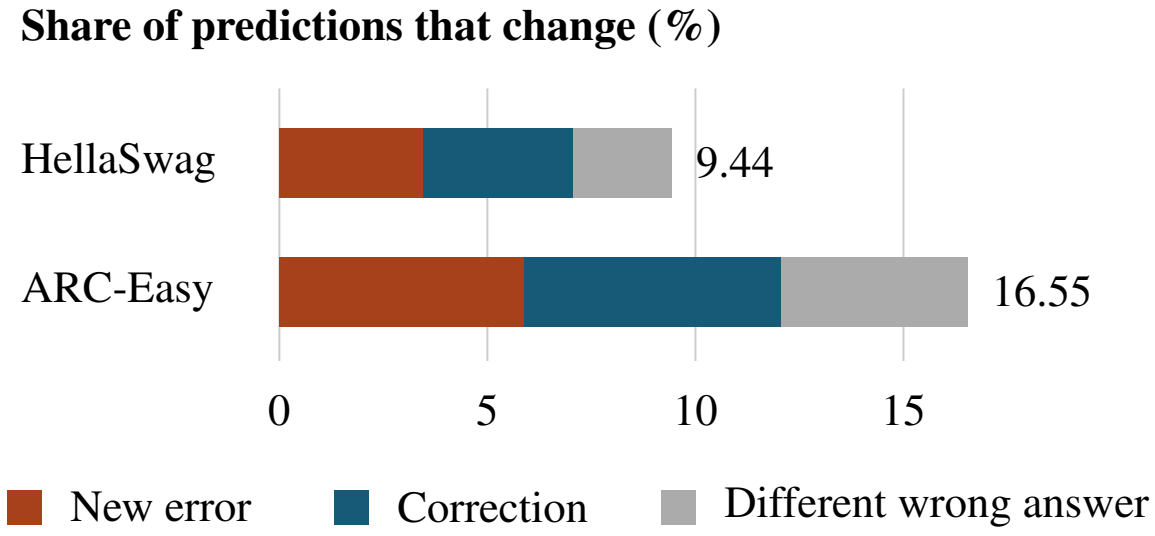
\begin{figure}[t]
\centering
\begin{adjustbox}{max width=\linewidth}
\begin{tikzpicture}[x=1pt,y=1pt,font=\footnotesize]
\node[anchor=west,font=\small\bfseries] at (0,114) {Share of predictions that change (\%)};
\foreach \x in {0,5,10,15}{
 \draw[black!20] ({56+8.4*\x},47)--++(0,55);
 \node at ({56+8.4*\x},37) {\x};}
\foreach \name/\y/\err/\fix/\all in {HellaSwag/87/3.459/3.619/9.44,ARC-Easy/61/5.892/6.176/16.55}{
 \node[anchor=west] at (0,\y) {\name};
 \fill[rust] (56,\y-7) rectangle ({56+8.4*\err},\y+7);
 \fill[inkblue] ({56+8.4*\err},\y-7) rectangle ({56+8.4*(\err+\fix)},\y+7);
 \fill[black!33] ({56+8.4*(\err+\fix)},\y-7) rectangle ({56+8.4*\all},\y+7);
 \node[anchor=west] at ({57+8.4*\all},\y) {\all};}
\fill[rust] (1,14) rectangle ++(7,7);
\node[anchor=west] at (10,17.5) {New error};
\fill[inkblue] (67,14) rectangle ++(7,7);
\node[anchor=west] at (76,17.5) {Correction};
\fill[black!33] (133,14) rectangle ++(7,7);
\node[anchor=west] at (142,17.5) {Different wrong answer};
\end{tikzpicture}
\end{adjustbox}
\caption{Changes in the winning option on Mamba-2 2.7B. The difference between corrections and new errors gives the accuracy gain. All three segments contribute to the share of answers that change.}
\label{fig:turnover}
\end{figure}
On ARC-Easy the 2,376 questions and eight banks give 19,008 paired predictions. Of these, 1,174 change from incorrect to correct, 1,120 from correct to incorrect and 852 from one incorrect answer to another. Thus 3,146 answers change for a net improvement of just 54. On HellaSwag the corresponding counts are 2,907, 2,779 and 1,900 in 80,336 pairs (Figure~\ref{fig:turnover}). The complete ranking changes in 44.91\% of ARC-Easy pairs and 27.16\% of HellaSwag pairs.

\paragraph{The margin between answers.}
We define the margin as the difference in normalized log likelihood between the first and second choices of Diagonal. Within each bank we divide the questions into four groups in order of increasing margin. On ARC-Easy the preferred answer changes in 39.8\% of the closest quarter and 2.1\% of the most widely separated quarter. The corresponding rates on HellaSwag are 31.0\% and 0.04\%.

The small gain in accuracy is concentrated in the closest quarter. On these ARC-Easy questions Row corrects 748 errors and introduces 625, a gain of 123. Over the remaining three quarters it loses 69. HellaSwag shows much the same pattern, with a gain of 157 in the closest quarter and a loss of 29 elsewhere. These comparisons condition on the scores of Diagonal, so the groups would in general differ if we used Row to define the margin.

\paragraph{Generated answers and coreference.}
With four banks for each of the two larger models we also evaluate 144 SQuAD questions \citep{rajpurkar-etal-2016-squad} and 1,267 WinoGrande examples \citep{sakaguchi2020winogrande}. For SQuAD we score the overlap of generated and reference tokens by F1, the harmonic mean of precision and recall, with and without distractor paragraphs. For WinoGrande we measure accuracy in choosing the referent. All six adjusted intervals for the difference include zero.

Adding distractors reduces F1 even for the unquantized models, from 50.5 to 22.4 on Mamba-1 and from 56.7 to 24.5 on Mamba-2. Of the 536 Mamba-2 responses that change on these longer passages, 528 fail to match a reference exactly under either allocation. 

\subsection{Generality and computational cost}

\paragraph{A Transformer comparison.}
To test the effect of rotation beyond Mamba, we quantize the three projections of the gated feed-forward network in all 28 layers of Qwen2.5-1.5B \citep{qwen2025qwen25}. We leave attention and the remaining weights in bfloat16. At 2.85 bits per feed-forward weight on four banks, rotation lowers WikiText-2 loss from 9.392 to 3.521 for Diagonal and from 6.898 to 3.063 for Row. In this case Row already has an advantage in the native basis. Rotation narrows it by 2.036 nats $[1.109,2.799]$.

\paragraph{Fitting and decoding.}
Extracting 512 gradients and scoring the candidates takes a median of 284 seconds per bank on Mamba-1 1.4B and 1,049 on Mamba-2 2.7B. We reuse the scores across budgets. Decoding speed depends on how the weights are unpacked. On an NVIDIA L40S the packed Row model at 3.5 whole-file bits decodes 7.47 tokens per second, compared with 29.15 for the original FP16 model.

\section{Conclusion}
\label{sec:conclusion}

At the tightest budget, allowing errors within a row to cancel improves prediction on both Mamba-1 models. Extending the comparison across rows gives no consistent further gain. On Mamba-2 2.7B in native coordinates, restoring precision to gates and values more than compensates for reducing it elsewhere. After rotation the early values still benefit from extra precision, but the benefit disappears at fixed file size. The allocation rule and the storage format should therefore be evaluated together.

On ARC-Easy, the gain of 54 correct answers conceals 3,146 changes. Reporting corrections and new errors by the margin between the leading options reveals where performance differs. Row gains 123 correct answers on the closest questions and loses 69 on the rest.
\FloatBarrier
\label{pg:p28-main-end}
\clearpage
\section*{Limitations}
\label{pg:p28-limitations}

\paragraph{Models and tasks.}
We compare four English language models from two Mamba generations. They differ in architecture, training history and weights. The results cannot isolate the effect of a particular projection layout or establish a general difference between the two generations. The Qwen experiment covers the feed-forward layers of one Transformer and leaves attention unchanged. Larger models and hybrid architectures remain to be tested.

The PG-19 experiment measures the likelihood of a fixed continuation as we vary the preceding text. The deterioration of the original Mamba-2 2.7B model beyond 2,048 tokens in this experiment limits the interpretation of relative losses there. The experiment neither determines the maximum usable context nor evaluates retrieval. The SQuAD comparison uses 144 questions and short answers. The option margins used to analyze multiple choice require a specified set of candidates.

\paragraph{Scope of the interventions.}
The primary comparison uses eight banks per model. We devised the protection rule on four development banks and tested it on four fresh banks of one model. The calibration documents and C4 sample change, whereas WikiText-2 and the multiple-choice questions are reused. At a fixed file size restoring precision to selected tiles entails changing other tiles. The observed effect is that of the complete exchange.

The format experiment uses four paired banks per model and recomputes the candidate weights in each basis. It cannot isolate which individual coordinates account for the change. Since tile sizes are discrete, matching a file cap across formats may leave different numbers of bytes unused.

\paragraph{Local approximations.}
The lower bound in Appendix~\ref{app:theory} concerns a population Fisher matrix. The experiments estimate scores from observed tokens, with one model-sampled token per prefix in a separate control. Neither score captures interactions across tiles. The single-tile experiments measure changes against the original model and leave open how concurrent errors propagate through recurrent updates. Some changes in predictive KL approach the resolution of reduced-precision inference.

\paragraph{Reproducibility and deployment.}
Using the same documents to reconstruct the candidates can yield different files. Comparing file digests establishes that the bytes differ, but does not determine which numerical or solver operations caused the difference. We therefore compare rules within a shared bank and report the effect of rebuilding it in Appendix~\ref{app:protocol}. The timings apply to the particular formats, devices, kernels and batch settings tested.

\section*{Ethical considerations}
\label{pg:p28-ai-use}
The examples on which a compressed model gives an incorrect answer can change even when accuracy is stable. Our evaluation does not establish how these changes are distributed across user groups. Generative AI assisted with implementation, analysis, writing and figure preparation.

\clearpage
\begingroup
\emergencystretch=1em
\bibliography{fisher_aligned_ssm_references}
\endgroup
\clearpage

\appendix
\makeatletter
\@addtoreset{table}{section}
\@addtoreset{figure}{section}
\makeatother
\renewcommand{\thetable}{\Alph{section}\arabic{table}}
\renewcommand{\thefigure}{\Alph{section}\arabic{figure}}
\providecommand{\theHtable}{}
\providecommand{\theHfigure}{}
\renewcommand{\theHtable}{app.\Alph{section}.\arabic{table}}
\renewcommand{\theHfigure}{app.\Alph{section}.\arabic{figure}}

\raggedbottom
\renewcommand{\dblfloatpagefraction}{0.72}
\noindent\textbf{Guide to the appendices.}
Table~\ref{tab:design} lists the calibration banks used in each comparison. The eight-bank comparison measures the effect of changing the allocation rule. The four-bank comparisons test specific interventions.
\begin{center}
\small
\begin{tabularx}{\linewidth}{@{}c>{\raggedright\arraybackslash}X@{}}
\toprule
& Supporting analysis\\\midrule
\ref{app:theory} & A lower bound for a diagonal approximation and its proof\\[3pt]
\ref{app:protocol} & Reconstructions, file sizes, evaluation, reproducibility and inference costs\\[3pt]
\ref{app:contrasts} & Comparisons across eight banks, uniform precision and allocation exchanges\\[3pt]
\ref{app:mechanism} & Gate and value interventions, changes of basis and precision of scales\\[3pt]
\ref{app:predictive-kl} & Single-tile effects, numerical accuracy and variability of the Fisher scores\\[3pt]
\ref{app:nlp} & Changes in token probabilities and answers, margins and context length\\[3pt]
\ref{app:controls} & Transformer comparison, alternative scoring criteria, calibration size and storage\\
\bottomrule
\end{tabularx}
\end{center}
\noindent The separate numerical supplement gives the fixed-window comparisons, smaller calibration subsets and additional controls on reconstruction and allocation.

\FloatBarrier
\section{Information in a Fisher diagonal}
\label{app:theory}\label{app:information-proof}

Suppose two tiles have the same rounding errors. In one tile the errors reinforce one another. In the other they cancel. If the two tiles also have the same Fisher diagonal, even an allocator that solves its optimization problem exactly may have no way to identify which tile needs more bits.

\begin{theorem}[Diagonal indistinguishability]
\label{thm:diagonal-information}
Let each of two tiles contain $d$ weights, where $8\mid d$. For integers $k\ge1$ and $m-k\ge2$, allow widths $b_i\in\{m-k,\ldots,m+k\}$ subject to $b_1+b_2\le 2m$. For every $\varepsilon\ge0$ there are two Gaussian models with identical reference weights, uniform-rounding candidates, byte costs and Fisher diagonals. For any allocator observing only these quantities, the larger of its two ratios of expected predictive KL to the model-specific minimum is at least
\begin{equation}
\frac{4^k}{1+\frac{\varepsilon}{d+\varepsilon}\,4^{2k}}.
\label{eq:diagonal-lower-bound}
\end{equation}
The expectation includes any randomization by the allocator. Both Fishers are positive definite for $\varepsilon>0$. For $\varepsilon=0$ the minimax ratio is exactly $4^k$, attained by $b_1=b_2=m$.
\end{theorem}

\begin{proof}
Write $\mathbf 1$ for the vector of $d$ ones and $v=(1,-1,\ldots,1,-1)^\top$. Set
\[
P=\mathbf 1\mathbf 1^\top+\varepsilon I,\qquad
R=vv^\top+\varepsilon I.
\]
Use block diagonal Fisher matrices $F_1=\diag(P,R)$ and $F_2=\diag(R,P)$. Both have diagonal entries $1+\varepsilon$ and are positive definite for $\varepsilon>0$. Choose $A_j$ with $A_j^\top A_j=F_j$. The Gaussian model with mean $A_j\theta$ and identity covariance has Fisher $F_j$. Its predictive KL after a perturbation $e$ is exactly $e^\top F_j e/2$.

Set both reference tiles to $\mathbf 1/3$. Rounding to a grid with step $2^{-b}$ gives
\[
e_i(b)=\sigma_b\,\frac{2^{-b}}{3}\mathbf 1,\qquad
\sigma_b=\begin{cases}-1,&b\text{ even},\\+1,&b\text{ odd}.\end{cases}
\]
Indeed, $2^b$ has remainder 1 or 2 modulo 3 according to parity. The nearest integer to $2^b/3$ is unique and fits in a signed $b$-bit code for $b\ge2$. Each tile uses $db/8$ code bytes. A fixed-width field for each scale exponent and precision suffices for this finite grid, so one common file cap implements the constraint on $b_1+b_2$.

Because $v^\top\mathbf 1=0$, the constant residual interacts with the rank-one part of $P$ but cancels in that of $R$. Set $a=d^2+\varepsilon d$ and $c=\varepsilon d$. For assignment $\mathbf b$, the losses are
\[
\begin{aligned}
D_1(\mathbf b)&=(a4^{-b_1}+c4^{-b_2})/18,\\
D_2(\mathbf b)&=(c4^{-b_1}+a4^{-b_2})/18.
\end{aligned}
\]
The two models present the same information to the allocator, so they induce the same distribution of $\mathbf b$. For every feasible assignment,
\[
4^{-b_1}+4^{-b_2}\ge2\cdot4^{-(b_1+b_2)/2}\ge2\cdot4^{-m}.
\]
The larger expected loss is at least the average of the two. Thus
\[
\max_j \E D_j(\mathbf b)
\ge \frac{a+c}{18}4^{-m}\ge\frac{a}{18}4^{-m}.
\]
The model-specific minima coincide by symmetry. Giving $m+k$ bits to the tile with block $P$ and $m-k$ to the other tile bounds this common minimum above by
\[
\frac{a4^{-(m+k)}+c4^{-(m-k)}}{18}.
\]
Dividing the lower bound on the larger expected loss by this upper bound proves Equation~\eqref{eq:diagonal-lower-bound}, since $c/a=\varepsilon/(d+\varepsilon)$. When $\varepsilon=0$, only the tile with block $P$ contributes to KL, so this allocation is optimal. Equal widths then incur exactly $4^k$ times the minimum in either model. For fixed $k$, the lower bound for positive definite matrices approaches this value as $\varepsilon$ decreases to zero.
\end{proof}

\subsection{Conditions for interpreting allocation costs}
\label{app:allocation-conditions}

\paragraph{Interaction strength.}
For a tile with $d$ weights, Cauchy--Schwarz gives $(\sum_i z_{ti})^2\le d\sum_i z_{ti}^2$ for each token. Summing over tokens gives
\[
0\le C_{\rm block}/C_{\rm diag}\le d
\]
whenever the denominator is positive. With Fisher $\mathbf 1\mathbf 1^\top$, a nonzero zero-sum residual attains the lower endpoint and a constant residual attains the upper one. This ratio describes a candidate at one width. Adding the same constant to all widths of a tile leaves every allocation and tie unchanged. What matters for an upgrade from $b$ to $b'$ is the difference $C(u,b)-C(u,b')$ and the extra bytes it requires.

\paragraph{Sampling and prediction.}
An empirical Fisher from $T$ gradients has rank at most $T$. For a fixed residual $e$, however, Block estimates half the second moment of one projection. With independent, identically distributed gradients and a finite fourth moment its variance is $\operatorname{Var}[(g^\top e)^2]/(4T)$. Rank alone cannot order the sampling variances of Row and Block. Appendix~\ref{app:variance-interpolation} varies the gradient sample while keeping the candidates fixed.

The theorem identifies information lost by discarding correlations at the population level. It does not predict which estimated score will perform best on a pretrained checkpoint. The local quadratic approximation, the sum of costs across tiles and the conversion from predictive KL to held-out NLL are separate steps. The isolated replacements in Appendix~\ref{app:kl-replacements} test the first. They cannot establish how simultaneous changes in several layers affect language-model predictions.

\FloatBarrier
\section{Allocation, evaluation and serving protocols}
\label{app:protocol}

\begin{table}[t]
\centering\small
\setlength{\tabcolsep}{3pt}
\begin{tabularx}{\linewidth}{@{}l c >{\raggedright\arraybackslash}X@{}}
\toprule
Comparison & Banks & What varies \\
\midrule
Main sweep & 8 & Three budgets on all four checkpoints \\
Protection & 4 fresh & Which weights regain precision on Mamba-2 2.7B \\
Format study & 4 paired & Basis and scale storage on all four checkpoints \\
\bottomrule
\end{tabularx}
\caption{Calibration banks per checkpoint. We compare rules within each row. Differences between rows can reflect the calibration sample as well as the intervention.}
\label{tab:design}
\end{table}

\subsection{Shared candidates and exact byte accounting}
\label{app:gptq-implementation}\label{app:payload}

\paragraph{Calibration.}
A bank couples one set of candidate reconstructions with one set of scoring examples. We estimate the input second moment of each projection from 8,192 activations on 64 English C4 training documents \citep{raffel2020t5}. A disjoint set of 512 documents supplies one observed next-token gradient per document. The three allocation rules use the same candidates and gradients within a bank.

\paragraph{Tiles and scales.}
We partition mixer projections into tiles of at most 1,024 output rows, keeping the functional groups of fused projections separate. Mamba-1 1.4B and Mamba-1 2.8B have 720 and 1,216 tiles. Mamba-2 1.3B and Mamba-2 2.7B have 624 and 1,024. The primary format uses one FP32 scale per group of up to 128 consecutive input weights in a row. The tied embedding uses eight-bit codes and FP32 row scales. Other fixed weights use bfloat16 (BF16).

The format study used PyTorch 2.3, Transformers 4.53.3, causal-conv1d 1.5.0.post8 and mamba-ssm 2.2.4 on NVIDIA L40S GPUs.

\paragraph{GPTQ reconstruction.}
For each projection, arrange the input activations in the rows of $X$. We form and symmetrize $H=X^\top X/8192$ in FP32. Let $U$ be the upper Cholesky factor satisfying
\[
U^\top U=(H+\lambda I)^{-1},\quad
\lambda=0.01\,\operatorname{mean}(\diag H).
\]
For each $b\in\mathcal B=\{2,3,4,5,6,8\}$ the scale of a group is its maximum absolute original weight divided by $2^{b-1}-1$. We use unit scale for a zero group. The row-scale control treats a whole row as one group.

GPTQ \citep{frantar2023gptq} visits columns in their original order. We round the compensated weight divided by its scale to the nearest integer, breaking ties to even, and clip to the signed code range. For column $j$, divide the difference between compensated and reconstructed weights by $U_{jj}$. Multiplying this vector by the remaining entries of row $j$ of $U$ gives the correction to subtract from later columns. We process 32 columns at a time and carry corrections across scale-group boundaries.

\paragraph{Scoring arithmetic.}
The local GPTQ objective uses FP32 reconstructions. The Fisher scores use residuals after dequantization to BF16. We compute gradient--residual products in FP32 with TensorFloat-32 disabled and accumulate partial sums in 64-bit floating point (FP64). The resulting cost arrays can be reused at multiple budgets.

\paragraph{Reachable byte counts.}
Each tile size $n_u$ is divisible by eight, so $c_{ub}=n_u b/8$ is an integer number of bytes. For a target of $B_{\rm mix}$ bits per mixer weight, set
\[
M=\left\lfloor B_{\rm mix}\sum_u n_u/8\right\rfloor.
\]
Algorithm~\ref{alg:allocator} finds the largest feasible byte count $M^\star$ at most $M$. The bitset has bit $j$ set precisely when the first tiles processed can occupy $j$ bytes.

\newcounter{allocator}
\noindent\begin{minipage}{\columnwidth}
\small
\hrule\medskip
\refstepcounter{allocator}\label{alg:allocator}%
\textbf{Algorithm~\theallocator. Allocation at equal byte counts}\par
\smallskip
\begin{tabularx}{\linewidth}{@{}r>{\raggedright\arraybackslash}X@{}}
1 & Build all GPTQ candidates once. Compute $C_s(u,b)$ for Diagonal, Row and Block using Equations~\eqref{eq:diagonal-cost}, \eqref{eq:row-cost} and~\eqref{eq:block-cost}.\\
2 & Initialize a bitset $R$ with only bit zero set. For each tile $u$, replace $R$ by the bitwise union of the shifts $R\ll c_{ub}$ over $b\in\mathcal B$, dropping bits above $M$.\\
3 & Set $M^\star$ to the highest set index. For each rule $s$, minimize $\sum_u C_s(u,b_u)$ subject to $\sum_u c_{u b_u}=M^\star$.\\
4 & Pack each allocation with scales, tags, headers and fixed tensors. Reopen the files, verify byte counts and evaluate the reloaded models.\\
\end{tabularx}
\par\medskip\hrule
\end{minipage}

\paragraph{Solver and file size.}
The mixed-integer linear program uses one binary variable per tile and width, with one width selected per tile. We set a 120-second limit and a relative objective gap target of $10^{-4}$. The payload equality is exact even when the objective has a nonzero gap. Within a fixed bank, tile layout and format, all non-code bytes are constant, so matching $M^\star$ also matches the file size.

A whole-file cap of $B$ bits per unique model parameter instead allows $\lfloor BN/8\rfloor$ bytes for $N$ parameters, including all overhead. On Mamba-1 1.4B, the 3.5-bit whole-file cap leaves 2.836 bits per weight for the 1,264,582,656 mixer weights. Grouped mixer scales alone cost 0.230 bits per unique parameter. On the 48-article panel, the group-128 Block allocation gives 3.154 NLL at this cap, versus 2.574 for dense and 2.716 for Block at 4.0 whole-file bits. At 4.0 bits Block improves on Diagonal by 0.006 nats per token.

\paragraph{Tile-size control.}
We split the packed candidates at output-row boundaries, keeping their codewords and scales. At each payload the finer partition uses the maximum code spend reachable by the coarser partition. Additional tags and headers cost 264,588 bytes. At 3.00 mixer bits the Block advantage over Diagonal changes from 0.027 to 0.021 nats per token (Table~\ref{tab:tile-size}).

\begin{table*}[!tp]
\centering\small\setlength{\tabcolsep}{3pt}
\begin{adjustbox}{max width=\linewidth}
\begin{tabular}{@{}rrrrrrrrr@{}}
\toprule
Mixer bits & Max.\ rows & Tiles & File bytes & Diagonal & Row & Block & Row $-$ Diagonal & Block $-$ Diagonal\\
\midrule
2.85 & 1,024 & 720 & 602,548,543 & 3.151 & \NA & 3.104 & \NA & $-0.047\,[-0.056,-0.037]$\\
     & 256 & 2,736 & 602,813,131 & 3.149 & 3.109 & 3.108 & $-0.040\,[-0.049,-0.031]$ & $-0.041\,[-0.051,-0.031]$\\
\addlinespace[2pt]
3.00 & 1,024 & 720 & 626,272,575 & 2.948 & \NA & 2.922 & \NA & $-0.027\,[-0.034,-0.019]$\\
     & 256 & 2,736 & 626,537,163 & 2.939 & 2.911 & 2.919 & $-0.028\,[-0.037,-0.020]$ & $-0.021\,[-0.030,-0.012]$\\
\bottomrule
\end{tabular}
\end{adjustbox}
\caption{Tile-size sensitivity on Mamba-1 1.4B, calibration draw 0. WikiText-2 NLL is in nats per token. Intervals pair 48 articles. The code budgets match across layouts, while file sizes include layout-specific metadata. Dashes mark unreported comparisons.}
\label{tab:tile-size}\label{app:tile-size}
\end{table*}

\subsection{Evaluation, uncertainty and reproducibility}
\label{app:reruns}

\paragraph{Evaluation units.}
For each model we score the same targets and answer options across banks and methods, using the public causal language model's logits. The raw WikiText-2 test split supplies 288,729 targets in 62 articles. The primary C4 comparison uses the first 1,048,576 English validation targets in 2,252 documents. We reset state every 2,048 predictions. Adjacent blocks share one input token. The shorter WikiText-2 control gives each of 48 articles equal weight by scoring 512 targets per article.

On HellaSwag we rank the four endings by log likelihood per character for each of 10,042 validation questions from 8,407 sources. On ARC-Easy we rank options by log likelihood per answer token on all 2,376 test questions, breaking ties in the supplied order. We preserve spelling, case and option order across methods.

\paragraph{Paired uncertainty.}
We resample banks and evaluation clusters independently, carrying the same indices through the allocation rules and, for budget comparisons, the payloads. A cluster is a WikiText-2 article, C4 document, HellaSwag source or ARC-Easy question. Let $D_{dja}$ be the sum of token losses for bank $d$, cluster $j$ and allocation $a$. For allocations $a$ and $b$, let $I$ and $J$ index the resampled banks and clusters. If $n_j$ denotes the number of targets in cluster $j$, the resampled NLL difference is
\[
\frac{1}{|I|}\sum_{d\in I}
\frac{\sum_{j\in J}(D_{dja}-D_{djb})}
     {\sum_{j\in J} n_j},
\]
where $I$ and $J$ retain repeated indices. This gives each prediction equal weight. On multiple-choice tasks we replace losses by counts of correct answers, weight questions equally and express accuracy differences in percentage points.

The primary WikiText-2 analysis uses 16,000 replicates and adjusts the 95\% intervals across 36 contrasts (Table~\ref{tab:full-native-wiki}). Adjacent-budget comparisons use 20,000 paired replicates. C4 and multiple-choice comparisons use 10,000 replicates with adjustment across four checkpoints separately for each task and contrast. The intervals describe variation over banks and examples conditional on the checkpoints and procedures evaluated.

\paragraph{Rebuilding candidates.}
Using the same documents does not guarantee byte-identical reconstructions. We checked digests of the repacked files and, when they differed, compared the rules on a common refitted bank (Table~\ref{tab:bank-reproduction}). On the 48-article panel, all eight Mamba-1 1.4B banks reproduced the same files. The largest absolute shift in a single bank's Row minus Diagonal contrast was 0.020 nats on Mamba-1 2.8B, 0.036 on Mamba-2 1.3B and 0.039 on Mamba-2 2.7B. All eight intervals for the mean change in a contrast include zero. The eight-bank study and the format experiment each compare rules within a shared reconstruction. Their four-bank Mamba-2 2.7B native FP32 contrasts are $+0.221$ and $+0.233$ nats, respectively (numerical supplement and Table~\ref{tab:format-scope}). Digests locate a difference between candidate files. The records do not isolate a kernel, device or solver operation as its cause.

\begin{table*}[!tp]
\centering
\footnotesize
\setlength{\tabcolsep}{2pt}
\renewcommand{\arraystretch}{1.06}
\textbf{A. Paired rebuilds on 48 WikiText-2 articles}\par\smallskip
\begin{adjustbox}{max width=\linewidth}
\begin{tabular}{@{}lrrrrr@{}}\toprule
& Matched & \multicolumn{2}{c}{Row $-$ Diagonal} & \multicolumn{2}{c}{Rebuilt minus original contrast [95\% CI]}\\\cmidrule(lr){3-4}\cmidrule(lr){5-6}Checkpoint & banks & Original & Rebuilt & Row $-$ Diagonal & Block $-$ Diagonal\\\midrule
Mamba-1 1.4B & 8/8 & $-0.054$ & $-0.054$ & $0.000\;[0.000,0.000]$ & $0.000\;[0.000,0.000]$\\
Mamba-1 2.8B & 0/8 & $-0.068$ & $-0.066$ & $+0.002\;[-0.014,+0.019]$ & $-0.004\;[-0.028,+0.019]$\\
Mamba-2 1.3B & 4/8 & $+0.026$ & $+0.035$ & $+0.010\;[-0.002,+0.028]$ & $-0.022\;[-0.055,+0.001]$\\
Mamba-2 2.7B & 0/8 & $+0.054$ & $+0.061$ & $+0.008\;[-0.024,+0.035]$ & $+0.016\;[-0.013,+0.049]$\\
\bottomrule\end{tabular}\end{adjustbox}\par\medskip
\textbf{B. Full WikiText-2 differences by candidate-bank origin}\par\smallskip
\begin{adjustbox}{max width=\linewidth}
\begin{tabular}{@{}lllrrr@{}}\toprule
Checkpoint & Candidate bank & Draw IDs & Row $-$ Diagonal & Block $-$ Row & Block $-$ Diagonal\\\midrule
Mamba-1 1.4B & Original & 0--7 & $-0.067$ & $+0.018$ & $-0.049$\\
Mamba-1 2.8B & Refitted & 0--7 & $-0.074$ & $+0.017$ & $-0.057$\\
Mamba-2 1.3B & Original & 0, 1, 4, 5 & $+0.008$ & $+0.012$ & $+0.020$\\
Mamba-2 1.3B & Refitted & 2, 3, 6, 7 & $+0.070$ & $-0.090$ & $-0.020$\\
Mamba-2 2.7B & Refitted & 0--7 & $+0.168$ & $-0.063$ & $+0.105$\\
\bottomrule\end{tabular}\end{adjustbox}\par
\caption{Bank reproducibility at 2.85 mixer bits. Panel A pairs identical construction and scoring IDs. A match requires every checked packed file to reproduce its digest. Differences are rebuilt minus original NLL contrasts, with paired 95\% intervals adjusted across eight comparisons. Panel B groups the banks used for the full-stream estimates by origin. The groups contain different draws. All NLLs and differences are in nats per token.}
\label{tab:bank-reproduction}
\end{table*}

\paragraph{Rescoring identical files.}
On the two larger checkpoints, rescoring the first four banks at 2.85 mixer bits with the same weights changed the WikiText-2 Row minus Diagonal gap by at most 0.00009 nats per token. We also recomputed all 144 bank--method--task evaluations on the first four banks across four checkpoints, three rules and three other tasks. The largest absolute changes in the gap were 0.0002 nats per token on C4, 0.11 points on HellaSwag and 0.42 points on ARC-Easy. The eight-bank results use the recomputed scores for all three tasks.

\paragraph{Sensitivity to the evaluation window.}
The shorter evaluation and the full stream differ in tokenization, available history and weighting. On the same 48 articles and identical targets, supplying an additional 30--1,536 preceding tokens (median 1,129) changes the Row minus Diagonal gap on Mamba-2 2.7B by $+0.138\,[+0.013,+0.278]$ nats. Extending the token-weighted stream from 48 to 62 articles changes the gap by only $+0.002\,[-0.026,+0.038]$ nats. Table~S7 in the numerical supplement gives the intermediate steps.

\subsection{Calibration time and serving costs}
\label{app:deployment}

\paragraph{What can be reused?}
We also time a local baseline, activation-weighted reconstruction error (AWRE), which measures the mean squared difference in projection outputs. Building candidates and scoring them are separate costs (Table~\ref{tab:scoring-cost}). Extracting gradients and projecting all residuals over both scale grids took a median of 284.4 seconds for Mamba-1 1.4B and 1,049.3 seconds for Mamba-2 2.7B. A new byte budget can reuse those scores. Changing the candidate reconstruction requires scoring the new residuals.

\begin{table}[!tbp]\centering\small\setlength{\tabcolsep}{3pt}
\begin{adjustbox}{max width=\linewidth}\begin{tabular}{@{}lrr@{}}\toprule
Phase (seconds) & Mamba-1 1.4B & Mamba-2 2.7B\\\midrule
Build candidate banks & 48.8 & 94.2\\
Stage candidates and AWRE & 18.7 & 56.2\\
Extract gradients & 153.5 & 450.0\\
Project all candidates & 130.4 & 598.2\\
Extraction and projection & 284.4 & 1,049.3\\
\bottomrule\end{tabular}\end{adjustbox}
\caption{Median time over eight banks with 512 predictions each. The combined time is the median of within-bank sums. Timings exclude optimization of the bit assignment, export and evaluation.}
\label{tab:scoring-cost}
\end{table}

\paragraph{Native kernels with four-bit weights.}
We tested Quamba2's group-128 four-bit weight and 16-bit activation (W4A16) kernels for matrices and embeddings \citep{chiang2025quamba2}. On Mamba-1 1.4B we kept the scan in FP16 and disabled rotation. Each mixed allocation promoted one input, two output and four selective modules to FP16, covering 36,175,872 weights. All mixed files occupied 866,181,504 bytes. Selective uses Block only on recurrence projections and Diagonal elsewhere. Raw AWRE gave the lowest NLL in this single-bank comparison, $-0.0036\,[-0.0051,-0.0022]$ nats per token relative to Diagonal (Table~\ref{tab:native}).

\begin{table}[!tbp]\centering\small\setlength{\tabcolsep}{3pt}
\begin{adjustbox}{max width=\linewidth}\begin{tabular}{@{}lrrr@{}}\toprule
Allocation & File bits & NLL & vs.\ Diagonal\\\midrule
Uniform W4 & 4.742 & 2.9331 & \textemdash\\
Diagonal & 5.050 & 2.9201 & 0.0000\\
Row & 5.050 & 2.9210 & $+0.0009$\\
Selective & 5.050 & 2.9216 & $+0.0015$\\
Block & 5.050 & 2.9224 & $+0.0023$\\
Raw AWRE & 5.050 & 2.9165 & $-0.0036$\\\bottomrule
\end{tabular}\end{adjustbox}
\caption{Quamba2 W4A16 on Mamba-1 1.4B, bank 0 and 48 WikiText-2 articles. File bits are per unique parameter. NLL is in nats per token. Uniform W4 uses 52,886,776 fewer bytes, so we omit the paired difference. Row is from a repeat on this bank in which Block scored 2.9223.}
\label{tab:native}
\end{table}

\paragraph{Decoding on the L40S.}
At a 3.5-bit whole-file cap, the packed Row checkpoint decoded 7.47 tokens/s compared with 29.15 for dense FP16. In a separate mixed-bit kernel test, 99.66\% of parameters were read in packed form. Throughput was 7.52--7.77 tokens/s, versus 30.39--30.94 for dense FP16. These measurements concern the tested kernels and hardware.

\FloatBarrier
\section{Comparisons across eight calibration banks}
\label{app:contrasts}\label{app:full-native-matched}

Table~\ref{tab:full-native-wiki} gives the native-basis results with FP32 group scales on all eight banks per checkpoint. The three Fisher rules share the GPTQ reconstruction and serialized byte count within each comparison. All differences use unrounded observations. Negative NLL differences and positive accuracy differences favor the first method named.

\begin{table*}[!tp]\centering\small\setlength{\tabcolsep}{2.6pt}
\begin{adjustbox}{max width=\textwidth}
\begin{tabular}{@{}llrl@{}}\toprule
At 2.85 bits & Block $-$ Diagonal & At 2.85 bits & Block $-$ Diagonal \\\midrule
Mamba-1 1.4B & $-0.049\,[-0.079,-0.023]$ & Mamba-2 1.3B & $-0.0001\,[-0.103,+0.099]$ \\
Mamba-1 2.8B & $-0.057\,[-0.078,-0.031]$ & Mamba-2 2.7B & $+0.105\,[-0.036,+0.248]$ \\
\bottomrule\end{tabular}\end{adjustbox}\par\smallskip\begin{adjustbox}{max width=\linewidth}
\begin{tabular}{@{}lrrrrlll@{}}\toprule
Checkpoint & Bits & Diagonal & Row & Block & Row $-$ Diag. & Block $-$ Row & Block $-$ Diag. \\\midrule
Mamba-1 1.4B & 3.00 & 2.757 & 2.727 & 2.738 & $-0.030\,[-0.044,-0.016]$ & $+0.010\,[+0.006,+0.017]$ & $-0.020\,[-0.034,-0.005]$ \\
 & 3.25 & 2.566 & 2.562 & 2.566 & $-0.004\,[-0.009,+0.002]$ & $+0.003\,[-0.001,+0.008]$ & $-0.0003\,[-0.007,+0.005]$ \\
Mamba-1 2.8B & 3.00 & 2.563 & 2.548 & 2.558 & $-0.015\,[-0.028,-0.005]$ & $+0.010\,[+0.002,+0.018]$ & $-0.005\,[-0.013,+0.003]$ \\
 & 3.25 & 2.417 & 2.409 & 2.412 & $-0.008\,[-0.011,-0.005]$ & $+0.003\,[+0.001,+0.006]$ & $-0.005\,[-0.008,-0.002]$ \\
Mamba-2 1.3B & 3.00 & 2.834 & 2.799 & 2.823 & $-0.035\,[-0.045,-0.025]$ & $+0.024\,[+0.004,+0.044]$ & $-0.011\,[-0.028,+0.006]$ \\
 & 3.25 & 2.617 & 2.615 & 2.619 & $-0.001\,[-0.007,+0.003]$ & $+0.004\,[-0.002,+0.010]$ & $+0.003\,[-0.004,+0.011]$ \\
Mamba-2 2.7B & 3.00 & 2.571 & 2.560 & 2.587 & $-0.011\,[-0.021,+0.001]$ & $+0.027\,[+0.014,+0.051]$ & $+0.017\,[-0.001,+0.051]$ \\
 & 3.25 & 2.408 & 2.405 & 2.411 & $-0.003\,[-0.006,-0.0005]$ & $+0.006\,[+0.001,+0.013]$ & $+0.003\,[-0.003,+0.009]$ \\
\bottomrule\end{tabular}\end{adjustbox}
\caption{WikiText-2 NLL on eight banks, 62 articles and 288,729 targets. Table~\ref{tab:main-native} gives the remaining 2.85-bit results and dense references. Table~\ref{tab:full-uniform} gives uniform three-bit GPTQ at matched bytes. Within each bank and payload the three Fisher rules share candidates and file size. Intervals adjust across all 36 contrasts.}\label{tab:full-native-wiki}\label{tab:full-native-decomposition}
\end{table*}

\subsection{Changing payload and comparing with uniform precision}

Let $G(B)$ be Row minus Diagonal NLL at mixer payload $B$. We form $G(B')-G(B)$ within each bank and article before resampling. For example, increasing the budget from 2.85 to 3.00 mixer bits on Mamba-2 2.7B changes the gap from $+0.168$ to $-0.011$ nats per token, a shift of $-0.179$ (Table~\ref{tab:budget-change}). On the two Mamba-1 checkpoints the shift is positive because the advantage of Row shrinks.

\begin{table}[!tbp]\centering\small
\setlength{\tabcolsep}{1.8pt}

\begin{adjustbox}{max width=\linewidth}
\begin{tabular}{@{}lll@{}}\toprule
Checkpoint & 2.85$\to$3.00 & 3.00$\to$3.25\\\midrule
Mamba-1 1.4B & $+0.037\,[+0.015,+0.061]$ & $+0.026\,[+0.015,+0.036]$\\
Mamba-1 2.8B & $+0.058\,[+0.036,+0.080]$ & $+0.007\,[-0.002,+0.018]$\\
Mamba-2 1.3B & $-0.074\,[-0.174,+0.013]$ & $+0.033\,[+0.024,+0.043]$\\
Mamba-2 2.7B & $-0.179\,[-0.287,-0.068]$ & $+0.008\,[-0.002,+0.017]$\\
\bottomrule\end{tabular}\end{adjustbox}

\caption{Change in the Row minus Diagonal NLL gap as mixer bits increase, in nats per token. The paired 95\% intervals adjust over the four checkpoints separately for each transition.}
\label{tab:budget-change}
\end{table}

At 3.00 mixer bits we can compare the learned allocations with assigning every tile three bits. Row gives a lower mean loss than this uniform rule on all four checkpoints. The adjusted intervals exclude zero for Mamba-1 2.8B and both Mamba-2 checkpoints (Table~\ref{tab:full-uniform}).

\begin{table*}[!tp]\centering\small\setlength{\tabcolsep}{3pt}
\begin{adjustbox}{max width=\textwidth}
\begin{tabular}{@{}lrlll@{}}\toprule
Checkpoint & Uniform & Diagonal $-$ Uniform & Row $-$ Uniform & Block $-$ Uniform\\\midrule
Mamba-1 1.4B & 2.736 & $+0.021\,[+0.0005,+0.046]$ & $-0.009\,[-0.025,+0.008]$ & $+0.001\,[-0.014,+0.019]$\\
Mamba-1 2.8B & 2.564 & $-0.001\,[-0.008,+0.008]$ & $-0.016\,[-0.023,-0.008]$ & $-0.006\,[-0.012,+0.002]$\\
Mamba-2 1.3B & 2.830 & $+0.005\,[-0.012,+0.019]$ & $-0.030\,[-0.047,-0.017]$ & $-0.006\,[-0.025,+0.015]$\\
Mamba-2 2.7B & 2.588 & $-0.018\,[-0.028,-0.009]$ & $-0.029\,[-0.044,-0.011]$ & $-0.001\,[-0.026,+0.035]$\\
\bottomrule\end{tabular}\end{adjustbox}
\caption{Full WikiText-2 NLL relative to uniform three-bit GPTQ. Within each checkpoint and bank the four files have identical code and total byte counts. Negative differences favor mixed precision. Paired 95\% intervals adjust over the twelve comparisons.}\label{tab:full-uniform}
\end{table*}

\subsection{Downstream scores and paired differences}

Table~\ref{tab:full-native-downstream} gives the absolute scores at 2.85 mixer bits. Tables~\ref{tab:main-nlp} and~\ref{tab:external-decomposition} separate the within-row and cross-row changes. On HellaSwag, adding cross-row terms to Row reduces the gain on both Mamba-1 checkpoints. The drop on Mamba-1 2.8B is 0.47 percentage points. On Mamba-2 2.7B the Block minus Row intervals include zero for all three outcomes.

\begin{table*}[!tp]
\centering\small\setlength{\tabcolsep}{3pt}
\begin{adjustbox}{max width=\linewidth}
\begin{tabular}{@{}l*{12}{r}@{}}
\toprule
 & \multicolumn{4}{c}{HellaSwag accuracy (\%)} & \multicolumn{4}{c}{ARC-Easy accuracy (\%)} & \multicolumn{4}{c}{C4 NLL (nats/token)}\\
\cmidrule(lr){2-5}\cmidrule(lr){6-9}\cmidrule(l){10-13}
Checkpoint & Dense & Diag. & Row & Block & Dense & Diag. & Row & Block & Dense & Diag. & Row & Block\\
\midrule
Mamba-1 1.4B & 59.85 & 51.40 & 52.42 & 52.25 & 59.72 & 51.74 & 52.37 & 52.37 & 2.731 & 3.208 & 3.149 & 3.164\\
Mamba-1 2.8B & 66.88 & 59.21 & 60.47 & 60.00 & 63.17 & 55.62 & 56.73 & 56.47 & 2.622 & 3.036 & 2.982 & 2.992\\
Mamba-2 1.3B & 61.18 & 50.90 & 50.93 & 51.35 & 58.25 & 46.93 & 47.15 & 47.93 & 2.707 & 3.359 & 3.375 & 3.377\\
Mamba-2 2.7B & 67.95 & 57.87 & 58.03 & 58.32 & 62.79 & 52.30 & 52.58 & 52.93 & 2.605 & 3.145 & 3.193 & 3.180\\
\bottomrule
\end{tabular}
\end{adjustbox}
\caption{Absolute scores at 2.85 mixer bits. Each quantized entry averages eight calibration banks. Dense is the unquantized reference. The evaluations use all HellaSwag validation questions, all ARC-Easy test questions and 1,048,576 C4 validation targets.}
\label{tab:full-native-downstream}
\end{table*}

\begin{table*}[!tp]\centering\small\setlength{\tabcolsep}{3pt}
\begin{adjustbox}{max width=\textwidth}
\begin{tabular}{@{}llrrr@{}}\toprule
Checkpoint & Contrast & HellaSwag (pp) & ARC-Easy (pp) & C4 (nats/token) \\\midrule
Mamba-1 1.4B & Block $-$ Row & $-0.18\,[-0.57,+0.21]$ & $0.00\,[-0.87,+0.82]$ & $+0.015\,[+0.006,+0.025]$ \\
 & Block $-$ Diagonal & $+0.85\,[+0.39,+1.27]$ & $+0.63\,[-0.41,+1.70]$ & $-0.044\,[-0.060,-0.024]$ \\
Mamba-1 2.8B & Block $-$ Row & $-0.47\,[-0.78,-0.15]$ & $-0.26\,[-1.29,+0.76]$ & $+0.010\,[-0.002,+0.021]$ \\
 & Block $-$ Diagonal & $+0.80\,[+0.42,+1.17]$ & $+0.85\,[-0.17,+1.92]$ & $-0.043\,[-0.053,-0.033]$ \\
Mamba-2 1.3B & Block $-$ Row & $+0.42\,[-0.19,+0.94]$ & $+0.77\,[-0.52,+2.04]$ & $+0.002\,[-0.044,+0.035]$ \\
 & Block $-$ Diagonal & $+0.45\,[-0.24,+1.15]$ & $+1.00\,[-0.35,+2.40]$ & $+0.017\,[-0.019,+0.052]$ \\
Mamba-2 2.7B & Block $-$ Row & $+0.28\,[-0.30,+0.86]$ & $+0.34\,[-0.83,+1.46]$ & $-0.013\,[-0.050,+0.030]$ \\
 & Block $-$ Diagonal & $+0.44\,[-0.04,+0.95]$ & $+0.63\,[-0.57,+1.83]$ & $+0.035\,[-0.010,+0.072]$ \\
\bottomrule\end{tabular}\end{adjustbox}
\caption{Paired Block contrasts at 2.85 mixer bits. The within-row contrast for the same panels appears in Table~\ref{tab:main-nlp}. Paired 95\% intervals resample banks and evaluation clusters and adjust across four checkpoints within each task and contrast.}
\label{tab:external-decomposition}
\end{table*}

\paragraph{Four-bank comparison.}
In the first four banks the Mamba-2 2.7B differences between Row and Diagonal are $+0.221$ and $-0.014$ nats at 2.85 and 3.00 mixer bits. A baseline using tile sizes and precisions alone achieves 49.52\%, 53.93\%, 40.31\% and 57.48\% on HellaSwag at 2.85 bits, in the model order of Table~\ref{tab:full-uniform}. The numerical supplement gives the corresponding results for the other tasks.

\subsection{Exchanging precision counts and rankings}
\label{app:exchange}

Within each projection family, tile shape and scale grouping, we count how many tiles receive each width under each rule. A bipartite assignment then minimizes one rule's cost subject to another rule's counts. Because the tiles in each group cost the same at a given width, all nine combinations occupy the same bytes within a bank (Table~\ref{tab:precision-exchange-analysis}).

Let $L_{ij}$ denote the loss when rule $i$ supplies the counts and rule $j$ supplies the ranking. For a switch from $i$ to $j$ we compute
\[
\begin{aligned}
\Delta_{\rm counts}&=L_{ji}-L_{ii},\\
\Delta_{\rm rank}&=L_{ij}-L_{ii},\\
\Delta_{\rm joint}&=L_{jj}-L_{ii},\\
\Delta_{\rm int}&=\Delta_{\rm joint}
-\Delta_{\rm counts}-\Delta_{\rm rank}.
\end{aligned}
\]
The reference $L_{ii}$ uses a new assignment even when the two rules agree. Reranking each rule's own counts changed four of 96 assignments from the original optimization with free counts. On Mamba-2 2.7B, the resulting joint change from Diagonal to Row is $+0.162$ nats per token, compared with $+0.168$ in the primary sweep. The interaction uses only the reranked assignments.

\begin{table*}[!tp]
\centering\footnotesize\setlength{\tabcolsep}{3pt}
\textbf{A. Full WikiText-2 NLL by source of counts and ranking}\par\smallskip
\begin{adjustbox}{max width=\linewidth}
\begin{tabular}{@{}l*{9}{r}@{}}
\toprule
&\multicolumn{3}{c}{Diagonal counts}&\multicolumn{3}{c}{Row counts}&\multicolumn{3}{c}{Block counts}\\
\cmidrule(lr){2-4}\cmidrule(lr){5-7}\cmidrule(l){8-10}
Checkpoint & D rank & R rank & B rank & D rank & R rank & B rank & D rank & R rank & B rank\\
\midrule
Mamba-1 1.4B & 3.0226 & 3.0353 & 3.0403 & 2.9648 & 2.9556 & 2.9623 & 2.9738 & 2.9676 & 2.9740\\
Mamba-1 2.8B & 2.8351 & 2.8578 & 2.8638 & 2.7559 & 2.7614 & 2.7632 & 2.7698 & 2.7756 & 2.7783\\
Mamba-2 1.3B & 3.4884 & 3.4633 & 3.4250 & 3.5066 & 3.5275 & 3.4839 & 3.5211 & 3.5323 & 3.4883\\
Mamba-2 2.7B & 3.1100 & 3.1748 & 3.1606 & 3.1135 & 3.2718 & 3.1554 & 3.1325 & 3.3118 & 3.2147\\
\bottomrule
\end{tabular}
\end{adjustbox}
\par\medskip
\textbf{B. Changes relative to the initial rule}\par\smallskip
\setlength{\tabcolsep}{2pt}
\begin{adjustbox}{max width=\linewidth}
\begin{tabular}{@{}llrrrr@{}}
\toprule
Checkpoint & Switch & Counts & Ranking & Joint & Interaction\\
\midrule
Mamba-1 1.4B & $D\to B$ & $-0.049\,[-0.080,-0.018]$ & $+0.018\,[-0.002,+0.039]$ & $-0.049\,[-0.080,-0.022]$ & $-0.017\,[-0.040,-0.007]$ \\
 & $R\to B$ & $+0.012\,[-0.003,+0.025]$ & $+0.007\,[-0.002,+0.014]$ & $+0.018\,[+0.003,+0.037]$ & $-0.0003\,[-0.007,+0.005]$ \\
\addlinespace[2pt]
Mamba-1 2.8B & $D\to B$ & $-0.065\,[-0.088,-0.040]$ & $+0.029\,[+0.014,+0.046]$ & $-0.057\,[-0.079,-0.030]$ & $-0.020\,[-0.046,-0.002]$ \\
 & $R\to B$ & $+0.014\,[+0.001,+0.028]$ & $+0.002\,[-0.019,+0.021]$ & $+0.017\,[-0.002,+0.032]$ & $+0.001\,[-0.011,+0.010]$ \\
\addlinespace[2pt]
Mamba-2 1.3B & $D\to B$ & $+0.033\,[-0.069,+0.128]$ & $-0.063\,[-0.166,+0.021]$ & $-0.0001\,[-0.106,+0.100]$ & $+0.031\,[-0.141,+0.179]$ \\
 & $R\to B$ & $+0.005\,[-0.050,+0.057]$ & $-0.044\,[-0.166,+0.026]$ & $-0.039\,[-0.212,+0.066]$ & $-0.0003\,[-0.058,+0.058]$ \\
\addlinespace[2pt]
Mamba-2 2.7B & $D\to B$ & $+0.023\,[-0.049,+0.086]$ & $+0.051\,[-0.002,+0.106]$ & $+0.105\,[-0.038,+0.249]$ & $+0.032\,[-0.094,+0.159]$ \\
 & $R\to B$ & $+0.040\,[-0.021,+0.127]$ & $-0.116\,[-0.233,-0.027]$ & $-0.057\,[-0.206,+0.090]$ & $+0.019\,[-0.033,+0.080]$ \\
\bottomrule
\end{tabular}
\end{adjustbox}
\caption{All count and ranking combinations at 2.85 mixer bits on eight banks per checkpoint. D, R and B denote Diagonal, Row and Block. Entries are nats per token. Panel B gives the switches to Block. Table~\ref{tab:full-exchange-row} gives the four Diagonal-to-Row switches under the same adjustment. The interaction is the joint effect minus the two separate effects. Paired 95\% intervals adjust across all 48 contrasts.}
\label{tab:precision-exchange-analysis}
\end{table*}

Self-reranking changed two tiles for Mamba-1 1.4B Block (bank 0), and six, four and two tiles for Mamba-2 2.7B Row (banks 0, 1 and 6). The improvements in the estimated objective ranged from 0.000826\% to 0.008553\%. Each lay inside the recorded gap to that solve's dual bound. All four assignments spent the same bytes before and after reranking.

\FloatBarrier
\section{Restoring precision and changing the storage format}
\label{app:mechanism}

\subsection{Within-row cancellation and upgrade ranks}
\label{app:tile-upgrades}

A tile can receive a low score at two bits and still be worth upgrading. The relevant comparison is how much the third bit reduces the score per additional byte. We examine both quantities in the original eight banks of GPTQ candidates, using the same calibration text at all six widths. We compute a score ratio only if its denominator exceeds $10^{-12}$ times the median positive cost at that width and scope.

A \emph{demotion} occurs when Row assigns two bits and Diagonal assigns at least three. For each demoted gate or value tile, we look for a tile that both methods keep above two bits. We require the same bank, projection group, shape and depth third, then choose the nearest layer and the nearest starting output row. Controls can serve more than once. Only banks with a match contribute to the paired estimates.

At 2.85 mixer bits, the matched difference in the two-bit Row/Diagonal score ratio is negative on both larger checkpoints (Table~\ref{tab:tile-upgrade-ranks}). The change in upgrade rank is near zero on Mamba-2 2.7B, where Row increases NLL, and much larger on Mamba-1 2.8B, where Row reduces it. The ranking analysis alone therefore leaves open which demotions have consequences for language modeling.

\begin{table*}[!tp]
\centering
\small
\setlength{\tabcolsep}{4pt}
\renewcommand{\arraystretch}{1.06}
\textbf{A. Matched early gate and value tiles}\par\smallskip
\begin{adjustbox}{max width=\linewidth}
\begin{tabular}{@{}llrll@{}}\toprule
Checkpoint & Bits & Banks & Two-bit ratio difference & Upgrade rank shift (pp)\\\midrule
Mamba-1 2.8B & 2.85 & 5/8 & $-0.13\;[-0.23,-0.04]$ & $-10.18\;[-17.28,-3.99]$\\
Mamba-1 2.8B & 3.00 & 7/8 & $-0.07\;[-0.12,-0.03]$ & $-3.23\;[-5.72,-1.20]$\\
Mamba-1 2.8B & 3.25 & 0/8 & --- & ---\\
Mamba-2 2.7B & 2.85 & 8/8 & $-0.05\;[-0.10,-0.02]$ & $+0.05\;[-4.05,+4.65]$\\
Mamba-2 2.7B & 3.00 & 7/8 & $-0.03\;[-0.08,+0.02]$ & $+1.21\;[-2.25,+5.75]$\\
Mamba-2 2.7B & 3.25 & 8/8 & $-0.19\;[-0.26,-0.12]$ & $-0.20\;[-1.54,+1.39]$\\
\bottomrule\end{tabular}\end{adjustbox}\par\medskip
\textbf{B. Spearman correlations across all tiles}\par\smallskip
\begin{adjustbox}{max width=\linewidth}
\begin{tabular}{@{}lrr@{}}\toprule
Checkpoint & Diagonal/Row & Row/Block \\\midrule
Mamba-1 1.4B & 0.70 [0.69, 0.72] & 0.96 [0.94, 0.97]\\
Mamba-1 2.8B & 0.60 [0.57, 0.62] & 0.96 [0.94, 0.97]\\
Mamba-2 1.3B & 0.94 [0.93, 0.95] & 0.93 [0.92, 0.94]\\
Mamba-2 2.7B & 0.94 [0.93, 0.94] & 0.93 [0.93, 0.94]\\
\bottomrule\end{tabular}\end{adjustbox}\par
\caption{Two-to-three-bit upgrades. Panel A compares demoted with retained tiles. Each entry averages the within-bank median difference in either the two-bit score ratio or the change in percentile rank from Diagonal to Row. The bank column gives the fraction of draws with eligible matches. Dashes indicate no matches. Bank-bootstrap intervals adjust for four contrasts at 2.85 mixer bits and are pointwise elsewhere. Panel B ranks all tiles by score reduction per added byte before allocation. It averages correlations over eight banks with pointwise paired 95\% intervals.}
\label{tab:tile-upgrade-ranks}
\end{table*}

The within-stratum percentile ranks obscure the value of a byte elsewhere in the network. For each saved objective and budget we solved the continuous relaxation and divided each tile's two-to-three-bit score improvement per byte by the budget's shadow price. On all 133 early gate/value tile--bank pairs demoted on the eight native Mamba-2 2.7B banks, this ratio exceeded one under Diagonal (median 1.151) and fell below one under Row (median 0.870). The selected widths also minimized the corresponding price-adjusted scores for all 133 pairs, up to numerical tolerance. This retrospectively explains the allocation decisions under their fitted objectives; the separate held-out intervention measures the cost of those decisions.

\paragraph{Do demotions predict loss on new banks?}
Across the eight Mamba-2 2.7B banks at 2.85 mixer bits, the fraction of early gate and value weights demoted by Row had a Spearman correlation of 0.73 with the full WikiText-2 penalty. Leaving out one bank at a time gave a mean absolute error of 0.082 nats per token for a linear regression and 0.102 for the mean of the other seven banks.

We fitted the slope and intercept on all eight banks and used the new schedules to fix four predictions per budget before inspecting their losses. On the four fresh banks, regression and the original mean had errors of 0.113 and 0.140 nats at 2.85 mixer bits, respectively. At 3.00 bits the errors were 0.008 and 0.007. The improvement at the tighter budget did not extend to the higher one.
\subsection{Protecting gates and values at fixed file size}
\label{app:tile-mechanism}

\paragraph{Development banks.}
On the four Mamba-2 2.7B banks used to design the intervention, we traced each tile's layer, projection, shape and assignment at 2.85, 3.00 and 3.25 mixer bits. At each candidate width we recorded squared weight error, squared output error on 512 calibration activations and all three Fisher scores. We separated the fused input projection into gate and value rows ($z,x$) and recurrence rows ($B,C,\Delta$). We examined the output projection separately.

At 2.85 mixer bits we restored demoted tiles in each selected group to their exact Diagonal widths. Starting from Row, we fixed those widths and minimized the Row objective over compensating downgrades elsewhere in the same bank. All five interventions were feasible using downgrades alone. No output tile qualified, so that intervention reproduced Row. Table~\ref{tab:matched-protection} measures the combined effect of restoration and the downgrades that pay for it.

\paragraph{Calibration-error control.}
We grouped demoted tiles by projection, shape and required bit increment. In strata with at least two eligible tiles, we selected the highest quarter, rounded up, by the reduction in calibration output squared error per additional code byte. A fixed hash ordering selected the same number at random in each stratum. Each selection included 10, 10, 14 and 11 tiles in the four banks, with 3, 4, 4 and 3 shared between the selections. The code increments matched exactly at 2,688,000, 2,401,280, 3,425,280 and 2,728,960 bytes, respectively.

\begin{table*}[!tp]\centering\small\setlength{\tabcolsep}{5pt}
\begin{adjustbox}{max width=\textwidth}
\begin{tabular}{@{}lrlrl@{}}\toprule
 & \multicolumn{2}{c}{WikiText-2} & \multicolumn{2}{c}{C4}\\
\cmidrule(lr){2-3}\cmidrule(lr){4-5}
Allocation & NLL & Change from Row & NLL & Change from Row\\\midrule
Diagonal & 3.037 & --- & 3.125 & ---\\
Row & 3.257 & Reference & 3.196 & Reference\\
Block & 3.155 & --- & 3.162 & ---\\\midrule
Row + gate and value & 3.020 & $-0.238\,[-0.360,-0.133]$ & 3.106 & $-0.090\,[-0.111,-0.071]$\\
Row + output & 3.257 & $0.000\,[0.000,0.000]$ & 3.196 & $0.000\,[0.000,0.000]$\\
Row + recurrence & 3.224 & $-0.033\,[-0.053,-0.015]$ & 3.191 & $-0.005\,[-0.013,+0.003]$\\
Row + high calibration error & 3.147 & $-0.110\,[-0.203,-0.042]$ & 3.160 & $-0.036\,[-0.052,-0.025]$\\
Row + matched random & 3.173 & $-0.085\,[-0.155,-0.025]$ & 3.174 & $-0.022\,[-0.028,-0.013]$\\
\bottomrule\end{tabular}\end{adjustbox}
\caption{Development interventions on four Mamba-2 2.7B banks at 2.85 mixer bits. Changes are protected minus Row NLL in nats per token, computed before rounding. Negative changes favor protection. The 95\% intervals adjust across the five interventions within each corpus. Each file occupies 1,130,067,355 bytes.}\label{tab:matched-protection}
\end{table*}

After inspecting the results we compared gate and value protection directly with Diagonal. The remaining NLL difference was $-0.017$ $[-0.047,+0.015]$ on WikiText-2 and $-0.019$ $[-0.037,-0.007]$ on C4, with pointwise 95\% intervals.

\paragraph{Four fresh banks.}
We fixed the gate and value rule before constructing four new banks. The new construction and scoring documents and the independent C4 evaluation shard did not overlap the corresponding development documents. We reused the full WikiText-2, HellaSwag and ARC-Easy panels. Table~\ref{tab:prospective-gate-all} gives the seven allocations and the attainable restoration budgets. In particular, recurrence protection could spend only 0.31 of the 8.85~MB restored by the gate and value rule at 2.85 mixer bits.

For protection minus Row on WikiText-2 at 2.85 mixer bits, the pointwise interval was $[-0.417,-0.180]$ nats per token. Adjusting jointly over the two prespecified payloads gave $[-0.439,-0.171]$. At 3.00 mixer bits the intervals agree at the reported precision. Table~\ref{tab:prospective-gate-protection} reports the paired contrasts, with positive changes indicating higher accuracy on both multiple-choice tasks.

\begin{table*}[!tp]\centering\small
\begin{adjustbox}{max width=\textwidth}\begin{tabular}{llrrrrrr}\toprule
Mixer bits & Allocator & WikiText-2 & C4 & HellaSwag & ARC-Easy & Restored MB & Withheld MB\\\midrule
2.85 & Diagonal & 3.120 & 3.166 & 58.04 & 53.00 & -- & --\\
2.85 & Row & 3.419 & 3.228 & 58.02 & 53.45 & -- & --\\
2.85 & Block & 3.303 & 3.217 & 58.16 & 53.51 & -- & --\\
2.85 & Gate/value & 3.134 & 3.155 & 58.59 & 54.36 & 8.85 & 0.00\\
2.85 & Random & 3.395 & 3.220 & 57.95 & 53.07 & 8.85 & 0.00\\
2.85 & Activation error & 3.190 & 3.173 & 58.54 & 53.97 & 8.85 & 0.00\\
2.85 & Recurrence & 3.336 & 3.216 & 57.99 & 53.39 & 0.31 & 8.54\\
\addlinespace
3.00 & Diagonal & 2.573 & 2.878 & 62.96 & 56.30 & -- & --\\
3.00 & Row & 2.556 & 2.869 & 63.19 & 56.45 & -- & --\\
3.00 & Block & 2.582 & 2.885 & 62.97 & 56.39 & -- & --\\
3.00 & Gate/value & 2.556 & 2.869 & 63.16 & 56.23 & 0.57 & 0.00\\
3.00 & Random & 2.555 & 2.870 & 63.09 & 56.18 & 0.57 & 0.00\\
3.00 & Activation error & 2.557 & 2.870 & 63.07 & 56.34 & 0.57 & 0.00\\
3.00 & Recurrence & 2.556 & 2.869 & 63.17 & 56.44 & 0.10 & 0.47\\
\bottomrule\end{tabular}\end{adjustbox}
\caption{Prospective comparison on four fresh Mamba-2 2.7B banks. Corpus columns give NLL in nats per target, including 1,048,576 targets in the independent C4 shard. HellaSwag and ARC-Easy report accuracy (\%). Restored MB measures the mean increment in protected codes. Withheld MB is the shortfall from the gate and value increment. Dashes mark unprotected allocations. Final file sizes match within each payload.}\label{tab:prospective-gate-all}
\end{table*}

\subsection{Basis rotation and scale precision}
\label{app:format-controls}

The format comparison uses four paired calibration banks per checkpoint. A signed block-Hadamard transform rotates the input and weight rows of each quantized projection together. This preserves dense outputs in exact arithmetic. We rebuild the GPTQ candidates and compute their scores in each basis.

The two caps in Table~\ref{tab:format-factorial} are the file sizes achieved by the native FP32-scale implementation at 2.85 and 3.00 mixer bits. Each format uses the same file size across all three Fisher rules. Rotated files leave 15,949 bytes unused on Mamba-1 1.4B and 4,685 on Mamba-2 2.7B because the next discrete precision change does not fit. Reproducing the native Mamba-2 2.7B files at 2.85 mixer bits required rerunning two banks on one device. All three byte checks then agreed in each bank.

\paragraph{Separating storage from allocation.}
We first cast the scales to FP16 without changing the width of any tile. Every NLL change rounds to zero at three decimal places. Reinvesting the saved bytes buys approximately 0.125 extra mixer bits per weight. We rescore the cast reconstructions and solve the allocation again. On Mamba-2 2.7B at the lower cap, reinvestment reduced native-basis Row NLL by 0.710 nats per token and Diagonal NLL by 0.459 (Table~\ref{tab:format-cast-control}).

\begin{table*}[!tp]
\centering\footnotesize\setlength{\tabcolsep}{2.6pt}
\textbf{A. Both file caps, Mamba-1 1.4B and Mamba-2 2.7B}\par\smallskip
\begin{adjustbox}{max width=\textwidth}\begin{tabular}{@{}llrrrrrrr@{}}\toprule
Model & Basis & File bytes & Slack & FP32 & FP16 & \multicolumn{3}{c}{NLL (FP32 / reinvested FP16)} \\\cmidrule(l){7-9}
 &  &  &  & Bits & Bits & Diagonal & Row & Block \\\midrule
Mamba-1 1.4B & Native & 602,548,543 & 0 & 2.8499 & 2.9749 & 3.011 / 2.792 & 2.949 / 2.751 & 2.968 / 2.769 \\
 & Rotated & 602,532,594 & 15,949 & 2.8498 & 2.9748 & 2.925 / 2.737 & 2.837 / 2.672 & 2.864 / 2.682 \\
Mamba-2 2.7B & Native & 1,130,067,355 & 0 & 2.8500 & 2.9750 & 3.071 / 2.612 & 3.304 / 2.593 & 3.165 / 2.624 \\
 & Rotated & 1,130,062,670 & 4,685 & 2.8500 & 2.9750 & 2.850 / 2.537 & 2.796 / 2.473 & 2.770 / 2.488 \\
\bottomrule\end{tabular}\end{adjustbox}\par\smallskip\begin{adjustbox}{max width=\linewidth}
\begin{tabular}{llrrrrrrr}\toprule
Basis & Scales & File bytes & Slack & Bits & Diagonal & Row & Block & Row $-$ Diagonal \\\midrule
\multicolumn{9}{l}{\textit{Mamba-1 1.4B, native 3.00 mixer bits, shared cap 626,272,575 bytes}} \\
Native & FP32 & 626,272,575 & 0 & 3.0000 & 2.758 & 2.728 & 2.736 & $-0.030$ [$-0.045$, $-0.016$] \\
Native & FP16 & 626,272,575 & 0 & 3.1250 & 2.630 & 2.618 & 2.623 & $-0.012$ [$-0.016$, $-0.007$] \\
Rotated & FP32 & 626,256,626 & 15,949 & 2.9999 & 2.708 & 2.649 & 2.658 & $-0.059$ [$-0.071$, $-0.045$] \\
Rotated & FP16 & 626,256,626 & 15,949 & 3.1249 & 2.596 & 2.575 & 2.582 & $-0.021$ [$-0.025$, $-0.017$] \\
\multicolumn{9}{l}{\textit{Mamba-2 2.7B, native 3.00 mixer bits, shared cap 1,178,287,515 bytes}} \\
Native & FP32 & 1,178,287,515 & 0 & 3.0000 & 2.570 & 2.554 & 2.578 & $-0.016$ [$-0.018$, $-0.013$] \\
Native & FP16 & 1,178,287,515 & 0 & 3.1250 & 2.465 & 2.459 & 2.469 & $-0.006$ [$-0.010$, $-0.002$] \\
Rotated & FP32 & 1,178,282,830 & 4,685 & 3.0000 & 2.487 & 2.455 & 2.466 & $-0.032$ [$-0.039$, $-0.025$] \\
Rotated & FP16 & 1,178,282,830 & 4,685 & 3.1250 & 2.415 & 2.399 & 2.405 & $-0.016$ [$-0.020$, $-0.012$] \\
\bottomrule\end{tabular}\end{adjustbox}
\par\medskip\textbf{B. Both file caps, Mamba-1 2.8B and Mamba-2 1.3B}\par\smallskip
\begin{adjustbox}{max width=\linewidth}\begin{tabular}{@{}lllr rrrr@{}}\toprule
Checkpoint & Native cap & Format & Actual mixer bits & Bytes & Diagonal & Row & Block\\\midrule
Mamba-1 2.8B & 2.85 & Native FP32 & 2.8500 & 1,165,359,592 & 2.836 & 2.766 & 2.788\\
Mamba-1 2.8B & 2.85 & Native FP16 & 2.9765 & 1,165,359,592 & 2.593 & 2.564 & 2.583\\
Mamba-1 2.8B & 2.85 & Hadamard FP32 & 2.8499 & 1,165,339,547 & 2.746 & 2.668 & 2.681\\
Mamba-1 2.8B & 2.85 & Hadamard FP16 & 2.9764 & 1,165,339,547 & 2.543 & 2.506 & 2.520\\
Mamba-1 2.8B & 3.00 & Native FP32 & 3.0000 & 1,214,716,392 & 2.565 & 2.544 & 2.560\\
Mamba-1 2.8B & 3.00 & Native FP16 & 3.1265 & 1,214,716,392 & 2.474 & 2.455 & 2.464\\
Mamba-1 2.8B & 3.00 & Hadamard FP32 & 2.9999 & 1,214,696,347 & 2.520 & 2.488 & 2.499\\
Mamba-1 2.8B & 3.00 & Hadamard FP16 & 3.1264 & 1,214,696,347 & 2.443 & 2.427 & 2.431\\
Mamba-2 1.3B & 2.85 & Native FP32 & 2.8499 & 586,260,601 & 3.544 & 3.509 & 3.532\\
Mamba-2 1.3B & 2.85 & Native FP16 & 2.9749 & 586,260,601 & 2.911 & 2.860 & 2.885\\
Mamba-2 1.3B & 2.85 & Hadamard FP32 & 2.8498 & 586,244,652 & 3.139 & 2.937 & 2.945\\
Mamba-2 1.3B & 2.85 & Hadamard FP16 & 2.9748 & 586,244,652 & 2.745 & 2.661 & 2.668\\
Mamba-2 1.3B & 3.00 & Native FP32 & 3.0000 & 609,509,497 & 2.845 & 2.807 & 2.831\\
Mamba-2 1.3B & 3.00 & Native FP16 & 3.1250 & 609,509,497 & 2.686 & 2.681 & 2.688\\
Mamba-2 1.3B & 3.00 & Hadamard FP32 & 2.9999 & 609,493,548 & 2.687 & 2.634 & 2.642\\
Mamba-2 1.3B & 3.00 & Hadamard FP16 & 3.1249 & 609,493,548 & 2.581 & 2.567 & 2.572\\
\bottomrule\end{tabular}\end{adjustbox}
\caption{Storage and WikiText-2 NLL in nats per token on four paired banks per model. Each cap is the native file size at 2.85 or 3.00 mixer bits with FP32 scales. FP16 always reinvests the savings in codes. Panel A gives 2.85-bit results as pairs (FP32 / FP16), followed by the 3.00-bit results with 95\% intervals for Row minus Diagonal. Slack is unused space in bytes. Panel B lists the other two models by format. Table~\ref{tab:format-scope} compares all four models at the lower cap.}
\label{tab:format-factorial}\label{tab:format-extension-levels}
\end{table*}

\begin{table*}[!tp]\centering\small
\setlength{\tabcolsep}{4pt}
\begin{adjustbox}{max width=\textwidth}
\begin{tabular}{@{}llrrr@{}}\toprule
Native mixer bits & Basis & Diagonal & Row & Block\\\midrule
\multicolumn{5}{@{}l}{\emph{Mamba-1 1.4B}} \\
2.85 & Native & $-0.219\,[-0.233,-0.206]$ & $-0.198\,[-0.217,-0.182]$ & $-0.198\,[-0.218,-0.179]$\\
2.85 & Hadamard & $-0.187\,[-0.195,-0.179]$ & $-0.165\,[-0.176,-0.154]$ & $-0.181\,[-0.205,-0.157]$\\
3.00 & Native & $-0.128\,[-0.142,-0.111]$ & $-0.109\,[-0.118,-0.101]$ & $-0.113\,[-0.123,-0.104]$\\
3.00 & Hadamard & $-0.112\,[-0.125,-0.099]$ & $-0.073\,[-0.081,-0.066]$ & $-0.076\,[-0.083,-0.068]$\\
\midrule
\multicolumn{5}{@{}l}{\emph{Mamba-2 2.7B}} \\
2.85 & Native & $-0.459\,[-0.503,-0.414]$ & $-0.710\,[-0.795,-0.629]$ & $-0.541\,[-0.616,-0.474]$\\
2.85 & Hadamard & $-0.313\,[-0.334,-0.292]$ & $-0.323\,[-0.350,-0.294]$ & $-0.282\,[-0.306,-0.258]$\\
3.00 & Native & $-0.105\,[-0.112,-0.097]$ & $-0.095\,[-0.102,-0.089]$ & $-0.109\,[-0.119,-0.100]$\\
3.00 & Hadamard & $-0.073\,[-0.078,-0.067]$ & $-0.057\,[-0.061,-0.052]$ & $-0.061\,[-0.065,-0.056]$\\
\bottomrule\end{tabular}\end{adjustbox}
\caption{Change in full WikiText-2 NLL after reinvesting FP16 scale savings, relative to casting the scales at fixed widths. The separate fixed-width cast minus FP32 contrast is $0.000\,[0.000,0.000]$ for all 24 entries at the displayed precision. Brackets give paired 95\% bank-and-article bootstrap intervals in nats per token.}
\label{tab:format-cast-control}
\end{table*}

\paragraph{How much does rotation change the relative performance of Row?}
Let $g$ denote Row minus Diagonal NLL within one format. At the lower cap with FP32 scales, the paired change $g_{\mathrm{Hadamard}}-g_{\mathrm{native}}$ for Mamba-2 2.7B was $-0.287$ nats per token (pointwise 95\% interval $[-0.343,-0.236]$). With FP16 reinvestment it was $-0.045$ $[-0.061,-0.022]$ for Mamba-2 2.7B and $-0.025$ $[-0.035,-0.017]$ for Mamba-1 1.4B. The latter intervals adjust across eight basis comparisons.

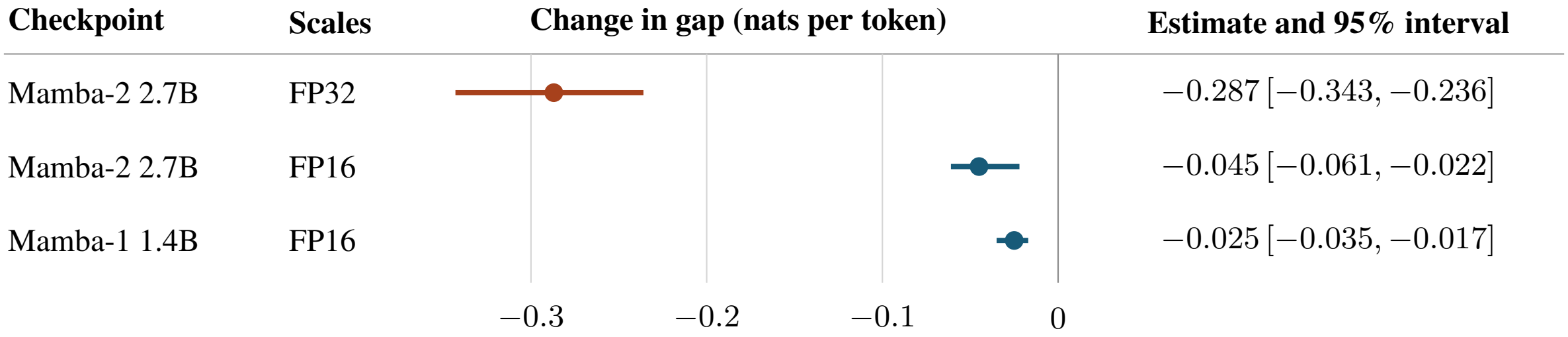
\begin{figure*}[!tp]
\centering
\begin{adjustbox}{max width=\textwidth}
\begin{tikzpicture}[x=1pt,y=1pt,font=\small,inner sep=1pt]
\node[anchor=west,font=\small\bfseries] at (0,91) {Checkpoint};
\node[anchor=west,font=\small\bfseries] at (80,91) {Scales};
\node[font=\small\bfseries] at (209,91) {Change in gap (nats per token)};
\node[font=\small\bfseries] at (377,91) {Estimate and 95\% interval};
\draw[black!40] (0,82)--(444,82);
\foreach \tick in {-0.3,-0.2,-0.1,0}{
  \draw[black!16] ({300+500*\tick},17)--++(0,65);
  \node[font=\footnotesize] at ({300+500*\tick},7) {$\tick$};}
\draw[black!45] (300,17)--(300,82);
\foreach \y/\checkpoint/\scales/\estimate/\lower/\upper/\colour in {
  71/Mamba-2 2.7B/FP32/-0.287/-0.343/-0.236/rust,
  50/Mamba-2 2.7B/FP16/-0.045/-0.061/-0.022/inkblue,
  29/Mamba-1 1.4B/FP16/-0.025/-0.035/-0.017/inkblue}{
  \node[anchor=west] at (0,\y) {\checkpoint};
  \node[anchor=west] at (80,\y) {\scales};
  \draw[\colour,line width=1.5pt] ({300+500*(\lower)},\y)--({300+500*(\upper)},\y);
  \fill[\colour] ({300+500*(\estimate)},\y) circle (2.65);
  \node at (377,\y) {$\estimate\, [\lower,\upper]$};}
\end{tikzpicture}
\end{adjustbox}
\caption{Effect of rotation on WikiText-2 loss at the 2.85-bit cap. We subtract Diagonal loss from Row loss in each basis and plot the change in this gap after rotation, averaged over four paired banks. Negative values indicate that rotation improves the relative performance of Row. The FP32 interval is pointwise. The FP16 experiments reinvest the scale savings and adjust the intervals for eight comparisons.}
\label{fig:format-interaction}
\end{figure*}

Figure~\ref{fig:format-interaction} compares the changes in the Row advantage under rotation for the combinations of checkpoint and scale precision with reported intervals.

\paragraph{Tracking the same tiles.}
We matched serialized assignments by projection parameter, starting row and shape. Early tiles lie in layers 0--15 of 64. In each bank, both bases and scale policies use the same construction and scoring documents. Table~\ref{tab:rotation-demotion} counts demotions relative to Diagonal in the corresponding format. It also follows the 82 early cases demoted in native FP32. After rotation, 71 of those 82 still received two bits under Row but only 42 remained demotions. The other 29 also received two bits under the rotated Diagonal rule.

\begin{table*}[!tp]\centering\small\setlength{\tabcolsep}{3.5pt}
\begin{tabular}{@{}lrrrrrr@{}}\toprule
Basis and scales & Mixer bits & Early $z$ & Early $x$ & All $z,x$ & Row still 2-bit & Still demoted\\\midrule
Native FP32 & 2.850 & 77/320 & 5/320 & 112/2,560 & 82/82 & 82/82\\
Hadamard FP32 & 2.850 & 71/320 & 169/320 & 323/2,560 & 71/82 & 42/82\\
Native FP16 reinvested & 2.975 & 9/320 & 3/320 & 12/2,560 & 1/82 & 1/82\\
Hadamard FP16 reinvested & 2.975 & 1/320 & 47/320 & 48/2,560 & 0/82 & 0/82\\
\bottomrule\end{tabular}
\caption{Gate ($z$) and value ($x$) demotions on four Mamba-2 2.7B banks. Each tile counts once per bank. A demotion requires two bits under Row and at least three under Diagonal in the same format. The final columns track the 82 original early demotions. Fixed-width FP16 casts preserve all FP32 assignments.}\label{tab:rotation-demotion}
\end{table*}

The early gate and value rows supplied 82 of 112 demotions in native FP32 and 240 of 323 after rotation. Later layers accounted for the other 30 and 83 cases. Figure~\ref{fig:scope-demotion} shows the early demotions by weight type. Reinvesting the FP16 savings left only 12 and 48 demotions, respectively, all in early layers.

\subsection{Joint changes to the rotated value tiles}

For each bank we identify the early value tiles that Row assigned two bits and Diagonal assigned three (Table~\ref{tab:p28-rotation-followup}). We restore the whole set on Row, demote it on Diagonal and change the matched donor tiles separately. Only the compensated Row comparison preserves the original byte budget. Allocations vary across banks, so the 169 observations count tile--bank pairs.

\begin{table}[t]
\centering\small
\begin{adjustbox}{max width=\linewidth}\setlength{\tabcolsep}{3.0pt}\begin{tabular}{@{}lrr@{}}
\toprule
Intervention & $\Delta$ NLL & 95\% CI \\
\midrule
Restore value on Row & $-0.117$ & $[-0.133,-0.100]$ \\
Restore at matched bytes & $+0.002$ & $[-0.012,+0.016]$ \\
Demote value on Diagonal & $+0.100$ & $[+0.072,+0.128]$ \\
Demote donors on Row & $+0.149$ & $[+0.118,+0.183]$ \\
Interaction & $-0.030$ & $[-0.046,-0.016]$ \\
\bottomrule
\end{tabular}\end{adjustbox}
\caption{Joint interventions on the 169 early value tiles demoted in the four Hadamard banks. Restoration on Row and demotion on Diagonal vary the budget. The matched-byte replacement removes the added storage using the cheapest equal-size donors outside the early gate/value rows. Intervals adjust over five contrasts. All intervals pair four banks and 62 articles.}
\label{tab:p28-rotation-followup}
\end{table}

\section{Predictive KL and the accuracy of the scores}
\label{app:predictive-kl}

We first measure the change in the model's output when a single tile is quantized. This separates the local accuracy of the scores from the effect of changing all the tiles together. We then examine how the estimated scores depend on the sample of gradients.
\subsection{Predictive KL for a single tile}
\label{app:kl-replacements}

For a prefix $t$, write $p_{\theta,t}$ for the dense next-token distribution and $p_{\theta_{u,b},t}$ for the distribution after replacing only tile $u$ by its decoded $b$-bit candidate. The mean predictive change across $T$ prefixes is
\begin{equation}
 C_{\rm KL}(u,b)=\frac{1}{T}\sum_t
 \KL(p_{\theta,t}\,\|\,p_{\theta_{u,b},t}).
 \label{eq:direct-kl}
\end{equation}
The KL averages over the dense vocabulary distribution. Empirical Fisher scores use the observed next token \citep{kunstner2019empirical,martens2020fisher}. A third quantity, held-out NLL, evaluates all replacements together on the observed text.

\paragraph{What rotation changes on the original demotions.}
For the 82 original early demotions, the mean two-bit Diagonal calibration score rose from 1.389 to 1.909 millinats after rotation. Direct two-bit KL on 32 held-out C4 prefixes fell from 0.789 to 0.546 millinats, a reduction of about 31\% (Table~\ref{tab:basis-probe-kl}). This estimate concerns the same 77 gate and five value cases in both bases.

In the 32 sampled cases demoted only after rotation, the change in the benefit of upgrading from two to three bits was $-0.026$ millinats $[-0.123,+0.081]$. Thus the isolated measurements give evidence of lower predictive damage on the original demotions. They do not establish the cost of all 169 value demotions in the rotated allocation or explain how their errors interact in a recurrent state.

\begin{table*}[!tp]\centering\small\setlength{\tabcolsep}{5pt}
\begin{adjustbox}{max width=\textwidth}
\begin{tabular}{@{}lrrrl@{}}\toprule
Tile set & Native 2-bit & Hadamard 2-bit & Benefit (native / rotated) & Change in benefit\\\midrule
Native demotions (82) & 0.789 & 0.546 & 0.712 / 0.468 & $-0.243\,[-0.536,-0.084]$\\
Rotated-only sample (32) & 0.507 & 0.474 & 0.447 / 0.421 & $-0.026\,[-0.123,+0.081]$\\
\bottomrule\end{tabular}\end{adjustbox}
\caption{Single-tile FP32 predictive KL in millinats ($10^{-3}$ nats) over 32 held-out C4 prefixes on four Mamba-2 2.7B banks at 2.85 mixer bits. Upgrade benefit is two-bit KL minus three-bit KL. The final column compares that benefit across bases (Hadamard minus native) with a paired interval. All contrasts use unrounded values.}\label{tab:basis-probe-kl}
\end{table*}

\paragraph{Precision of the forward pass.}
A separate test uses two banks each for Mamba-2 2.7B and Mamba-1 2.8B. We sampled Mamba-2 tiles across depths and projection groups and selected Mamba-1 counterparts by group, depth and, where possible, shape. There were eight Mamba-2 tiles per bank and eight and six Mamba-1 counterparts. The 30 cases share 64 held-out C4 prefixes of 128 tokens each. Exact document checks found no overlap of the 2,304 fitting documents or 64 prefixes with the 2,252 C4 evaluation documents or 62 WikiText-2 articles.

We compared full-vocabulary distributions at the final prefix position and accumulated KL in FP64. The calibration comparison used the stored Block scores, which already incorporate $1/(2T)$ for $T=512$ gradients. Under BF16 execution, the mean two-bit discrepancy between direct KL and Block on Mamba-2 was 3.205 and 3.242 millinats in the two banks. The input-minus-recurrence contrasts in that discrepancy were $+0.38$ $[-0.23,+1.10]$ and $+0.01$ $[-0.63,+0.68]$ millinats, respectively. These paired intervals resample tiles and shared prefixes within bank.

Dense repeats, identity patches and restorations gave zero KL on every case. Yet even at eight bits the mean KL under BF16 execution was about 0.0033 nats on Mamba-2 and 0.0026 on Mamba-1. FP32 execution reduced both to below $3\times10^{-8}$ nats (Table~\ref{tab:kl-numerics}). The BF16 measurement therefore has limited sensitivity to small edits.

To test local quadratic scaling, we multiplied the two-bit residual by $\alpha$ before patching. We fitted log--log slopes against both $\alpha$ and the norm of the realized displacement. Both slopes were near zero under BF16 and near two under FP32 on both checkpoints. The FP32 result supports a quadratic approximation in the tested small-perturbation range. It does not imply that this approximation is accurate at the full two-bit residual.

\begin{table*}[!tp]
\centering
\footnotesize
\setlength{\tabcolsep}{2pt}
\renewcommand{\arraystretch}{1.06}
\textbf{A. Dense-to-single-tile predictive KL ($10^{-3}$ nats)}\par\smallskip
\begin{adjustbox}{max width=\linewidth}
\begin{tabular}{@{}lrrrr@{}}\toprule
 & \multicolumn{2}{c}{Mamba-2 2.7B} & \multicolumn{2}{c}{Mamba-1 2.8B}\\
\cmidrule(lr){2-3}\cmidrule(lr){4-5}
Control or width & BF16 & FP32 & BF16 & FP32\\\midrule
Repeat & 0 & 0 & 0 & 0\\
Identity & 0 & 0 & 0 & 0\\
\midrule
2 bits & \shortstack[r]{3.56\\{[2.81, 4.43]}} & \shortstack[r]{0.347\\{[0.190, 0.531]}} & \shortstack[r]{3.26\\{[2.69, 3.86]}} & \shortstack[r]{0.331\\{[0.130, 0.655]}}\\[4pt]
3 bits & \shortstack[r]{3.28\\{[2.61, 4.07]}} & \shortstack[r]{0.0394\\{[0.0215, 0.0605]}} & \shortstack[r]{2.76\\{[2.29, 3.28]}} & \shortstack[r]{0.0303\\{[0.0133, 0.0526]}}\\[4pt]
4 bits & \shortstack[r]{3.24\\{[2.52, 4.13]}} & \shortstack[r]{0.00862\\{[0.00460, 0.0138]}} & \shortstack[r]{2.61\\{[2.17, 3.09]}} & \shortstack[r]{0.00618\\{[0.00263, 0.0109]}}\\[4pt]
6 bits & \shortstack[r]{3.30\\{[2.63, 4.07]}} & \shortstack[r]{0.000391\\{[0.000206, 0.000610]}} & \shortstack[r]{2.65\\{[2.19, 3.13]}} & \shortstack[r]{0.000397\\{[0.000134, 0.000996]}}\\[4pt]
8 bits & \shortstack[r]{3.28\\{[2.57, 4.13]}} & \shortstack[r]{$2.61\times10^{-5}$\\{[$1.38\times10^{-5}$, $4.15\times10^{-5}$]}} & \shortstack[r]{2.63\\{[2.16, 3.15]}} & \shortstack[r]{$1.92\times10^{-5}$\\{[$9.15\times10^{-6}$, $3.14\times10^{-5}$]}}\\
\bottomrule\end{tabular}\end{adjustbox}\par\medskip
\textbf{B. Log--log slopes for scaled two-bit residuals}\par\smallskip
\begin{adjustbox}{max width=\linewidth}
\begin{tabular}{lrrr}
\toprule
Checkpoint & Execution & Nominal $\alpha$ slope & Realized-norm slope \\
\midrule
Mamba-2 2.7B & BF16 & $-0.00$ [$-0.05$, 0.04] & $-0.00$ [$-0.05$, 0.04] \\
Mamba-2 2.7B & FP32 & 2.00 [2.00, 2.01] & 2.00 [2.00, 2.01] \\
Mamba-1 2.8B & BF16 & $-0.00$ [$-0.05$, 0.05] & $-0.00$ [$-0.05$, 0.05] \\
Mamba-1 2.8B & FP32 & 2.00 [1.99, 2.01] & 2.00 [1.99, 2.01] \\
\bottomrule
\end{tabular}\end{adjustbox}\par
\caption{Execution precision and predictive KL on two equally weighted banks per checkpoint. The dense and edited models run at the same precision. Paired 95\% intervals resample tile cases and shared C4 prefixes. Panel A reports unadjusted KL including the observed BF16 floor. Panel B uses $\alpha\in\{1/64,1/32,1/16,1/8\}$ to scale the two-bit residual before patching.}\label{tab:kl-numerics}
\end{table*}

\paragraph{Estimating the benefit of an upgrade.}
Table~\ref{tab:kl-upgrade-prediction} compares three estimators on the same disagreement tiles. The original scores use 512 calibration prefixes distinct from the evaluation set. The other two scores use the 64 evaluation prefixes and either the observed token or four independent labels sampled from the unperturbed model per prefix. On Mamba-2 2.7B with FP32 execution, the mean absolute error of Row fell from 0.0555 millinats for matched observed labels to 0.0480 for matched sampled labels. Paired intervals for this change included zero on both checkpoints.

\begin{table*}[!tp]
\centering
\begingroup
\footnotesize
\setlength{\tabcolsep}{1pt}
\renewcommand{\arraystretch}{1.00}
\par\smallskip\noindent\textbf{A. Mamba-1 2.8B}\par\smallskip
\begin{tabular*}{\linewidth}{@{\extracolsep{\fill}}lllrrr@{}}\toprule
Forward & Estimator & Scope & MAE ($10^{-3}$ nats) & Spearman $\rho$ & Concordance \\
\midrule
BF16 & Original & Diagonal & $0.454\,[0.288,0.905]$ & $0.39\,[-0.50,0.87]$ & $0.75\,[0.21,0.88]$ \\
 &  & Row & $0.387\,[0.240,0.777]$ & $0.16\,[-0.58,0.83]$ & $0.58\,[0.17,0.88]$ \\
 &  & Block & $0.406\,[0.251,0.801]$ & $0.13\,[-0.60,0.81]$ & $0.67\,[0.21,0.88]$ \\
\addlinespace[1pt]
 & Matched observed & Diagonal & $0.408\,[0.251,0.969]$ & $-0.01\,[-0.60,0.83]$ & $0.67\,[0.21,0.88]$ \\
 &  & Row & $0.363\,[0.229,0.748]$ & $0.27\,[-0.52,0.90]$ & $0.58\,[0.21,0.88]$ \\
 &  & Block & $0.335\,[0.234,0.760]$ & $0.19\,[-0.60,0.83]$ & $0.67\,[0.17,0.88]$ \\
\addlinespace[1pt]
 & Matched sampled & Diagonal & $0.435\,[0.253,1.05]$ & $0.24\,[-0.49,0.86]$ & $0.42\,[0.17,0.88]$ \\
 &  & Row & $0.430\,[0.256,0.804]$ & $0.10\,[-0.63,0.86]$ & $0.42\,[0.12,0.88]$ \\
 &  & Block & $0.410\,[0.249,0.792]$ & $0.00\,[-0.65,0.82]$ & $0.50\,[0.12,0.88]$ \\
\addlinespace[1pt]
FP32 & Original & Diagonal & $0.500\,[0.262,0.880]$ & $0.00\,[-0.75,0.68]$ & $0.50\,[0.12,0.88]$ \\
 &  & Row & $0.0620\,[0.0216,0.300]$ & $0.76\,[0.20,0.99]$ & $0.33\,[0.12,0.88]$ \\
 &  & Block & $0.0858\,[0.0228,0.307]$ & $0.70\,[0.07,1.00]$ & $0.42\,[0.12,0.88]$ \\
\addlinespace[1pt]
 & Matched observed & Diagonal & $0.444\,[0.219,0.869]$ & $0.02\,[-0.64,0.82]$ & $0.42\,[0.17,0.88]$ \\
 &  & Row & $0.0714\,[0.0210,0.287]$ & $0.65\,[0.07,0.99]$ & $0.50\,[0.17,0.88]$ \\
 &  & Block & $0.125\,[0.0390,0.397]$ & $0.62\,[-0.05,1.00]$ & $0.42\,[0.17,0.88]$ \\
\addlinespace[1pt]
 & Matched sampled & Diagonal & $0.442\,[0.149,1.03]$ & $0.47\,[-0.51,0.84]$ & $0.50\,[0.17,0.88]$ \\
 &  & Row & $0.0780\,[0.0202,0.295]$ & $0.59\,[0.17,1.00]$ & $0.33\,[0.17,0.88]$ \\
 &  & Block & $0.0535\,[0.0228,0.228]$ & $0.84\,[0.24,1.00]$ & $0.50\,[0.17,0.88]$ \\
\bottomrule\end{tabular*}\par
\par\smallskip\noindent\textbf{B. Mamba-2 2.7B}\par\smallskip
\begin{tabular*}{\linewidth}{@{\extracolsep{\fill}}lllrrr@{}}\toprule
Forward & Estimator & Scope & MAE ($10^{-3}$ nats) & Spearman $\rho$ & Concordance \\
\midrule
BF16 & Original & Diagonal & $0.411\,[0.286,0.977]$ & $0.07\,[-0.66,0.68]$ & $0.50\,[0.12,0.88]$ \\
 &  & Row & $0.351\,[0.222,0.960]$ & $0.11\,[-0.68,0.69]$ & $0.67\,[0.17,0.88]$ \\
 &  & Block & $0.372\,[0.232,0.969]$ & $-0.21\,[-0.81,0.59]$ & $0.58\,[0.17,0.83]$ \\
\addlinespace[1pt]
 & Matched observed & Diagonal & $0.448\,[0.310,1.04]$ & $0.30\,[-0.56,0.80]$ & $0.33\,[0.12,0.83]$ \\
 &  & Row & $0.339\,[0.224,0.935]$ & $0.38\,[-0.52,0.83]$ & $0.58\,[0.17,0.88]$ \\
 &  & Block & $0.347\,[0.242,0.982]$ & $-0.08\,[-0.64,0.72]$ & $0.33\,[0.12,0.84]$ \\
\addlinespace[1pt]
 & Matched sampled & Diagonal & $0.428\,[0.283,0.999]$ & $0.05\,[-0.62,0.78]$ & $0.33\,[0.12,0.83]$ \\
 &  & Row & $0.355\,[0.222,0.948]$ & $0.14\,[-0.59,0.82]$ & $0.25\,[0.16,0.88]$ \\
 &  & Block & $0.375\,[0.226,0.979]$ & $0.04\,[-0.62,0.74]$ & $0.42\,[0.17,0.88]$ \\
\addlinespace[1pt]
FP32 & Original & Diagonal & $0.280\,[0.167,0.416]$ & $-0.43\,[-0.82,0.33]$ & $0.25\,[0.12,0.79]$ \\
 &  & Row & $0.0474\,[0.0274,0.135]$ & $0.39\,[-0.46,0.85]$ & $0.42\,[0.08,0.71]$ \\
 &  & Block & $0.0620\,[0.0339,0.138]$ & $0.14\,[-0.50,0.80]$ & $0.50\,[0.12,0.79]$ \\
\addlinespace[1pt]
 & Matched observed & Diagonal & $0.345\,[0.167,0.586]$ & $0.71\,[-0.15,0.95]$ & $0.67\,[0.25,0.92]$ \\
 &  & Row & $0.0555\,[0.0246,0.172]$ & $0.75\,[-0.10,0.96]$ & $0.67\,[0.29,0.92]$ \\
 &  & Block & $0.107\,[0.0435,0.310]$ & $0.65\,[-0.18,0.91]$ & $0.50\,[0.17,0.88]$ \\
\addlinespace[1pt]
 & Matched sampled & Diagonal & $0.264\,[0.113,0.521]$ & $0.58\,[-0.29,0.95]$ & $0.58\,[0.25,0.92]$ \\
 &  & Row & $0.0480\,[0.0261,0.127]$ & $0.74\,[-0.15,0.96]$ & $0.67\,[0.25,0.92]$ \\
 &  & Block & $0.0622\,[0.0326,0.161]$ & $0.89\,[0.09,0.99]$ & $0.75\,[0.37,0.92]$ \\
\bottomrule\end{tabular*}\par
\endgroup
\caption{Prediction of the two-to-three-bit reduction in predictive KL. MAE is mean absolute error in millinats. Both ranking metrics use estimated improvement per additional code byte. Concordance uses the half of selected cases closest to the Row threshold fitted across the original bank. Brackets show paired 95\% intervals.}\label{tab:kl-upgrade-prediction}
\end{table*}

\paragraph{Ranking widths and ranking tiles.}
\label{app:kl-pilot}
One Mamba-1 1.4B reconstruction bank provided 60 tiles in the last four layers. We kept the original 512-gradient Block schedule elsewhere and matched its file size of 600,320,319 bytes at the 3.5-bit whole-file cap. All six scores in Table~\ref{tab:predictive-kl-gptq} use group-128 GPTQ candidates. For the five alternative scores, we used the same 128 C4 prefixes. The sampled estimator here draws one token per prefix.

The common dense cache took 0.57 seconds. Observed-token scoring took 6.75 seconds for all three Fisher scopes together. The sampled pass took 1.65 seconds using the compiled kernels, while direct KL took 14.39 seconds to recompute suffixes for all candidates. These times exclude reconstruction and held-out evaluation.

The median within-tile Spearman correlation with KL was 1.00 for each observed-token Fisher score. When ranking upgrades across tiles by improvement per byte, correlations fell to 0.554 for Diagonal, 0.207 for Row and 0.209 for Block. Relative to Diagonal, Row reduced WikiText-2 loss by 0.013 nats per token and allocation by direct KL reduced it by 0.002. These estimates concern one bank and 48 articles.

\begin{table*}[!tp]\centering\small\setlength{\tabcolsep}{3.8pt}
\begin{adjustbox}{max width=\textwidth}
\begin{tabular}{@{}lrlrrrr@{}}\toprule
Score & WikiText-2 & $\Delta$ vs. Diagonal & Same bits as KL & Within tile & Fixed bit & Marginal bit\\\midrule
512-gradient Block & 3.1304 & $-0.009\,[-0.012,-0.006]$ & 43/60 & \textemdash & \textemdash & \textemdash\\
Diagonal & 3.1391 & $0.000\,[0.000,0.000]$ & 42/60 & 1.000 & 0.275 & 0.554\\
Row & 3.1256 & $-0.013\,[-0.016,-0.011]$ & 38/60 & 1.000 & 0.702 & 0.207\\
Block & 3.1298 & $-0.009\,[-0.012,-0.006]$ & 40/60 & 1.000 & 0.733 & 0.209\\
Model-sampled Fisher & 3.1407 & $+0.002\,[-0.002,+0.005]$ & 42/60 & 1.000 & 0.732 & 0.270\\
Direct KL & 3.1371 & $-0.002\,[-0.005,+0.001]$ & 60/60 & 1.000 & 1.000 & 1.000\\
\bottomrule\end{tabular}
\end{adjustbox}
\caption{Last-four-layer allocation on one Mamba-1 1.4B bank. Changes from Diagonal are in nats per token with paired 95\% intervals over 48 WikiText-2 articles. The fourth column counts tiles assigned the same width as direct KL. The last three columns give median Spearman correlations with KL across widths within a tile, across tiles at fixed width and across upgrades ranked by improvement per byte. Dashes indicate an anchor allocation without a matched score comparison.}\label{tab:predictive-kl-gptq}\end{table*}

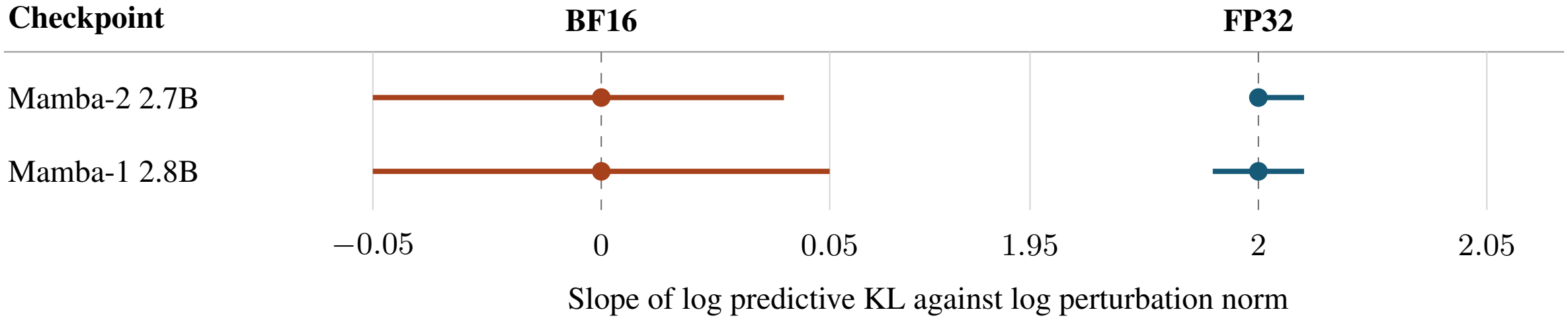
\begin{figure*}[!tp]
\centering
\begin{adjustbox}{max width=\textwidth}
\begin{tikzpicture}[x=1pt,y=1pt,font=\small,inner sep=1pt]
\node[anchor=west,font=\small\bfseries] at (0,85) {Checkpoint};
\node[font=\small\bfseries] at (170,85) {BF16};
\node[font=\small\bfseries] at (357,85) {FP32};
\draw[black!40] (0,76)--(444,76);
\node[anchor=west] at (0,63) {Mamba-2 2.7B};
\node[anchor=west] at (0,42) {Mamba-1 2.8B};
\foreach \x in {170,357}{
  \foreach \offset in {-65,65}
    \draw[black!16] (\x+\offset,31)--++(0,45);
  \draw[black!55,dashed] (\x,31)--++(0,45);}
\foreach \x/\tick in {105/-0.05,170/0,235/0.05,292/1.95,357/2,422/2.05}
  \node[font=\footnotesize] at (\x,21) {$\tick$};
\foreach \y/\lower/\upper in {63/-0.05/0.04,42/-0.05/0.05}{
  \draw[rust,line width=1.5pt] ({170+1300*(\lower)},\y)--({170+1300*(\upper)},\y);
  \fill[rust] (170,\y) circle (2.65);}
\foreach \y/\lower/\upper in {63/2.00/2.01,42/1.99/2.01}{
  \draw[inkblue,line width=1.5pt] ({357+1300*(\lower-2)},\y)--({357+1300*(\upper-2)},\y);
  \fill[inkblue] (357,\y) circle (2.65);}
\node at (263,5) {Slope of log predictive KL against log perturbation norm};
\end{tikzpicture}
\end{adjustbox}
\caption{Scaling of predictive KL for small perturbations. We multiply each two-bit rounding error by factors from $1/64$ to $1/8$ and fit a slope using the measured displacement of the weights. The two panels have different centers. The dashed lines mark a constant KL under BF16 (slope zero) and quadratic growth under FP32 (slope two). Bars give paired 95\% intervals over tiles and C4 prefixes.}
\label{fig:kl-interpolation}
\end{figure*}

Figure~\ref{fig:kl-interpolation} compares the estimated slopes in the two arithmetic precisions. The numerical supplement includes the comparison at several residual sizes in reduced precision.

\subsection{Cross-row variability with fixed candidates}
\label{app:variance-interpolation}\label{sec:row-fisher}

We held the candidates fixed on each checkpoint using 64 construction documents. Eight disjoint scoring panels supplied 512 documents and one observed next-token gradient per document in each panel. For each tile and width we divided both Block and Row costs by the mean Row cost on the construction documents. We excluded zero normalizers. We computed the variance across scoring panels within each tile and width, averaged those variances over cells and divided the Block average by the Row average.

To vary only the contribution of cross-row terms, we used
\[
 C_\lambda=C_{\rm row}+\lambda(C_{\rm block}-C_{\rm row})
\]
and solved for the same attainable 2.85-bit mixer payload at each $\lambda$. Table~\ref{tab:fixed-connection} gives results with 512 gradients. The endpoint intervals adjust across the 16 comparisons of nonzero coefficients against Row over four nested gradient counts per checkpoint.

The variance ratio for Block relative to Row ranged from 1.80 to 2.16 on three checkpoints. On Mamba-2 2.7B, the estimated ratio was 0.24 with an interval spanning one. NLL fell from 3.174 to 3.128 as $\lambda$ increased on that bank. Each adjusted endpoint interval included zero. The results do not support a uniform relation between score variance and loss across checkpoints.

\begin{table*}[!tp]\centering\footnotesize\setlength{\tabcolsep}{3.5pt}
\begin{adjustbox}{max width=\textwidth}\begin{tabular}{@{}lcrrrrrc@{}}\toprule
Checkpoint & Variance ratio & $\lambda=0$ & $0.25$ & $0.50$ & $0.75$ & $1.00$ & Endpoint CI\\\midrule
Mamba-1 1.4B & $2.16\;[1.83,2.51]$ & 3.111 & 3.110 & 3.113 & 3.117 & 3.122 & $[-0.011,+0.033]$\\
Mamba-1 2.8B & $1.80\;[1.59,2.01]$ & 2.906 & 2.904 & 2.908 & 2.914 & 2.925 & $[-0.019,+0.057]$\\
Mamba-2 1.3B & $2.09\;[1.50,2.76]$ & 3.348 & 3.345 & 3.345 & 3.354 & 3.361 & $[-0.037,+0.063]$\\
Mamba-2 2.7B & $0.24\;[0.21,1.48]$ & 3.174 & 3.164 & 3.150 & 3.133 & 3.128 & $[-0.125,+0.034]$\\
\bottomrule\end{tabular}\end{adjustbox}
\caption{A fixed reconstruction bank and eight independent scoring panels per checkpoint. The Block-to-Row variance ratio uses pointwise 95\% panel-bootstrap intervals. The five middle columns report mean held-out WikiText-2 NLL in nats per token. The last column gives the simultaneous 95\% interval for Block ($\lambda=1$) minus Row ($\lambda=0$).}\label{tab:fixed-connection}\end{table*}

\subsection{Observed and model-sampled gradients}

Table~\ref{tab:p28-fisher-followup} compares two choices of target. We resampled the next token from the dense model conditional on each prefix. The same sampled label contributes to Row and Diagonal. This is a Monte Carlo estimate of the model Fisher at the fixed inputs. The three simultaneous intervals include the change in the Row-minus-Diagonal contrast. Each bank uses separate reconstruction and gradient data.

\begin{table}[t]
\centering\small
\begin{adjustbox}{max width=\linewidth}\setlength{\tabcolsep}{3.0pt}\begin{tabular}{@{}lrr@{}}
\toprule
Intervention & $\Delta$ NLL & 95\% CI \\
\midrule
Observed-label Row $-$ Diagonal & $+0.245$ & $[+0.172,+0.336]$ \\
Model-sampled Row $-$ Diagonal & $+0.278$ & $[+0.177,+0.458]$ \\
Change in contrast & $+0.032$ & $[-0.096,+0.170]$ \\
\bottomrule
\end{tabular}\end{adjustbox}
\caption{Estimating the Fisher matrix with observed or sampled targets on Mamba-2 2.7B. All four arms in a bank use the same GPTQ candidates and 2.85 mixer bits. The intervals adjust over all three contrasts. All intervals pair four banks and 62 articles.}
\label{tab:p28-fisher-followup}
\end{table}

\section{Token losses, answer changes and long context}
\label{app:nlp}

\subsection{Which predictions change?}
\label{app:token-transitions}

We compared Row and Diagonal on Mamba-2 2.7B in the eight primary banks at 2.85 mixer bits. For each observed token, let $d_i$ be its Row NLL minus its Diagonal NLL for the same bank and input history. A positive $d_i$ means that Row puts less probability on the observed token. We ranked positions within each bank by decreasing $d_i$, resolving ties by order in the stream. The worst decile contains the first $\lceil N/10\rceil$ of the $N$ targets in this ranking.

\paragraph{Why a tail can account for more than the total.}
We divide the sum of signed differences for the selected targets by the net difference across all targets. The tail can contribute more than 100\% when Row improves predictions elsewhere. The estimated worst-decile shares were 129.9\% on WikiText-2 and 295.6\% on C4 (numerical supplement). The WikiText-2 interval includes 100\%. Removing that decile leaves changes of $-0.056$ and $-0.105$ nats per remaining token, respectively (Table~\ref{tab:token-answer-changes}). Trimming here uses observed outcomes and serves only to describe the distribution.

\begin{table*}[!tp]
\centering
\footnotesize
\setlength{\tabcolsep}{7pt}
\renewcommand{\arraystretch}{1.06}
\textbf{A. Row minus Diagonal token loss (nats per token)}\par\smallskip
\begin{adjustbox}{max width=\linewidth}
\begin{tabular}{lrr}
\toprule
Token statistic & WikiText-2 & C4 \\
\midrule
Mean gap & 0.168 [0.085, 0.250] & 0.048 [0.018, 0.075] \\
Median & 0.067 [0.028, 0.107] & 0.011 [$-0.001$, 0.021] \\
90th percentile & 1.245 [1.097, 1.405] & 0.751 [0.694, 0.807] \\
95th percentile & 1.847 [1.641, 2.069] & 1.149 [1.061, 1.241] \\
99th percentile & 3.446 [3.085, 3.811] & 2.355 [2.144, 2.597] \\
\midrule
Top 1\% share (\%) & 27.3 [19.7, 49.2] & 71.3 [48.9, 173.9] \\
Top 5\% share (\%) & 85.0 [62.4, 151.4] & 200.2 [137.1, 490.6] \\
Top 10\% share (\%) & 129.9 [96.0, 230.0] & 295.6 [202.3, 724.1] \\
Trim top 1\% & 0.123 [0.044, 0.203] & 0.014 [$-0.014$, 0.039] \\
Trim top 5\% & 0.026 [$-0.046$, 0.099] & $-0.051$ [$-0.076$, $-0.029$] \\
Trim top 10\% & $-0.056$ [$-0.124$, 0.011] & $-0.105$ [$-0.128$, $-0.085$] \\
\bottomrule
\end{tabular}\end{adjustbox}\par\medskip
\textbf{B. Answer transitions from Diagonal to Row}\par\smallskip
\begin{adjustbox}{max width=\linewidth}
\begin{tabular}{lrr}
\toprule
Paired statistic & HellaSwag & ARC-Easy \\
\midrule
Diagonal accuracy (\%) & 57.87 [56.94, 58.79] & 52.30 [50.41, 54.21] \\
Row accuracy (\%) & 58.03 [57.09, 58.96] & 52.58 [50.77, 54.41] \\
Accuracy change (pp) & $+0.16$ [$-0.15$, 0.47] & $+0.28$ [$-0.70$, 1.28] \\
Correct $\to$ incorrect & 2,779 & 1,120 \\
Incorrect $\to$ correct & 2,907 & 1,174 \\
Winners changed (\%) & 9.44 [8.96, 9.92] & 16.55 [15.53, 17.57] \\
Order changed (\%) & 27.16 [26.19, 28.13] & 44.91 [43.36, 46.52] \\
Pair inversions (\%) & 5.27 [5.04, 5.50] & 9.53 [9.13, 9.95] \\
Gold-margin change & 0.000 [$-0.000$, 0.001] & 0.015 [$-0.029$, 0.067] \\
Gold-rank change & $-0.003$ [$-0.007$, 0.002] & $-0.010$ [$-0.029$, 0.008] \\
\bottomrule
\end{tabular}\end{adjustbox}\par
\caption{Mamba-2 2.7B at 2.85 mixer bits. Panel A averages quantiles across eight banks. Paired resampling of banks and articles or documents ranks the tails anew on each draw. Panel B counts eight predictions per question and pairs banks and source IDs or questions. The gold margin is the best distractor's cost minus the gold answer's cost, in nats per character for HellaSwag and per answer token for ARC-Easy. Brackets give paired 95\% intervals for these diagnostics. The main benchmark comparisons additionally adjust across checkpoints.}\label{tab:token-answer-changes}
\end{table*}

\paragraph{Position and frequency.}
We measured position from each recurrent reset, which occurred every 2,048 targets. We counted token types over the 129-token windows drawn from 512 construction and 4,096 scoring documents across the eight banks. Table~\ref{tab:token-tail-profile} separates a stratum's share of the tail by count from its share by excess NLL.

The final third of the window supplied 46.6\% of the WikiText-2 tail and 38.5\% of the C4 tail, compared with roughly one third of each stream. Those positions contributed 48.9\% and 39.8\% of the respective tail losses. The association with position could also reflect changes in subject matter or token frequency within windows.

We decoded token types with the evaluation tokenizer and ranked them by total loss contributed within the tail. In WikiText-2, heading marks such as \texttt{=} and separators such as \texttt{@} occurred alongside rarer pieces such as \texttt{ rearrangement} (four test occurrences) and \texttt{yer} (eight). In C4, commas, periods and common function words contributed alongside \texttt{pherd} and \texttt{otti} (nine occurrences each). These examples identify token fragments. They do not identify a syntactic or semantic error specific to a word.

\begin{table*}[!tp]\centering\small\setlength{\tabcolsep}{4pt}
\begin{tabular}{@{}lrrrrrr@{}}\toprule
& \multicolumn{3}{c}{WikiText-2} & \multicolumn{3}{c}{C4}\\\cmidrule(lr){2-4}\cmidrule(lr){5-7}
Stratum & All & Tail & Tail loss & All & Tail & Tail loss\\\midrule
First window third & 33.4 & 21.5 & 20.1 & 33.3 & 27.9 & 26.9\\
Middle window third & 33.4 & 32.0 & 31.0 & 33.3 & 33.6 & 33.3\\
Last window third & 33.3 & 46.6 & 48.9 & 33.3 & 38.5 & 39.8\\\addlinespace
Fewer than 10 in calibration & 20.2 & 33.6 & --- & 15.1 & 28.9 & --- \\
Unseen in calibration & 3.8 & 6.5 & 6.8 & 2.5 & 6.2 & 7.6\\
1--9 in calibration & 16.5 & 27.1 & 28.6 & 12.7 & 22.8 & 24.7\\
100 or more in calibration & 49.5 & 27.8 & 25.4 & 58.1 & 33.9 & 30.4\\
1--9 in the test stream & 14.1 & 22.2 & 23.0 & 7.8 & 15.3 & 16.6\\
\bottomrule\end{tabular}
\par\medskip
\setlength{\tabcolsep}{3pt}
\begin{tabular}{llrrr}\toprule
Corpus & Calibration count & First third & Middle third & Last third \\ \midrule
WikiText-2 & $0$--$9$ & 17,071/154,120 (11.1\%) & 25,204/155,512 (16.2\%) & 35,299/157,456 (22.4\%) \\
 & $10$--$99$ & 19,926/233,224 (8.5\%) & 28,597/234,200 (12.2\%) & 40,672/231,440 (17.6\%) \\
 & $100+$ & 12,561/383,080 (3.3\%) & 20,041/380,712 (5.3\%) & 31,613/380,088 (8.3\%) \\
C4 & $0$--$9$ & 69,279/419,944 (16.5\%) & 80,970/422,616 (19.2\%) & 92,408/426,920 (21.6\%) \\
 & $10$--$99$ & 86,847/743,992 (11.7\%) & 105,241/753,936 (14.0\%) & 119,837/749,448 (16.0\%) \\
 & $100+$ & 77,964/1,633,632 (4.8\%) & 95,566/1,621,016 (5.9\%) & 110,752/1,617,104 (6.8\%) \\
\bottomrule\end{tabular}
\caption{The worst decile of Row minus Diagonal token loss on Mamba-2 2.7B over eight banks. Above, All and Tail give percentages of all and worst-decile targets. Tail loss gives each group's share of excess NLL in that decile. The calibration rows omit counts from 10 to 99. Test and calibration groups may overlap. Below, the numerator counts paired targets in the worst decile and the denominator counts all paired targets within each frequency group and third of a 2,048-token window.}
\label{tab:token-tail-profile}\label{tab:main-tail-profile}\label{tab:tail-exposure-position}
\end{table*}

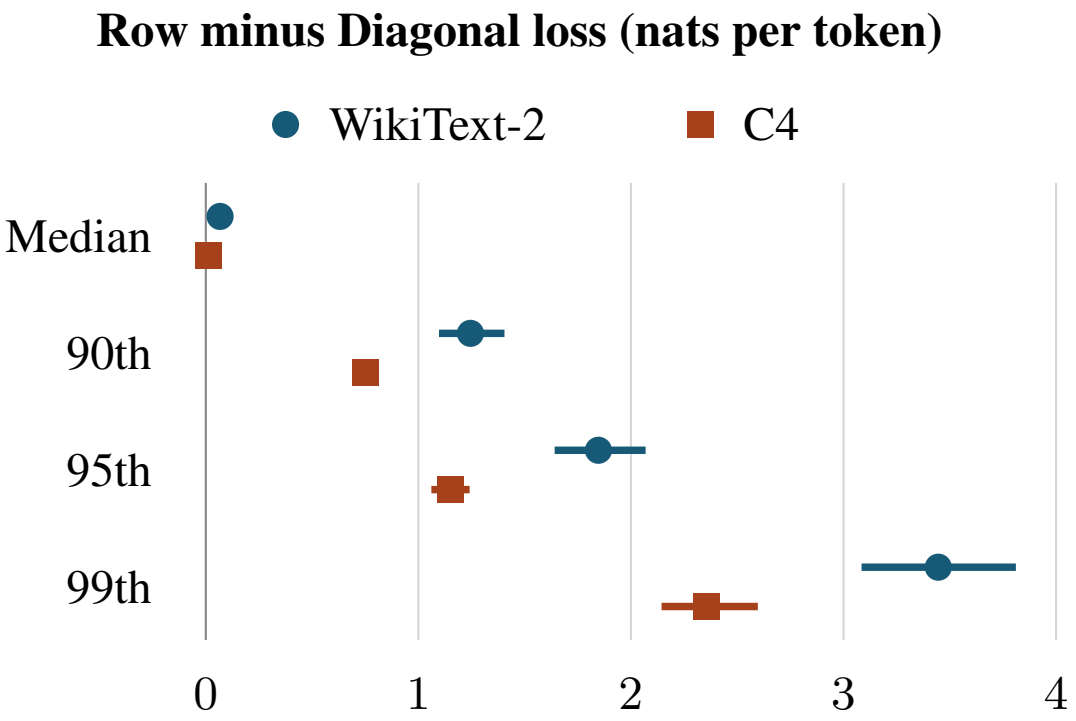
\begin{figure}[!tp]
\centering
\begin{adjustbox}{max width=\columnwidth}
\begin{tikzpicture}[x=1pt,y=1pt,font=\small,inner sep=1pt]
\node[font=\small\bfseries] at (106,130) {Row minus Diagonal loss (nats per token)};
\fill[inkblue] (62,113) circle (2.55);
\node[anchor=west] at (69,113) {WikiText-2};
\fill[rust] (137.5,110.5) rectangle ++(5,5);
\node[anchor=west] at (147,113) {C4};
\foreach \tick in {0,1,2,3,4}{
  \draw[black!16] ({47+40*\tick},16)--++(0,86);
  \node[font=\footnotesize] at ({47+40*\tick},6) {$\tick$};}
\draw[black!45] (47,16)--(47,102);
\foreach \y/\stat/\wiki/\wl/\wu/\cFour/\cl/\cu in {
  92/Median/0.067/0.028/0.107/0.011/-0.001/0.021,
  70/90th/1.245/1.097/1.405/0.751/0.694/0.807,
  48/95th/1.847/1.641/2.069/1.149/1.061/1.241,
  26/99th/3.446/3.085/3.811/2.355/2.144/2.597}{
  \node[anchor=east] at (38,\y) {\stat};
  \draw[inkblue,line width=1.4pt] ({47+40*\wl},\y+3.7)--({47+40*\wu},\y+3.7);
  \fill[inkblue] ({47+40*\wiki},\y+3.7) circle (2.55);
  \draw[rust,line width=1.4pt] ({47+40*(\cl)},\y-3.7)--({47+40*\cu},\y-3.7);
  \fill[rust] ({44.5+40*\cFour},\y-6.2) rectangle ++(5,5);}
\end{tikzpicture}
\end{adjustbox}
\caption{Quantiles of the change in loss at each token on Mamba-2 2.7B at 2.85 mixer bits. We compute each quantile within a bank and average over eight banks. Positive values indicate that Row gives the observed token lower probability. Some paired 95\% intervals are narrower than the markers.}
\label{fig:token-loss}
\end{figure}

Figure~\ref{fig:token-loss} shows how the change in token loss varies across its distribution.

\subsection{Answer changes and option margins}
We compared the full ordering of choices as well as the highest-scoring answer on every bank and question. Across $8\times10{,}042$ HellaSwag predictions, Row corrected 2,907 errors and introduced 2,779. Across $8\times2{,}376$ ARC-Easy predictions, it corrected 1,174 and introduced 1,120. Net improvements were therefore 128 and 54 predictions, or $+0.16$ and $+0.28$ percentage points. Table~\ref{tab:behavior-margins} separates the changes by margin. The winning answer changed on 9.44\% and 16.55\% of predictions, including switches between two wrong answers. Even when the winner stays fixed, the other choices can change order. The complete ranking changed on 27.16\% and 44.91\% of predictions, respectively.

\begin{table*}[t]\centering\small
\begin{tabular}{llrrrrr}\toprule
Task & Diagonal margin & Pairs & Changed, \% [95\% CI] & Corrected & Broken & Both wrong \\ \midrule
ARC-Easy & Q1 & 4,752 & 39.77 [36.14, 43.30] & 748 & 625 & 517 \\
 & Q2 & 4,752 & 17.23 [14.68, 20.05] & 290 & 312 & 217 \\
 & Q3 & 4,752 & 7.05 [5.43, 8.81] & 93 & 136 & 106 \\
 & Q4 & 4,752 & 2.15 [1.09, 3.56] & 43 & 47 & 12 \\
HellaSwag & Q1 & 20,088 & 30.96 [29.18, 32.62] & 2,403 & 2,246 & 1,571 \\
 & Q2 & 20,088 & 6.08 [5.11, 7.07] & 458 & 469 & 295 \\
 & Q3 & 20,080 & 0.67 [0.37, 1.05] & 42 & 59 & 34 \\
 & Q4 & 20,080 & 0.04 [0.00, 0.14] & 4 & 5 & 0 \\
\bottomrule\end{tabular}
\caption{Winner changes on Mamba-2 2.7B at 2.85 mixer bits across eight banks. The Diagonal margin is the runner-up minus winner normalized NLL (per answer token on ARC-Easy, per answer character on HellaSwag). Quartiles within each bank use input order to resolve tied margins. Intervals for the eight change rates resample banks and questions (ARC) or source IDs (HellaSwag) and adjust over both tasks and all four bins.}\label{tab:behavior-margins}\end{table*}

\paragraph{Benchmark source and examples.}
Among HellaSwag's ActivityNet items, 2,809 of 25,944 paired answers changed (10.83\%), including 1,026 corrections and 1,029 new errors. Among its WikiHow items, 4,777 of 54,392 changed (8.78\%), with 1,881 corrections and 1,750 new errors. These source totals are descriptive. For an example of each transition on ARC-Easy, we selected the smallest salted question-ID hash within each class on bank zero. The three records are \texttt{Mercury\_7084018} (Diagonal 3, Row 4, gold 3), \texttt{Mercury\_7163240} (Diagonal 1, Row 3, gold 3), \texttt{Mercury\_7034825} (Diagonal 2, Row 4, gold 3). Option indices start at one.

\subsection{Context length on fixed PG-19 passages}
\label{app:matched-long}

To vary the prefix while keeping the continuation fixed, we selected 32 PG-19 test books \citep{rae2020compressive} with two disjoint eligible passages per book and identical tokenization across the three checkpoints. Each run started from a fresh recurrent state. We supplied 512, 2,048, 4,096 or 8,192 tokens before scoring the same 128-token continuation. Each length therefore has $32\times2\times128=8{,}192$ scored targets. Four calibration draws yielded the 2.85-bit mixer allocations.

Table~\ref{tab:pg-paired-scopes} gives both the dense losses and the paired contrasts for each prefix length.

For prefix length $L$, let $e(L)$ denote Block NLL minus dense NLL on those fixed targets. The numerical supplement compares the endpoints, $e(8192)-e(512)$. A positive difference indicates a wider loss gap after the longer prefix. This contrast compares quantization with dense inference, while the window analysis above compares two quantized allocation rules.

Excess loss rose by 1.471 and 1.205 nats per token on Mamba-1 1.4B and Mamba-1 2.8B, respectively. The exact two-sided sign-flip test over just the four banks gave $p=0.125$ for each comparison. The decrease of 2.182 nats on Mamba-2 2.7B coincides with a rise in dense loss to 10.030 nats. It cannot establish a benefit from quantizing the model at this length.

Finally, we restored every Mamba-1 time-step tile to its Diagonal precision and paid for those changes elsewhere in the allocation. All eight restored files matched their original byte counts. The changes in the context contrast were $+0.024$ $[-0.112,+0.185]$ and $-0.018$ $[-0.793,+0.453]$ nats per token for the 1.4B and 2.8B checkpoints, respectively. The estimates do not isolate a time-step mechanism or establish a common effect of context length across the three models.

\begin{table*}[!tp]\centering\small
\begin{tabular}{@{}lrrrrrr@{}}\toprule
 & \multicolumn{4}{c}{Prefix length} & Endpoint change & \\
Checkpoint & 512 & 2,048 & 4,096 & 8,192 & [adjusted 95\% CI] & Bank $p$\\\midrule
\multicolumn{7}{@{}l}{\textit{A. Dense NLL}}\\
Mamba-1 1.4B & 2.416 & 2.369 & 2.392 & 2.698 & & \\
Mamba-1 2.8B & 2.313 & 2.260 & 2.616 & 5.523 & & \\
Mamba-2 2.7B & 2.292 & 2.242 & 6.336 & 10.030 & & \\
\midrule
\multicolumn{7}{@{}l}{\textit{B. Row minus Diagonal NLL}}\\
Mamba-1 1.4B & $-0.073$ & $-0.112$ & $-0.373$ & $-0.732$ & $-0.660$ [$-1.166$, $-0.225$] & 0.125 \\
Mamba-1 2.8B & $-0.081$ & $-0.095$ & $-0.625$ & $-0.403$ & $-0.322$ [$-1.033$, $+0.796$] & 0.625 \\
Mamba-2 2.7B & $+0.543$ & $+1.645$ & $+2.015$ & $-0.700$ & $-1.242$ [$-2.339$, $-0.043$] & 0.250 \\
\bottomrule
\end{tabular}
\caption{Loss in nats per token for the same 128-token PG-19 continuations at each prefix length. Panel A gives the unquantized reference. Panel B compares allocations and pairs the 8,192- and 512-token endpoints within four banks and 32 books. Bootstrap intervals resample banks and books, adjusting across the three models. Adjusting over five slopes within Mamba-2 2.7B instead gives $[-2.376,+0.034]$. The last column reports two-sided sign randomization over banks.}
\label{tab:pg-absolute-dense}\label{tab:pg-paired-scopes}
\end{table*}

\subsection{Open answers and coreference}
Table~\ref{tab:paired-generation} compares the dense models with four matched 2.85-bit Row and Diagonal allocations on Mamba-1 2.8B and Mamba-2 2.7B. For SQuAD~\citep{rajpurkar-etal-2016-squad}, a deterministic hash selects three questions from distinct paragraphs of each of 48 development articles. We generated answers greedily from two fixed demonstrations, stopping at the first newline, end of text or 16 tokens. We scored normalized exact match and maximum token F1 over the reference aliases. Each question was also asked with whole distractor paragraphs from the same article, at a deterministic position for its unchanged supporting paragraph. Median prompt length increased from 227 to 1,517 tokens (ranges 123--487 and 1,332--1,780). On the 1,267 labeled WinoGrande XL development items~\citep{sakaguchi2020winogrande}, we chose the antecedent that assigned higher mean conditional log probability to the shared suffix; ties went to the first candidate. Endpoint intervals resample the four paired calibration banks and whole SQuAD articles or WinoGrande questions, with a six-comparison adjustment across checkpoints and tasks.

\begin{table*}[t]
\centering\footnotesize
\begin{adjustbox}{max width=\textwidth}
\begin{tabular}{llrrrrr}\toprule
Checkpoint & Task & Dense & Diagonal & Row & Row minus Diagonal [95\% CI] & Fixed/broken/changed \\
\midrule
Mamba-1 2.8B & SQuAD, evidence paragraph & 50.5 & 40.0 & 41.1 & $+1.13$ [$-4.47$, $+6.35$] & 35/24/335 \\
Mamba-1 2.8B & SQuAD, expanded passage & 22.4 & 14.6 & 14.5 & $-0.10$ [$-4.80$, $+4.62$] & 12/12/493 \\
Mamba-1 2.8B & WinoGrande & 63.1 & 60.1 & 59.7 & $-0.43$ [$-2.84$, $+2.03$] & 412/434/846 \\
Mamba-2 2.7B & SQuAD, evidence paragraph & 56.7 & 33.1 & 28.9 & $-4.19$ [$-11.32$, $+3.25$] & 27/47/437 \\
Mamba-2 2.7B & SQuAD, expanded passage & 24.5 & 9.6 & 8.3 & $-1.23$ [$-4.14$, $+1.51$] & 5/3/536 \\
Mamba-2 2.7B & WinoGrande & 63.6 & 58.4 & 58.9 & $+0.45$ [$-3.04$, $+4.40$] & 588/565/1,153 \\
\bottomrule\end{tabular}
\end{adjustbox}
\caption{Greedy open-answer reading comprehension (SQuAD F1, 0--100) and coreference resolution (WinoGrande accuracy, \%). Four 2.85-bit allocations score identical questions per checkpoint. Intervals adjust jointly over the six contrasts, pairing calibration banks and articles or questions. Fixed/broken counts use exact-match transitions on SQuAD and correctness transitions on WinoGrande. Changed counts include any change in normalized answer or chosen referent. There are 576 paired SQuAD predictions per row and 5,068 WinoGrande predictions.}
\label{tab:paired-generation}\end{table*}

\section{Transformer, calibration and storage controls}
\label{app:controls}\label{sec:rtn}

The primary results in Appendix~\ref{app:contrasts} use mixer-code bits and the full 62-article test set. The controls here use a 48-article panel unless the caption identifies full-test or downstream evaluation. Whole-file bits include scales, headers and fixed weights. GPTQ and round-to-nearest (RTN) construct different candidates. The Selective rule uses Block only for Mamba-1 selective projections or Mamba-2 recurrence parameters ($B,C,\Delta$), and Diagonal elsewhere. The calibration-size, reconstruction and LAMBADA comparisons below each hold their own bank and budget fixed.

\subsection{A comparison on a Transformer}
On Qwen2.5-1.5B \citep{qwen2025qwen25} we restrict quantization to the gated feed-forward networks (MLPs). Table~\ref{tab:qwen-basis} compares the three rules in the two bases. Each of four disjoint English C4 banks supplies 64 documents for conditional GPTQ and 512 separate 128-token contexts for observed-label Fisher scoring. We use the native Qwen tokenizer and keep the same calibration and evaluation positions across all six arms in a bank. Only the MLP matrices change. All projections use 1,024-output-row tiles, group-128 FP32 scales and candidate widths 2, 3, 4, 5, 6 or 8. The largest feasible code spend below 2.85 bits is shared by all methods. The native and Hadamard arms in each bank run on the same GPU model. Calibration uses FP64 input second moments and Cholesky factorization. We cast the resulting factor to FP32 for the GPTQ updates, using the same damping and precision in both bases.

\begin{table*}[t]\centering\small

\begin{tabular}{lrrrll}\toprule

Basis & Diagonal & Row & Block & Row $-$ Diagonal & Block $-$ Diagonal \\ \midrule

Native & 9.392 & 6.898 & 6.985 & $-2.494$ [$-3.259$, $-1.530$] & $-2.408$ [$-3.596$, $-1.336$] \\

Hadamard & 3.521 & 3.063 & 3.112 & $-0.458$ [$-0.559$, $-0.368$] & $-0.409$ [$-0.526$, $-0.274$] \\

\bottomrule\end{tabular}

\caption{Qwen2.5-1.5B SwiGLU MLPs at 2.85 bits per MLP weight. The three methods have identical packed file sizes within each basis and bank. We score 298,937 next-token targets in 62 WikiText-2 articles. Paired intervals resample articles and the four calibration banks and use a Bonferroni adjustment over six contrasts.}\label{tab:qwen-basis}\end{table*}

The estimated Hadamard-minus-native changes in the Row and Block contrasts are $+2.036$ $[+1.109,+2.799]$ and $+1.999$ $[+1.023,+3.172]$ nats, respectively. At dense precision, the signed block-Hadamard transform with 64-dimensional blocks preserved projection products in FP64 to $3.4\times10^{-15}$ maximum relative error. Under BF16 evaluation the largest absolute dense loss change was 0.00006 nats across the four banks and the largest calibration-prompt KL was 0.0035. With four bank pairs, the minimum two-sided enumerated sign-flip $p$ is 0.125.

\subsection{Storage budgets and calibration size}
\label{app:scope-loss}

\paragraph{What the two budgets buy.}
With groups of up to 128 weights and FP32 scales, 2.85 mixer bits costs 3.513 whole-file bits on Mamba-1 1.4B and 3.345 on Mamba-2 2.7B. Scale metadata and fixed tensors account for the difference between the two units.

\paragraph{Changing the budget on the same banks.}
Table~\ref{tab:panel-draw-budget} separates changes in the calibration sample from changes in the available bytes. On Mamba-2 1.3B at 3.5 whole-file bits, the Row minus Diagonal loss difference goes from $-0.012$ on the first bank to $+0.022$ on eight banks. Holding those eight banks fixed and switching to 2.85 mixer bits moves it only to $+0.026$. On Mamba-2 2.7B the budget matters more. The eight-bank difference moves from $-0.010$ to $+0.054$, a paired change of $+0.064$ $[+0.031,+0.094]$. The $+0.054$ estimate covers 48 articles. The corresponding estimate on the full 62-article test split is $+0.168$ (Table~\ref{tab:main-native}).

\begin{table*}[tp]
\centering\small\setlength{\tabcolsep}{4pt}
\begin{adjustbox}{max width=\linewidth}
\begin{tabular}{@{}llrrr@{}}\toprule
Checkpoint & Budget (bits) & Row $-$ Diagonal & Block $-$ Row & Block $-$ Diagonal\\\midrule
Mamba-1 1.4B & 2.85 mixer & $-0.054\;[-0.069,-0.041]$ & $+0.015\;[0.000,+0.030]$ & $-0.039\;[-0.056,-0.018]$\\
 & 3.5 whole-file & $-0.060\;[-0.075,-0.043]$ & $+0.017\;[+0.006,+0.028]$ & $-0.043\;[-0.062,-0.020]$\\
Mamba-1 2.8B & 2.85 mixer & $-0.068\;[-0.085,-0.053]$ & $+0.026\;[+0.015,+0.039]$ & $-0.041\;[-0.061,-0.024]$\\
 & 3.5 whole-file & $-0.022\;[-0.033,-0.013]$ & $+0.013\;[+0.006,+0.021]$ & $-0.009\;[-0.018,0.000]$\\
Mamba-2 1.3B & 2.85 mixer & $+0.026\;[-0.007,+0.066]$ & $+0.019\;[-0.027,+0.061]$ & $+0.044\;[+0.013,+0.077]$\\
 & 3.5 whole-file & $+0.022\;[-0.009,+0.062]$ & $+0.018\;[-0.028,+0.059]$ & $+0.041\;[+0.016,+0.073]$\\
Mamba-2 2.7B & 2.85 mixer & $+0.054\;[+0.014,+0.092]$ & $-0.031\;[-0.071,+0.020]$ & $+0.023\;[-0.014,+0.061]$\\
 & 3.5 whole-file & $-0.010\;[-0.019,+0.003]$ & $+0.019\;[+0.011,+0.029]$ & $+0.009\;[-0.002,+0.024]$\\
\bottomrule\end{tabular}
\end{adjustbox}
\caption{WikiText-2 NLL differences on 48 articles, eight paired G128 GPTQ banks and 512 gradients per bank. We resampled banks and articles independently 40,000 times, keeping the same indices for all rules and both budgets. The 95\% intervals adjust for 12 contrasts separately at each budget. The change between budgets reported in the text has a pointwise 95\% interval.}
\label{tab:panel-draw-budget}
\end{table*}

\paragraph{Varying the number of gradients on one bank.}
\label{app:row-fisher-prefix}
We held the first GPTQ bank fixed and scored each tile with nested samples of $T$ observed-token gradients (Table~\ref{tab:gradient-prefix}). Increasing $T$ from 64 to 512 changed the assigned precision for 4.4--12.8\% of the variable weights under Row and 15.1--22.2\% under Block. The corresponding rank correlations between 64 and 512 gradients, taking the median over six precisions, ranged from 0.935 to 0.978 for Row and 0.880 to 0.951 for Block. The shared gradient extraction and projection pass took 42.5--142.9 seconds at $T=64$ and 282.2--716.8 seconds at $T=512$.

On the first Mamba-2 2.7B bank, adding a second disjoint panel of 512 gradients changed 63 of 1,024 Block assignments. Block loss fell from 2.736 to 2.726 while Diagonal loss rose from 2.736 to 2.738. A single bank cannot tell us how reproducible this change is.

\begin{table}[!tbp]
\centering\small\setlength{\tabcolsep}{3pt}
\begin{adjustbox}{max width=\linewidth}
\begin{tabular}{@{}lrrrr@{}}
\toprule
 & \multicolumn{2}{c}{Changed (\%)} & \multicolumn{2}{c}{Rank $\rho$}\\
\cmidrule(lr){2-3}\cmidrule(l){4-5}
Checkpoint & Row & Block & Row & Block\\\midrule
Mamba-1 1.4B & 7.6 & 16.4 & 0.978 & 0.951\\
Mamba-1 2.8B & 7.2 & 22.2 & 0.952 & 0.910\\
Mamba-2 1.3B & 12.8 & 16.6 & 0.953 & 0.894\\
Mamba-2 2.7B & 4.4 & 15.1 & 0.935 & 0.880\\\bottomrule
\end{tabular}
\end{adjustbox}
\caption{Increasing the number of gradients from 64 to 512 on the first bank at 3.5 whole-file bits. Changed is the percentage of variable weights assigned a different precision. The rank correlation is the median over six widths. The numerical supplement gives the intermediate sample sizes.}
\label{tab:gradient-prefix}
\end{table}

\paragraph{Extending calibration across four banks.}
Each rebuilt bank reused its 64 construction documents and 512 scoring documents, then added 1,536 scoring documents from the next C4 training shard. The four banks contain 8,448 distinct documents across both roles. Both checkpoints use the same targets. Rebuilding the 512-gradient Diagonal file reproduced one of four original files on Mamba-1 2.8B and none on Mamba-2 2.7B. The other seven changed 4--16 tile assignments each. We therefore compare gradient counts within the rebuilt banks throughout Table~\ref{tab:calibration-controls}.

\begin{figure}[t]
\centering
\begin{adjustbox}{max width=\linewidth}
\begin{tikzpicture}[x=1pt,y=1pt,font=\footnotesize]
\node[font=\small\bfseries,anchor=west] at (0,149) {Block minus Diagonal NLL (nats)};
\foreach \y in {-0.03,-0.02,-0.01,0,0.01}{
    \draw[black!15] (31,{95+2150*\y})--(220,{95+2150*\y});
    \node[anchor=east] at (29,{95+2150*\y}) {$\y$};}
\draw[black!60] (31,95)--(220,95);
\foreach \x/\n in {57/512,125/{1,024},193/{2,048}}{
   \node at (\x,12) {\n};}
\foreach \x/\v/\lo/\hi in {51/-0.010/-0.019/-0.001,119/-0.016/-0.023/-0.009,187/-0.021/-0.032/-0.011}{
   \draw[inkblue,line width=1.2pt] (\x,{95+2150*\lo})--(\x,{95+2150*\hi});
   \fill[inkblue] (\x,{95+2150*\v}) circle (2.8);}
\foreach \x/\v/\lo/\hi in {63/-0.001/-0.008/0.005,131/-0.008/-0.014/-0.002,199/0.0004/-0.0098/0.0104}{
   \draw[rust,line width=1.2pt] (\x,{95+2150*\lo})--(\x,{95+2150*\hi});
   \fill[rust] (\x,{95+2150*\v}) ++(-2.5,-2.5) rectangle ++(5,5);}
\fill[inkblue] (13,132) circle (2.8);
\node[anchor=west] at (19,132) {Mamba-1 2.8B};
\fill[rust] (121,129.5) rectangle ++(5,5);
\node[anchor=west] at (129,132) {Mamba-2 2.7B};
\node at (125,-2) {Calibration gradients};
\end{tikzpicture}
\end{adjustbox}
\caption{Changing the number of gradients on four rebuilt G128 banks. Dots and squares show mean differences at 3.5 whole-file bits with pointwise 95\% intervals over banks and articles. Negative values favor Block.}
\label{fig:gradient-counts}
\end{figure}
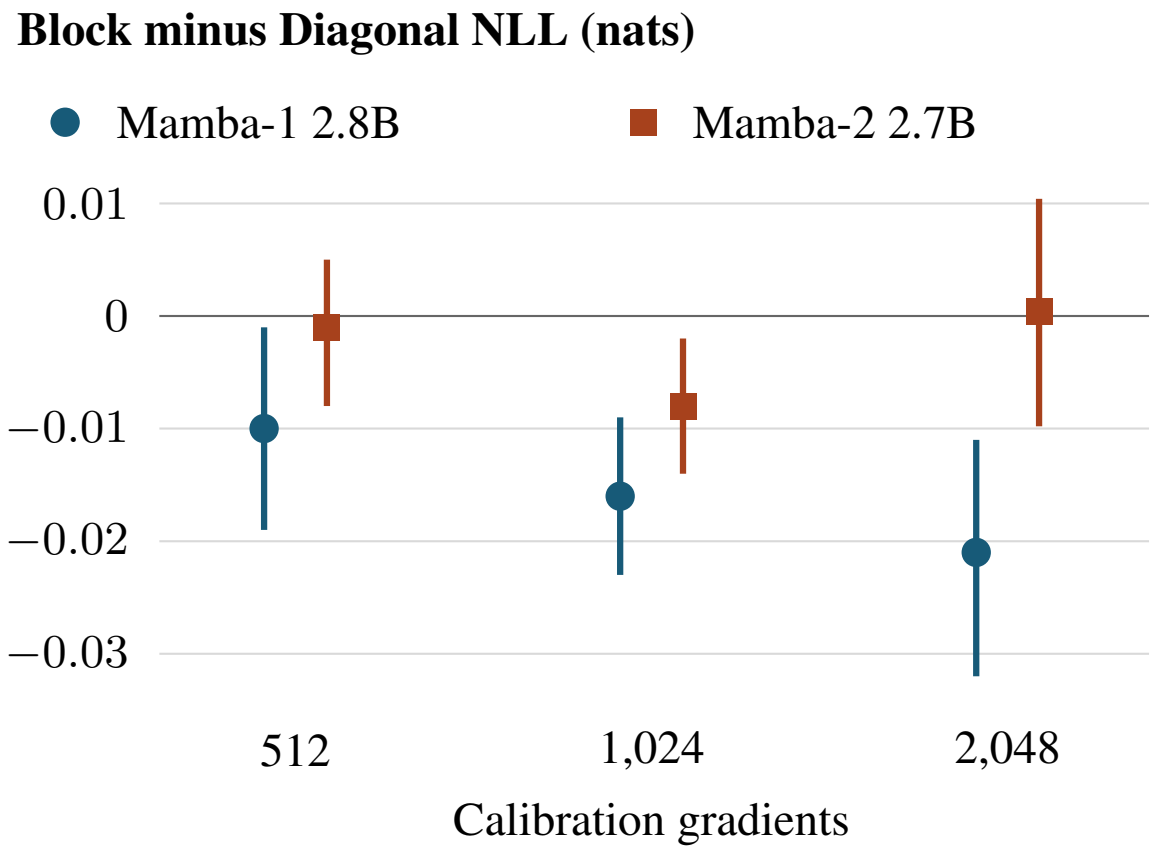

Increasing $T$ from 512 to 2,048 changed the Block minus Diagonal difference by $-0.0113$ $[-0.0177,-0.0050]$ on Mamba-1 2.8B and $+0.0018$ $[-0.0069,+0.0118]$ on Mamba-2 2.7B (Figure~\ref{fig:gradient-counts}). The intervals are pointwise. With four banks, an exact two-sided sign-flip test on paired bank differences has minimum $p=0.125$. All 16 prespecified contrasts had Holm-adjusted $p=1$ in this test. The pointwise intervals have limited resolution for variation across future calibration banks.

\begin{table*}[tp]
\centering\small\setlength{\tabcolsep}{4pt}
\textbf{A. Nested samples from the same four rebuilt banks}\par\smallskip
\begin{adjustbox}{max width=\linewidth}
\begin{tabular}{@{}lrrrrrl@{}}\toprule
Checkpoint & $T$ & Diagonal & Selective & Block & Fisher trace & Block $-$ Diagonal\\\midrule
Mamba-1 2.8B & 512 & 2.766 & 2.756 & 2.757 & 2.787 & $-0.010\,[-0.019,-0.001]$\\
 & 1,024 & 2.767 & 2.754 & 2.751 & 2.787 & $-0.016\,[-0.023,-0.009]$\\
 & 2,048 & 2.771 & 2.759 & 2.750 & 2.787 & $-0.021\,[-0.032,-0.011]$\\
\midrule
Mamba-2 2.7B & 512 & 2.745 & 2.752 & 2.743 & 2.747 & $-0.001\,[-0.008,+0.005]$\\
 & 1,024 & 2.744 & 2.751 & 2.737 & 2.748 & $-0.008\,[-0.014,-0.002]$\\
 & 2,048 & 2.741 & 2.749 & 2.742 & 2.747 & $+0.000\,[-0.010,+0.010]$\\
\bottomrule\end{tabular}
\end{adjustbox}\par\medskip
\textbf{B. Alternative scores on the banks in panel A}\par\smallskip
\begin{adjustbox}{max width=\linewidth}
\begin{tabular}{@{}lrrrll@{}}\toprule
Checkpoint & Salience & Size & Output SSE & Block $-$ salience & Block $-$ Fisher trace\\\midrule
Mamba-1 2.8B & 2.897 & 2.784 & 3.943 & $-0.147\,[-0.172,-0.125]$ & $-0.037\,[-0.052,-0.023]$\\
Mamba-2 2.7B & 2.756 & 2.772 & 4.232 & $-0.015\,[-0.042,+0.012]$ & $-0.005\,[-0.018,+0.007]$\\
\bottomrule\end{tabular}
\end{adjustbox}\par\medskip
\textbf{C. Loss Hessian on separate fits}\par\smallskip
\begin{adjustbox}{max width=\linewidth}
\begin{tabular}{@{}llrrrrl@{}}\toprule
Checkpoint & Banks & Diagonal & Block & Fisher trace & Hessian trace & Hessian trace $-$ Block\\\midrule
Mamba-1 2.8B & 4 fits & 2.771 & 2.750 & 2.787 & 4.618 & $+1.868 \; [+1.631,+2.107]$\\
Mamba-2 2.7B & 4 fits & 2.741 & 2.742 & 2.747 & 6.050 & $+3.308 \; [+2.704,+4.183]$\\
\bottomrule\end{tabular}
\end{adjustbox}
\caption{Calibration and curvature controls on 48 WikiText-2 articles at 3.5 whole-file bits with G128 GPTQ. Panels B and C use 2,048 gradients for the Fisher scores. The salience score uses the first 512 inputs. The loss Hessian uses 32 probes on 256 targets. Pointwise 95\% intervals pair banks and articles over 10,000 bootstrap samples in A and B and 20,000 in C.}
\label{tab:calibration-controls}
\end{table*}

\subsection{What the other allocation rules measure}
\label{app:baselines}

The following rules price the same six GPTQ reconstructions in each bank. Local GPTQ uses reconstruction cost a second time, to choose a width.

\paragraph{Size and weight error.}
For a tile $u$ with $n_u$ weights, the Size rule assigns cost $n_u4^{-b}$ at $b$ bits. Equal-size tiles have equal cost at a given width, so their placement can depend on the solver's handling of ties. Weight SSE uses the sum of squared errors $\|e_u(b)\|_F^2$ of the reconstructed weights. Neither rule requires gradients or additional calibration inputs.

\paragraph{Activation error.}
Let $X_u$ contain $m$ input vectors from the independent scoring panel as columns. The activation-weighted reconstruction error (AWRE) measures the mean squared discrepancy at the projection output,
\begin{equation}
 C_{\mathrm{act}}(u,b)=\frac{1}{m}\|e_u(b)X_u\|_F^2 .
 \label{eq:awre}
\end{equation}
Output SSE is the numerator. At a common $m$ the two scores give the same ordering of allocations. Normalized AWRE (N-AWRE) divides that numerator by the dense output energy $\|\theta_u X_u\|_F^2$. This normalization changes how the solver trades errors across tiles.

\paragraph{Local GPTQ.}
During GPTQ reconstruction \citep{frantar2023gptq}, let $d_j$ be the difference between compensated column $j$ and its rounded value. The local score sums $\|d_j\|_2^2/U_{jj}^2$ over columns, where $U$ is the upper Cholesky factor of the inverse damped input second moment. It uses the construction inputs. On four complete rows per precision, this sum agreed with the direct damped activation quadratic to within $1.2\times10^{-4}$ relative error. Normalized local GPTQ divides this cost by the tile's output energy.

\paragraph{Channel salience.}
Following the intuition of AWQ \citep{lin2024awq}, we rank input channels by mean absolute activation over the first 512 scoring examples. The top 1\%, rounded up, share half the weight in the sum of squared weight errors. The remaining channels share the other half. Channel index breaks ties. We leave the GPTQ candidates unchanged. These salience and reconstruction scores need no loss gradients.

\paragraph{Two trace scores.}
A trace approximation \citep{dong2020hawqv2} multiplies $\|e_u(b)\|_F^2/2$ by a scalar curvature estimate. The Fisher trace rule uses the mean empirical Fisher diagonal in the tile. The Hessian rule uses the estimated mean eigenvalue of the observed cross-entropy Hessian, clipped below at zero.

For the Hessian we used 32 independent Rademacher directions and eight distinct C4 targets per direction. We estimated Hessian--vector products by central differences of loss gradients, with step size 0.0025 times the root mean square weight of the projection. Halving or doubling that step for the first four directions gave tile-rank correlations of 0.9957--1.0000. Yet correlations between two halves of the probe set ranged from $-0.05$ to 0.11 across checkpoints and banks. Before clipping, 40.7--44.8\% of tile estimates were negative. The high NLLs in Table~\ref{tab:calibration-controls}C therefore describe a noisy finite-probe estimate. They do not establish the performance of an exact Hessian trace.

\paragraph{Normalized local GPTQ at matched mixer payload.}
Normalizing the local score lowered NLL on three checkpoints at 2.85 mixer bits but raised it by 3.362 nats on Mamba-2 1.3B. Diagonal gave lower mean loss than normalized local GPTQ for every checkpoint at all three payloads (Table~\ref{tab:normalized-local}).

\begin{table*}[tp]
\centering\footnotesize\setlength{\tabcolsep}{3pt}
\begin{adjustbox}{max width=\linewidth}
\begin{tabular}{@{}lrrrr@{}}\toprule
& Norm. $-$ raw & \multicolumn{3}{c}{Normalized local GPTQ $-$ Diagonal}\\
\cmidrule(lr){2-2}\cmidrule(l){3-5}
Checkpoint & 2.85 mixer bits & 2.85 mixer bits & 3.00 mixer bits & 3.25 mixer bits\\\midrule
Mamba-1 1.4B & $-0.237\;[-0.311,-0.159]$ & $+0.946\;[+0.838,+1.059]$ & $+0.217\;[+0.186,+0.244]$ & $+0.263\;[+0.234,+0.291]$\\
Mamba-1 2.8B & $-0.865\;[-0.944,-0.793]$ & $+0.575\;[+0.512,+0.647]$ & $+0.107\;[+0.090,+0.128]$ & $+0.180\;[+0.157,+0.205]$\\
Mamba-2 1.3B & $+3.362\;[+2.746,+4.078]$ & $+6.148\;[+5.518,+6.847]$ & $+1.612\;[+1.310,+1.928]$ & $+0.120\;[+0.102,+0.138]$\\
Mamba-2 2.7B & $-1.762\;[-2.231,-1.291]$ & $+2.486\;[+2.083,+2.886]$ & $+0.932\;[+0.706,+1.106]$ & $+0.674\;[+0.567,+0.767]$\\
\bottomrule\end{tabular}
\end{adjustbox}
\caption{NLL differences on 48 WikiText-2 articles with matched mixer code bytes. Raw and normalized scores both use the local GPTQ objective. Eight banks contribute at 2.85 mixer bits and four at each higher payload. The 95\% intervals adjust within each checkpoint and payload.}
\label{tab:normalized-local}
\end{table*}

\paragraph{Allocation under whole-file caps.}
On Mamba-1 1.4B at 3.5 whole-file bits, the Size rule gave two bits to 134 of 720 tiles with G128 scales and to none with per-row scales. NLL rose from 3.363 to 4.873. At the G128 cap, Block improved on Diagonal by 0.043 nats on eight banks, falling to 0.006 at 4.0 bits (Table~\ref{tab:objective-controls}).

\begin{table*}[tp]
\centering\footnotesize\setlength{\tabcolsep}{3pt}
\textbf{A. Mean NLL and intervals for differences from Diagonal}\par\smallskip
\begin{adjustbox}{max width=\linewidth}
\begin{tabular}{@{}llrrrrrrrrcc@{}}\toprule
Checkpoint & Scales & Cap & Size & W-SSE & Local & Diag. & Sel. & Block & N-AWRE & Sel. $-$ Diag. & Block $-$ Diag.\\\midrule
Mamba-1 1.4B & Per row & 3.5 & 3.363 & 3.366 & 6.309 & 3.280 & 3.250 & 3.233 & 3.898 & $[-0.041,-0.020]$ & $[-0.060,-0.035]$\\
 &  & 4.0 & 3.134 & 2.837 & 5.040 & 2.783 & 2.782 & 2.767 & 3.421 & $[-0.005,+0.002]$ & $[-0.025,-0.008]$\\
 & G128 & 3.5 & 4.873 & 3.511 & 4.387 & 3.197 & 3.188 & 3.154 & 4.009 & $[-0.015,-0.002]$ & $[-0.057,-0.028]$\\
 &  & 4.0 & 2.854 & 2.751 & 3.707 & 2.722 & 2.722 & 2.716 & 3.023 & $[-0.002,+0.001]$ & $[-0.009,-0.003]$\\\addlinespace[3pt]
Mamba-1 2.8B & Per row & 3.5 & 3.115 & 2.955 & 6.275 & 2.843 & 2.838 & 2.830 & 3.281 & $[-0.013,+0.004]$ & $[-0.022,-0.004]$\\
 &  & 4.0 & 2.701 & 2.637 & 5.136 & 2.576 & 2.572 & 2.569 & 2.938 & $[-0.008,-0.002]$ & $[-0.012,-0.002]$\\
 & G128 & 3.5 & 2.790 & 2.781 & 4.261 & 2.770 & 2.762 & 2.763 & 2.881 & $[-0.013,-0.004]$ & $[-0.016,+0.002]$\\
 &  & 4.0 & 2.608 & 2.589 & 3.485 & 2.548 & 2.547 & 2.545 & 2.697 & $[-0.003,+0.002]$ & $[-0.009,+0.002]$\\
\addlinespace[3pt]
Mamba-2 2.7B & Per row & 3.5 & 3.188$^{\dagger}$ & 2.921$^{\dagger}$ & 5.985$^{\ddagger}$ & 2.912 & 2.925 & 2.921 & 6.434 & $[+0.008,+0.017]$ & $[-0.004,+0.022]$\\
 &  & 4.0 & 2.861$^{\dagger}$ & 2.612$^{\dagger}$ & 3.990$^{\ddagger}$ & 2.573 & 2.575 & 2.571 & 3.394 & $[-0.001,+0.003]$ & $[-0.006,+0.001]$\\
 & G128 & 3.5 & 2.773$^{\dagger}$ & 2.775$^{\dagger}$ & 4.179$^{\ddagger}$ & 2.742 & 2.750 & 2.752 & 3.807 & $[+0.004,+0.010]$ & $[+0.002,+0.018]$\\
 &  & 4.0 & 2.659$^{\dagger}$ & 2.539$^{\dagger}$ & 2.981$^{\ddagger}$ & 2.523 & 2.525 & 2.522 & 3.136 & $[+0.000,+0.004]$ & $[-0.006,+0.003]$\\\addlinespace[3pt]
\bottomrule\end{tabular}
\end{adjustbox}\par\medskip
\textbf{B. Paired differences and absolute NLL for the output SSE allocation}\par\smallskip
\begin{adjustbox}{max width=\linewidth}
\begin{tabular}{@{}llrrrrr@{}}\toprule
Checkpoint & Scales & Cap & Local $-$ Diagonal & Block $-$ local & Output SSE & Block $-$ W-SSE\\\midrule
Mamba-1 1.4B & Per row & 3.5 & $+3.030\,[+2.910,+3.153]$ & $-3.077\,[-3.201,-2.954]$ & 5.981 & $-0.133\,[-0.161,-0.103]$\\
 &  & 4.0 & $+2.257\,[+2.147,+2.370]$ & $-2.274\,[-2.389,-2.160]$ & 4.859 & $-0.070\,[-0.081,-0.061]$\\
 & G128 & 3.5 & $+1.189\,[+1.123,+1.258]$ & $-1.233\,[-1.304,-1.165]$ & 4.147 & $-0.357\,[-0.410,-0.310]$\\
 &  & 4.0 & $+0.985\,[+0.937,+1.036]$ & $-0.991\,[-1.042,-0.943]$ & 3.667 & $-0.035\,[-0.043,-0.027]$\\\addlinespace[3pt]
Mamba-1 2.8B & Per row & 3.5 & $+3.433\,[+3.225,+3.654]$ & $-3.445\,[-3.665,-3.238]$ & 5.968 & $-0.125\,[-0.143,-0.106]$\\
 &  & 4.0 & $+2.560\,[+2.397,+2.736]$ & $-2.567\,[-2.741,-2.406]$ & 4.895 & $-0.068\,[-0.077,-0.059]$\\
 & G128 & 3.5 & $+1.491\,[+1.404,+1.580]$ & $-1.498\,[-1.585,-1.413]$ & 3.928 & $-0.018\,[-0.027,-0.010]$\\
 &  & 4.0 & $+0.937\,[+0.867,+1.012]$ & $-0.940\,[-1.015,-0.870]$ & 3.424 & $-0.044\,[-0.052,-0.036]$\\
\addlinespace[3pt]
Mamba-2 2.7B & Per row & 3.5 & $+3.075\,[+2.808,+3.432]$ & $-3.075\,[-3.444,-2.798]$ & 5.918 & $-0.004\,[-0.021,+0.014]$\\
 &  & 4.0 & $+1.417\,[+1.294,+1.540]$ & $-1.418\,[-1.542,-1.293]$ & 4.088 & $-0.041\,[-0.049,-0.032]$\\
 & G128 & 3.5 & $+1.438\,[+1.311,+1.576]$ & $-1.432\,[-1.568,-1.304]$ & 4.199 & $-0.025\,[-0.047,-0.007]$\\
 &  & 4.0 & $+0.459\,[+0.424,+0.495]$ & $-0.459\,[-0.496,-0.424]$ & 2.947 & $-0.017\,[-0.025,-0.009]$\\\addlinespace[3pt]
\bottomrule\end{tabular}
\end{adjustbox}
\caption{Allocation on GPTQ candidates at two whole-file caps, evaluated on 48 WikiText-2 articles. Local denotes local GPTQ, W-SSE denotes weight SSE and Sel. denotes Selective. Per row and G128 refer to scale storage. Mamba-1 1.4B uses eight banks and Mamba-1 2.8B uses four. Mamba-2 2.7B uses eight banks for Fisher scores and N-AWRE, six for Size and SSE ($^{\dagger}$), and three for local GPTQ ($^{\ddagger}$). Each difference uses only banks shared by both rules. Intervals are paired pointwise 95\% intervals over banks and articles.}
\label{tab:objective-controls}
\end{table*}

\paragraph{Matching reconstructed banks.}
For additional Size and SSE comparisons on Mamba-2 2.7B we required the reconstructed bank to reproduce the original 3.5-bit Diagonal file byte for byte. Six banks passed. On the two refitted banks, banks 2 and 7, the G128 Block minus weight SSE difference was $-0.0154$ $[-0.0374,+0.0091]$ at 3.5 whole-file bits. We kept these fits separate.

Local GPTQ comparisons required matching both the Diagonal and Block files under G128. All eight Mamba-1 1.4B banks and all four Mamba-1 2.8B banks passed. Three Mamba-2 2.7B banks passed (banks 0, 1 and 3). The matched files reproduced all 48 article losses. On the other three regenerated banks (banks 4, 5 and 6), reapplying the original Block assignments to the new candidates gave a Block minus local GPTQ difference of $-1.392$ $[-1.496,-1.290]$ nats under G128 at 3.5 whole-file bits. This compares with $-1.432$ on the three matched banks.

\paragraph{Where the bytes go.}
On Mamba-1 1.4B, the median ratio of Block to Diagonal cost at three bits was 0.13 in the recurrence projections and 0.51 elsewhere with G128 scales. On Mamba-2 2.7B the corresponding ratios were 0.51 and 0.54. These medians summarize the same candidate errors under both scores. Moving from Selective to Block reduced the mean precision of the Mamba-1 time-step weights by 0.84 bits at 1.4B and 1.02 bits at 2.8B. The extra bits went chiefly to the input projection at 1.4B and the output projection at 2.8B (Table~\ref{tab:geometry-allocation}).

\begin{table*}[tp]
\centering\small\setlength{\tabcolsep}{4pt}
\begin{adjustbox}{max width=\linewidth}
\begin{tabular}{@{}lrrrr@{}}\toprule
Score & Input & Output & Time step & Selective\\\midrule
\multicolumn{5}{@{}l}{\emph{Mamba-1 1.4B}}\\
Diagonal & 2.689 & 3.070 & 3.658 & 2.940\\
Selective & 2.716 & 3.074 & 3.684 & 2.169\\
Block & 2.737 & 3.069 & 2.848 & 2.380\\
N-AWRE & 2.848 & 2.897 & 2.500 & 2.000\\
Local & 3.190 & 2.120 & 3.870 & 2.104\\
\addlinespace[2pt]
\multicolumn{5}{@{}l}{\emph{Mamba-1 2.8B}}\\
Diagonal & 2.914 & 3.084 & 3.784 & 3.047\\
Selective & 2.937 & 3.095 & 3.816 & 2.281\\
Block & 2.910 & 3.198 & 2.797 & 2.484\\
N-AWRE & 2.997 & 3.069 & 2.653 & 2.000\\
Local & 3.426 & 2.136 & 3.741 & 2.094\\
\bottomrule\end{tabular}\qquad
\begin{tabular}{@{}lrrrrrr@{}}\toprule
Score & $z$ & $x$ & $B$ & $C$ & $\Delta$ & Output\\\midrule
\multicolumn{7}{@{}l}{\emph{Mamba-2 2.7B}}\\
Diagonal & 3.022 & 2.914 & 2.789 & 2.898 & 3.250 & 3.106\\
Selective & 3.027 & 2.925 & 2.553 & 2.623 & 2.943 & 3.108\\
Block & 2.996 & 2.905 & 2.803 & 2.902 & 3.221 & 3.142\\
N-AWRE & 3.000 & 3.000 & 4.016 & 3.961 & 3.836 & 2.977\\
Local$^{\ddagger}$ & 2.945 & 2.953 & 2.969 & 3.000 & 2.750 & 3.146\\
\bottomrule\end{tabular}
\end{adjustbox}
\caption{Mean mixer code bits per weight by projection family under a 3.5-bit whole-file cap. Each mean weights tiles by their parameter counts. All banks use G128 GPTQ. The Fisher rules use 512 gradients. The Selective column denotes the Mamba-1 selective projection. The Selective row names the allocation rule. Mamba-1 1.4B and Mamba-2 2.7B use eight banks, Mamba-1 2.8B uses four and local GPTQ on Mamba-2 2.7B ($^{\ddagger}$) uses three.}
\label{tab:geometry-allocation}
\end{table*}

\subsection{Rounding and scale storage}
\label{app:rtn-controls}
\label{app:family-and-rtn}

\paragraph{Changing the reconstruction.}
On the first Mamba-1 1.4B bank we replaced GPTQ compensation with round-to-nearest (RTN), retaining the G128 scales, six precisions, 512 gradients and 3.5-bit whole-file cap. We recomputed the gradient projections for the new residuals. Row and Block both lowered loss relative to Diagonal on this bank (Table~\ref{tab:rtn-comparisons}A). On four GPTQ banks we also rescaled each projection family's Diagonal costs by its median three-bit Block-to-Diagonal cost ratio from the other three fits. This changed NLL by $-0.007$ $[-0.015,+0.001]$, compared with $-0.048$ for Block.

\begin{table*}[tp]
\centering\small\setlength{\tabcolsep}{3pt}
\textbf{A. Mixer-only allocation at 3.5 whole-file bits and 512 gradients}\par\smallskip
\begin{adjustbox}{max width=\linewidth}
\begin{tabular}{@{}llrl@{}}\toprule
Reconstruction & Allocation & NLL & Difference from Diagonal\\\midrule
GPTQ & Diagonal & 3.1934 & $0.000\,[0.000,0.000]$\\
GPTQ & Block & 3.1450 & $-0.048\,[-0.062,-0.034]$\\
GPTQ & Family-calibrated diagonal & 3.1863 & $-0.007\,[-0.015,+0.001]$\\
\addlinespace[2pt]
RTN & Diagonal & 3.3313 & $0.000\,[0.000,0.000]$\\
RTN & Row & 3.2126 & $-0.119\,[-0.140,-0.100]$\\
RTN & Selective & 3.2322 & $-0.099\,[-0.121,-0.080]$\\
RTN & Block & 3.2197 & $-0.112\,[-0.132,-0.093]$\\
\bottomrule\end{tabular}
\end{adjustbox}\par\medskip
\textbf{B. RTN including convolution, recurrence and embedding weights at 32 gradients}\par\smallskip
\begin{adjustbox}{max width=\linewidth}
\begin{tabular}{@{}llrrrrll@{}}\toprule
Scales & Cap & Diag. & Selective & Block & Raw AWRE & Selective $-$ Diagonal & Selective $-$ Block\\\midrule
Per row & 2.5 & 32.119 & 32.148 & 46.674 & 31.334 & $+0.028\;[-0.859,+1.100]$ & $-14.526\;[-26.833,-7.639]$\\
 & 3.0 & 8.076 & 8.171 & 9.256 & 11.946 & $+0.094\;[-0.169,+0.424]$ & $-1.085\;[-2.605,-0.066]$\\
 & 3.5 & 3.718 & 3.688 & 3.529 & 10.960 & $-0.030\;[-0.080,+0.007]$ & $+0.159\;[+0.092,+0.257]$\\
\addlinespace[2pt]
Group 128 & 2.5 & 37.921 & 36.814 & 33.784 & 15.706 & $-1.107\;[-7.057,+4.747]$ & $+3.030\;[+0.437,+5.870]$\\
 & 3.0 & 7.406 & 6.894 & 6.839 & 10.354 & $-0.512\;[-0.956,-0.241]$ & $+0.055\;[-0.302,+0.268]$\\
 & 3.5 & 3.363 & 3.258 & 3.348 & 7.817 & $-0.105\;[-0.131,-0.079]$ & $-0.090\;[-0.196,-0.024]$\\
\bottomrule\end{tabular}
\end{adjustbox}
\caption{Mamba-1 1.4B on 48 WikiText-2 articles. Panel A compares scores within each reconstruction at fixed file size. Its GPTQ intervals resample four banks and articles. Its RTN intervals resample articles on the first bank. Panel B reports whole-file caps and uses three banks and both scale grids. All intervals are pointwise 95\%.}
\label{tab:rtn-comparisons}\label{tab:row-group}
\end{table*}

\paragraph{Changing which weights are quantized.}
The 32-gradient RTN control includes recurrence, convolution and embedding weights. At 3.0 whole-file bits, Block minus Diagonal is $+1.180$ nats with per-row scales and $-0.567$ with G128 (Table~\ref{tab:rtn-comparisons}B). The quantized weights and gradient count both differ from panel A.

Under the 2.5-bit cap, G128 scales cost 36,734,976 more bytes than per-row scales, plus 529 extra header bytes. Giving G128 the extra bytes to match the per-row code payload raised Diagonal NLL from 37.921 to 40.108. Changing only the grid while retaining the per-row assignment gave 36.296. Scale overhead alone cannot explain these losses. Even with all other weights dense, rounding just the embedding on the first bank gave NLL 36.735 at two bits versus 2.571 at eight.

\paragraph{Reallocating the same bytes.}
On this RTN grid, normalizing AWRE by output energy reduced NLL much more than preserving just the Diagonal output-projection choices and taking the necessary bytes from input projections (numerical supplement). These comparisons hold the 3.5-bit whole-file budget fixed. They change the value placed on an upgrade.

\paragraph{LAMBADA.}
On 512 LAMBADA passages \citep{paperno2016lambada} from a single RTN fit, Selective lowered WikiText-2 loss with per-row scales yet lost 3.71 accuracy points versus Diagonal $[-7.23,-0.20]$. With G128 it gained 3.32 points $[0.39,6.45]$. Both intervals condition on that bank.

\end{document}